\documentclass[preprint,12pt,fleqn]{elsarticle}

\usepackage[utf8]{inputenc}
\usepackage{times}
\usepackage{amsmath, amssymb, amsfonts, amsthm, mathtools, mathrsfs, bm, latexsym}
\usepackage{graphics, graphicx, subcaption, float, rotating}
\usepackage{multirow, makecell}
\usepackage[table]{xcolor}
\usepackage{algorithm}
\usepackage[noend]{algpseudocode}
\usepackage{verbatim, fancyhdr}
\usepackage{geometry}
\usepackage[onehalfspacing]{setspace}
\usepackage{kotex}
\newif\ifrevision
\revisiontrue

\definecolor{darkteal}{RGB}{0,120,120}
\definecolor{listinggray}{gray}{0.9}
\definecolor{lbcolor}{rgb}{0.9,0.9,0.9}
\definecolor{Darkgreen}{RGB}{0,100,0}

\ifrevision
\else

\fi

\biboptions{numbers,sort&compress}

\begin{document}

\begin{frontmatter}

\title{HiQ-CEEN: High-order causality-enforced evolutional networks with quasi-Newton optimization for long-time integration of PDEs}

\author[aff1]{Heechang Kim}
\ead{heechangkim@postech.ac.kr}
\author[aff1]{Seojun Myeong}
\ead{seojun.myeong@postech.ac.kr}
\author[aff3]{Jae Hyuk Lim}
\ead{jaehyuklim@khu.ac.kr}
\author[aff4]{Kyongmin Yeo}
\ead{kyeo@us.ibm.com}
\author[aff1]{Minseok Choi\corref{cor}}
\cortext[cor]{Corresponding author}
\ead{mchoi@postech.ac.kr}

\affiliation[aff1]{organization={Department of Mathematics, Pohang University of Science and Technology (POSTECH)},
            city={Pohang},
            postcode={37673},
            country={Republic of Korea}}
\affiliation[aff3]{organization={Department of Mechanical Engineering, Kyung Hee University},
            city={Yongin},
            postcode={17104},
            country={Republic of Korea}}
\affiliation[aff4]{organization={IBM T.J. Watson Research Center},
            city={Yorktown Heights},
            state={New York},
            postcode={10598},
            country={United States}}


\begin{abstract}
    Causality-enforced evolutional networks (CEENs) improve physics-informed learning of time-dependent partial differential equations (PDEs) by enforcing temporal causality through sequential minimization of local losses constructed from classical temporal discretizations. However, the second-order time discretization and Adam-based local training in the original CEENs formulation can become computational bottlenecks when higher accuracy is required over longer time intervals. To address these limitations, we propose HiQ-CEEN, which generalizes the trapezoidal formulation of CEENs to a unified framework that accommodates implicit Runge--Kutta (IRK) schemes of arbitrary order while preserving the sequential training structure. At each time step, we systematically construct coupled discrete residuals from the integral form of the governing PDE and solve the resulting local least-squares problem using self-scaled quasi-Newton optimization. We analyze the interplay between temporal discretization and local training errors and show that, with sufficiently accurate training, HiQ-CEEN can retain the formal temporal order of the underlying IRK method. We further investigate how the stability of the time integrator affects error propagation in sequential neural PDE solvers. Using representative IRK schemes of orders three to five, we demonstrate the accuracy and computational efficiency of HiQ-CEEN on a variety of one- and two-dimensional PDEs, including long-time integrations up to $T=100$.
\end{abstract}


\end{frontmatter}

%
%
\section{Introduction}\label{sec:intro}
    Physics-informed neural networks (PINNs) have emerged as a flexible framework for solving partial differential equations (PDEs) in science and engineering~\cite{raissi2019physics,karniadakis2021physics,faroughi2024physics}. By incorporating governing equations and initial and boundary conditions into the training loss, PINNs construct continuous solution approximations guided by physical constraints. Their effectiveness has been demonstrated in both forward and inverse problems~\cite{raissi2019physics,raissi2020hidden}, motivating numerous variants and applications across science and engineering~\cite{cuomo2022scientific,faroughi2024physics,jagtap2020extended,moseley2023finite,shukla2021parallel,wang2024piratenets,kopanicakova2024enhancing,kim2027neural,kwon2024plasma}.

    Despite these advances, conventional PINNs often struggle to learn accurate solutions over long time domains~\cite{wang2022respecting,jung2024ceens}. A vanilla PINN typically represents the entire space-time solution with one network and minimizes residuals evaluated throughout the whole space-time domain. This formulation does not explicitly enforce temporal causality, so optimization may reduce residuals at later times before accurately capturing the initial condition and early-time dynamics~\cite{wang2022respecting}. Consequently, a small training loss can coexist with inaccurate predictions, motivating training strategies that account for temporal causality~\cite{krishnapriyan2021characterizing,wang2022respecting,li2024causality,roy2024exact}.

    Several approaches have been proposed to improve the accuracy of neural solvers for time-dependent PDEs through temporal representation, causal training, or optimization~\cite{du2021evolutional,mattey2022novel,chen2023implicit,datar2026fast,meng2020ppinn,kim2026pilno,ren2022phycrnet,wu2022physics,wang2023long,dong2021local,shit2019implicit,bruna2024neural}. For example, Causal PINNs assign greater weights to earlier-time residuals while those residuals remain large, encouraging temporal causality by prioritizing earlier dynamics before later ones~\cite{wang2022respecting}. Time-Induced Neural Networks (TINNs) represent network weights as functions of time~\cite{dai2026tinns}, while Time-Evolving Natural Gradient (TENG) uses natural-gradient optimization to improve the accuracy of successive neural approximations~\cite{chen2024teng}. Causality-enforced evolutional networks (CEENs) construct local losses by discretizing the PDE integral form in time and solve the resulting optimization problems sequentially to learn the evolving solution~\cite{jung2024ceens}.
    
    By enforcing sequential training with a second-order trapezoidal formulation, CEENs demonstrated improved accuracy over conventional PINNs on several time-dependent PDEs, including integrations to $T=5$~\cite{jung2024ceens}. However, achieving higher accuracy over longer time intervals introduces further computational challenges. Reducing temporal error at a fixed final time generally requires smaller time steps, while extending the final time also increases the number of local problems to be solved. Accurate integration also requires sufficiently small local training errors~\cite{berman2023randomized}. Our vanilla CEENs experiments show that stricter residual tolerances can increase training time without being satisfied within the prescribed iteration limit. The central challenge is therefore to achieve a prescribed solution accuracy over long time intervals with fewer time steps and efficient, sufficiently accurate local training.

    In this work, we propose \emph{HiQ-CEEN}, which combines high-order time integration schemes with quasi-Newton optimization while retaining CEENs' sequential training structure. We construct the local losses using higher-order temporal discretizations, allowing larger time step sizes for a prescribed accuracy when stability and local training accuracy are sufficient. In this study, we implement this extension using implicit Runge--Kutta (IRK) methods with different orders and stability properties~\cite{hairer1996solving,butcher2016numerical}. Quasi-Newton optimization uses approximate loss-curvature information to solve the resulting local least-squares problems to the accuracy needed to realize the high temporal order. Since dense quasi-Newton optimization typically incurs a higher computational cost per iteration than first-order methods such as Adam~\cite{kingma2015adam}, we evaluate efficiency through total training time at prescribed final solution accuracy.

    We evaluate HiQ-CEEN on five benchmark problems. These include the one-dimensional convection, nonlinear Korteweg--de Vries (KdV), and nonlinear Schr\"odinger equations and the two-dimensional Allen--Cahn and Burgers equations. We assess temporal convergence and sensitivity to the local training tolerance, compare training times at prescribed accuracy levels, and evaluate long-time accuracy for the one-dimensional problems. Our main contributions are summarized below:

    \begin{itemize}
        \item \textbf{High-order time integration with accurate local training.} We propose HiQ-CEEN, which combines high-order implicit Runge--Kutta schemes with self-scaled quasi-Newton optimization within the sequential training framework of CEENs. The coupled local residuals are minimized jointly to realize the accuracy benefits of high-order time integration.
        \item \textbf{Temporal accuracy and local training errors.} We derive a conditional error bound that identifies sufficient conditions for retaining the formal temporal order. We experimentally demonstrate third-, fourth-, and fifth-order convergence and investigate how local training accuracy limits further improvement under temporal refinement.
        \item \textbf{Stability of neural time integration.} We examine how time-integrator stability and local solution accuracy affect error propagation in sequential neural PDE solvers. Linear stability analysis and numerical experiments illustrate how high-frequency perturbations can grow even when local training residuals are small.
        \item \textbf{Computational efficiency and long-time accuracy.} We quantify the computational benefits of high-order integration and quasi-Newton optimization through comparisons at prescribed accuracy targets and an ablation study. HiQ-CEEN integrates the convection, KdV, and nonlinear Schr\"odinger equations to $T=100$ with final relative $L_2$ errors of order $10^{-3}$, measured in amplitude for the Schr\"odinger equation.
    \end{itemize}

    The rest of the paper is organized as follows. In Section~\ref{sec:ceen}, we review CEENs and examine the accuracy and computational cost limitations associated with temporal refinement and stricter local training tolerances. Section~\ref{sec:highorder_ceen} presents HiQ-CEEN, which combines high-order IRK integration with quasi-Newton optimization, and provides an error analysis and the complete training algorithm. Section~\ref{sec:numerical_results} evaluates temporal convergence, tolerance sensitivity, training cost, and long-time accuracy on representative time-dependent PDEs, and examines the influence of time-integrator stability. Finally, Section~\ref{sec:conclusion} concludes the paper.

%
%
\section{Motivation for high-order integration and accurate local training}\label{sec:ceen}
    The original CEENs study demonstrated second-order temporal accuracy and lower training times than PINNs for the tested problems~\cite{jung2024ceens}. Extending these gains to higher accuracy and longer integration times requires selecting the time-step size $h$ and controlling local training errors. In this section, we first review the CEENs framework in Section~\ref{subsec:ceen_review}, then examine how time-step refinement and stricter residual tolerances increase training time. The experiments in this section use the original trapezoidal formulation with Adam optimization as the vanilla CEENs baseline.
    
\subsection{Review of CEENs}\label{subsec:ceen_review}
    CEENs incorporate temporal causality by expressing PDE evolution as a sequence of local neural approximation problems~\cite{jung2024ceens}. Consider
    \begin{equation}\label{eq:ceen_review_pde}
        \begin{aligned}
            u_t+\mathcal{N}[u]&=0, &&(x,t)\in\Omega\times(0,T],\\
            u(x,0)&=g(x), &&x\in\Omega,\\
            \mathcal{B}[u]&=0, &&x\in\partial\Omega,
        \end{aligned}
    \end{equation}
    where $\mathcal{N}$ and $\mathcal{B}$ denote a possibly nonlinear differential operator and a boundary operator, respectively, and $g$ is the initial condition. At each time step $t_n=nh$, where $h=T/N$, CEENs approximate the solution $u(x,t_n)$ by a distinct spatial neural network $U_n(x;\theta_n)$ with network parameters $\theta_n$.

    Vanilla CEENs apply the trapezoidal rule to the integral form of the PDE to define a local residual and its training loss. Writing $U_n(x)=U_n(x;\theta_n)$ for brevity, we obtain
    \begin{equation}\label{eq:ceen_review_integral}
        \begin{aligned}
        u(x,t_{n+1})&=u(x,t_n)-\int_{t_n}^{t_{n+1}}\mathcal{N}[u](x,t)\,dt, \\
        r_n(x;\theta_{n+1},\theta_n)&=\frac{U_{n+1}(x)-U_n(x)}{h}
        +\frac{1}{2}\bigl(\mathcal{N}[U_{n+1}](x)+\mathcal{N}[U_n](x)\bigr).\\
        \mathcal{L}^{\mathrm{res}}(\theta_{n+1};\bar\theta_n)
        &=\|r_n(\cdot;\theta_{n+1},\bar\theta_n)\|^2.
        \end{aligned}
    \end{equation}
    Here, $\mathcal{L}^{\mathrm{res}}$ denotes the mean squared error (MSE) of the residual $r_n$ over the spatial collocation points. At each time step, the trained parameters $\bar\theta_n$ of the preceding network are held fixed while optimizing $\theta_{n+1}$.

    For a PDE of spatial order $K$, the initial condition loss trains $U_0$ to match $g$ and its spatial derivatives through order $K$, while the boundary loss enforces the boundary condition:
    \begin{equation}\label{eq:ceen_review_ibc_loss}
        \begin{aligned}
        \mathcal{L}^{\mathrm{ic}}(\theta_0)
        &=\sum_{k=0}^{K}\|D^k U_0-D^k g\|^2,\\
        \mathcal{L}^{\mathrm{bc}}(\theta_{n+1})
        &=\|\mathcal{B}[U_{n+1}]\|^2,
        \end{aligned}
    \end{equation}
    where the boundary loss can be omitted when the network satisfies the boundary conditions by construction~\cite{lu2021physics}.

    After minimizing $\mathcal{L}^{\mathrm{ic}}$ to obtain the initial network, CEENs advance sequentially by minimizing the combined training loss
    \begin{equation}\label{eq:ceen_review_step_loss}
        \mathcal{L}^{\mathrm{ceen}}(\theta_{n+1};\bar\theta_n)
        =\mathcal{L}^{\mathrm{res}}(\theta_{n+1};\bar\theta_n)
        +\mathcal{L}^{\mathrm{bc}}(\theta_{n+1}).
    \end{equation}
    Each local network is trained using a prescribed loss tolerance $\epsilon$ and a maximum number of Adam iterations, so training may terminate before reaching the tolerance.

    \paragraph{Error analysis of vanilla CEENs}
    Assume that $U_0=g$ and that $\mathcal{L}^{\mathrm{res}}\leq\epsilon$ at every time step. Under suitable regularity, stability, and spatial quadrature assumptions, summing the local error contributions identified in the CEENs analysis~\cite{jung2024ceens} gives
    \begin{equation}\label{eq:ceen_review_global_error}
        e(T):=\|U_N-u(\cdot,T)\|_{L^2(\Omega)}
        \leq \widetilde{C}_1(T)\sqrt{\epsilon}
        +\widetilde{C}_2(T)h^2.
    \end{equation}
    At fixed $T$, the $\sqrt{\epsilon}$ term in this bound arises from local training errors, while the $h^2$ term represents the temporal discretization error of the trapezoidal rule.

\subsection{Temporal refinement and computational cost}\label{subsec:ceen_dt_cost}
\begin{figure}[!htbp]
        \centering
        \includegraphics[width=\linewidth]{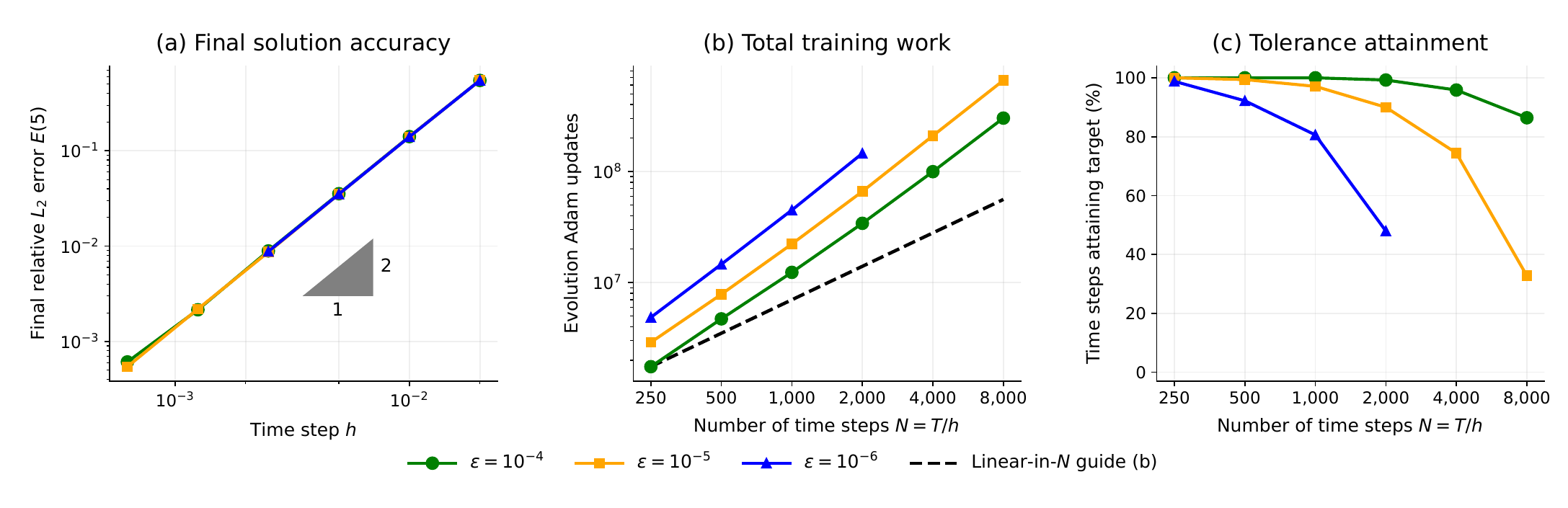}
        \caption{Temporal refinement of trapezoidal CEENs for the convection equation at T = 5. (a) Final relative $L_2$ error. The triangle indicates the second-order reference slope. (b) Total number of Adam updates during time integration. The dashed line shows linear scaling with the number of time steps $N$. (c) Fraction of time steps satisfying the prescribed residual MSE tolerance $\epsilon$.}
        \label{fig:ceen_dt_refinement}
    \end{figure}

    Since the trapezoidal rule used to construct the local residual loss in CEENs is second-order accurate, reducing the time-step size $h$ is a direct way to improve accuracy. We examine the accuracy--cost trade-off by varying $h$ for the periodic convection problem considered in the original CEENs study~\cite{jung2024ceens},
    \begin{equation}\label{eq:ceen_dt_convection_problem}
        \begin{aligned}
            &u_t+15u_x=0, \qquad x\in[0,2\pi],\\
            &u(x,0)=\sin x.
        \end{aligned}
    \end{equation}
    We compute the final relative $L_2$ error $E(5)$ using the exact solution $u_{\mathrm{ex}}(x,t)=\sin(x-15t)$. Fig.~\ref{fig:ceen_dt_refinement}-(a) shows that the CEENs predictions exhibit approximately second-order convergence with respect to $h$, consistent with the error analysis in Section~\ref{subsec:ceen_review}.

    However, reducing $h$ increases the number of time steps $N=T/h$ and hence the total computational cost. For example, refining $h$ from $0.02$ to $0.000625$ increases the number of time steps from 250 to 8000, a factor of 32. Fig.~\ref{fig:ceen_dt_refinement}-(b) shows that the same refinement increases the total number of Adam updates by a factor of approximately 228 at $\epsilon=10^{-5}$. The corresponding wall-clock training time increases from $0.217$ to $46.086$~h, a factor of approximately 212. Fig.~\ref{fig:ceen_dt_refinement}-(c) also shows that the fraction of time steps satisfying the prescribed tolerance decreases as $h$ decreases, despite the increase in the average number of Adam updates per time step. Detailed numerical results are provided in Table~\ref{tab:ceen_dt_budget} in Appendix~A.
    
    These findings motivate higher-order temporal integration, which can achieve a given accuracy at a larger step size and thereby reduce the required number of time steps.

\subsection{Local training accuracy and optimization cost}\label{subsec:ceen_optimization_cost}
\begin{figure}[!htbp]
        \centering
        \includegraphics[width=\linewidth]{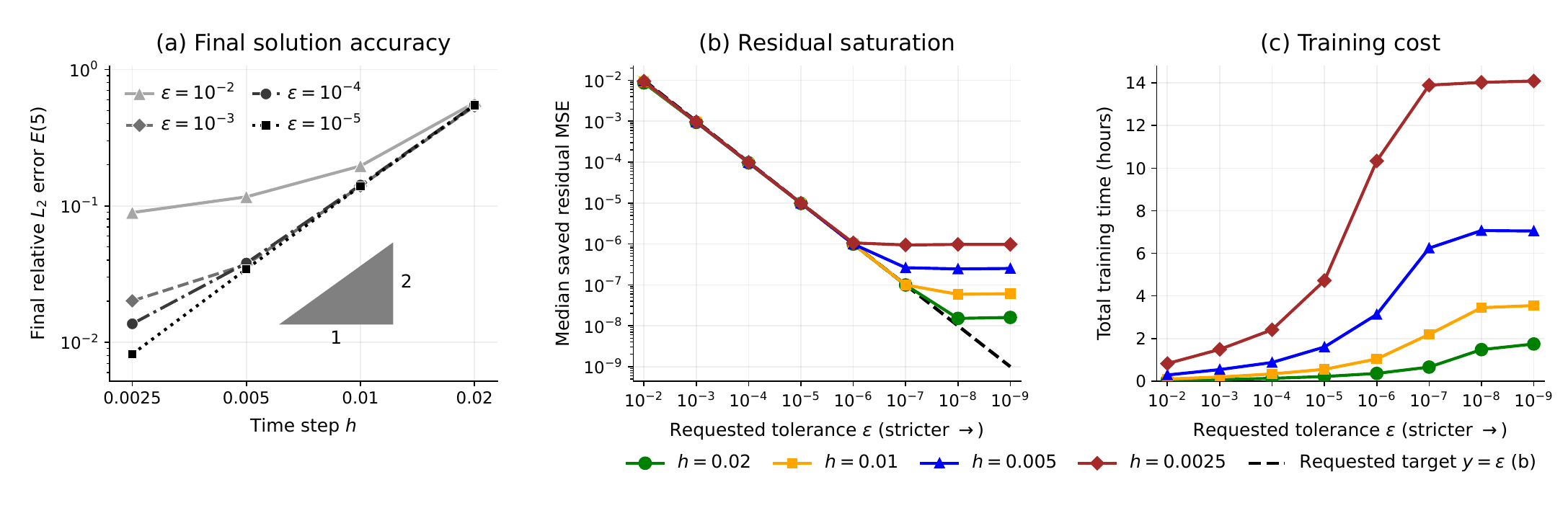}
        \caption{Tolerance sweep for trapezoidal CEENs on the convection equation at $T = 5$ using four time-step sizes and eight tolerances. (a) Final relative $L_2$ error $E(5)$ versus $h$ for four selected tolerances from $10^{-2}$ to $10^{-5}$. The triangle indicates the second-order reference slope. (b) Median residual MSE over time steps. The dashed line indicates the prescribed tolerance. (c) Total training time.}
        \label{fig:ceen_optimization_attainment}
    \end{figure}

    When the temporal discretization error is sufficiently small, the accuracy of local training can limit further improvement in the CEENs approximation, as suggested by Eq.~\eqref{eq:ceen_review_global_error}. To examine this effect, we vary $\epsilon$ at each of four step sizes for the same convection problem at $T=5$. Fig.~\ref{fig:ceen_optimization_attainment}-(a) shows that the final error $E(5)$ is relatively insensitive to $\epsilon$ at $h=0.02$ but becomes more sensitive as $h$ decreases. For $\epsilon=10^{-5}$, the error decreases approximately as $h^2$, while the improvement becomes limited at smaller step sizes with $\epsilon=10^{-2}$. These results suggest that a sufficiently small training tolerance $\epsilon$ is required to recover the formal temporal order of the underlying time integration scheme.

    However, setting a smaller tolerance does not guarantee that Adam can reduce the local residual MSE to that level~\cite{rathore2024challenges,urban2025unveiling}. As shown in Fig.~\ref{fig:ceen_optimization_attainment}-(b) and (c), tightening $\epsilon$ from $10^{-5}$ to $10^{-9}$ at $h=0.0025$ increases the total training time from $4.72$ to $14.09$~h, while the median residual MSE levels off near $10^{-6}$. The final solution error remains nearly unchanged over this range (Table~\ref{tab:ceen_optimization_attainment_transposed} in Appendix~A). These results highlight the need for local optimization methods that attain the required residual accuracy at an acceptable computational cost.

%
%
\section{High-order CEENs with quasi-Newton optimization}\label{sec:highorder_ceen}
    The results in Section~\ref{sec:ceen} motivate improving temporal discretization and local training together. Higher-order integration can reduce temporal error at a larger step size, but this advantage can be obscured when the local networks are not trained with sufficient accuracy. Accurate long-time integration therefore requires both an appropriate temporal discretization and sufficiently accurate local training at an acceptable computational cost.

    HiQ-CEEN combines high-order temporal integration schemes with quasi-Newton optimization while retaining the sequential training structure of CEENs. The time integrator determines the local residual loss, and the optimizer determines how that loss is minimized. Higher-order schemes introduce additional stage computations, while quasi-Newton methods can require more computational cost per iteration than Adam. We therefore assess efficiency through total training time at a prescribed final PDE accuracy, including initial condition training and all subsequent local training.

\subsection{High-order temporal discretization in CEENs}\label{subsec:highorder_scheme}
\subsubsection{Construction of high-order local losses}\label{subsubsec:hiq_local_loss}
    The original CEENs formulation approximates the time integral of the governing PDE using the second-order trapezoidal rule and constructs a local training loss from the resulting residual~\cite{jung2024ceens}. Here, we extend this construction to higher-order temporal discretizations using multistage IRK schemes. The one-step structure of IRK preserves CEENs' ability to start integration directly from the learned initial condition, avoiding the additional starting values required by multistep methods.
    
    Integrating the governing PDE in Eq.~\eqref{eq:ceen_review_pde} over the subinterval $[t_n,t_{n+1}]$ gives the endpoint relation:
    \begin{equation}\label{eq:integral_form}
        \begin{aligned}
            u(\cdot,t_{n+1})
            &=u(\cdot,t_n)-\int_{t_n}^{t_{n+1}} \mathcal{N}[u(\cdot,t)]\,dt\\
            &=u(\cdot,t_n)-h\int_0^1 \mathcal{N}[u(\cdot,t_n+\tau h)]\,d\tau.
        \end{aligned}
    \end{equation}
    Here, an $s$-stage Runge--Kutta (RK) method approximates the time integral by evaluating $\mathcal{N}$ at the stage times $t_n+c_i h$, $i=1,\ldots,s$, and weighting these evaluations by $b_i$:
    \begin{equation}\label{eq:integral_form_approx}
        \int_0^1 \mathcal{N}[u(\cdot,t_n+\tau h)]\,d\tau
        \approx \sum_{i=1}^{s}b_i\mathcal{N}[u(\cdot,t_n+c_i h)].
    \end{equation}

    The endpoint approximation requires the solution at each stage time. To obtain a relation for the $i$th stage, we integrate the same PDE over $[t_n,t_n+c_i h]$ and approximate the integral at the same nodes using weights $a_{ij}$. This gives
    \begin{equation}\label{eq:hiq_stage_integral}
        \begin{aligned}
            u(\cdot,t_n+c_i h)
            &=u(\cdot,t_n)-h\int_0^{c_i} \mathcal{N}[u(\cdot,t_n+\tau h)]\,d\tau\\
            &\approx u(\cdot,t_n)-h\sum_{j=1}^{s}a_{ij}\mathcal{N}[u(\cdot,t_n+c_j h)],
            \qquad i=1,\ldots,s.
        \end{aligned}
    \end{equation}

    Let $u_n$ denote the numerical solution at $t_n$ and $Y_{n,i}$ the numerical stage state at $t_n+c_i h$, i.e., $Y_{n,i}\approx u(\cdot,t_n+c_i h)$. Replacing the exact solution values in Eq.~\eqref{eq:integral_form} and Eq.~\eqref{eq:hiq_stage_integral} by the corresponding numerical endpoint and stage states gives
    \begin{equation}\label{eq:hiq_irk_equations}
        \begin{aligned}
            u_{n+1}&=u_n-h\sum_{j=1}^{s}b_j\mathcal{N}[Y_{n,j}],\\
            Y_{n,i}&=u_n-h\sum_{j=1}^{s}a_{ij}\mathcal{N}[Y_{n,j}],
                &&i=1,\ldots,s.
        \end{aligned}
    \end{equation}
    In an IRK method, the stage equations depend implicitly on the unknown stage states~\cite{raissi2019physics,akrivis2025runge}. The matrix $A=(a_{ij})$, weights $b=(b_j)$, and nodes $c=(c_i)$ form the Butcher tableau, which specifies the scheme~\cite{butcher2016numerical}. For a collocation scheme, $a_{ij}$ and $b_j$ are obtained by integrating the interpolation basis associated with the chosen nodes over $[0,c_i]$ and $[0,1]$, respectively.

    \emph{Remark (Trapezoidal CEENs).} The trapezoidal rule used in the original CEENs formulation can be viewed as a second-order, two-stage IRK method~\cite{hairer1996solving}. It uses $c_1=0$, $c_2=1$, $a_{11}=a_{12}=0$, $a_{21}=a_{22}=1/2$, and $b_1=b_2=1/2$. Thus $Y_{n,1}=u_n$ and $Y_{n,2}=u_{n+1}$, and the endpoint equation recovers the trapezoidal update underlying Eq.~\eqref{eq:ceen_review_integral}.

    HiQ-CEEN uses the IRK relations in Eq.~\eqref{eq:hiq_irk_equations} to define the residuals for local training. As in CEENs, we approximate the solution at each time $t_n$ by a spatial neural network $U_n(x;\theta_n)\approx u(x,t_n)$. Within each time step, we also represent each numerical stage state $Y_{n,i}$ of the IRK scheme by a spatial neural network $Y_{n,i}(x;\theta_{n,i})$. Substituting the networks into Eq.~\eqref{eq:hiq_irk_equations} and normalizing the defects by $h$ as in Section~\ref{subsec:ceen_review} gives the residuals:
    \begin{equation}\label{eq:hiq_analysis_residuals}
        \begin{aligned}
            r_{n,0}&=\frac{U_{n+1}-U_n}{h}
                +\sum_{j=1}^{s}b_j\mathcal{N}[Y_{n,j}],\\
            r_{n,i}&=\frac{Y_{n,i}-U_n}{h}
                +\sum_{j=1}^{s}a_{ij}\mathcal{N}[Y_{n,j}],
                &&i=1,\ldots,s.
        \end{aligned}
    \end{equation}

    Let $\mathcal{I}$ index the residuals included in the local loss. For a stiffly accurate scheme, the last stage supplies the endpoint ($Y_{n,s}=U_{n+1}$), so $r_{n,0}=r_{n,s}$ and $\mathcal{I}=\{1,\ldots,s\}$. When a separate endpoint network is trained, its residual is included at index $0$, giving $\mathcal{I}=\{0,1,\ldots,s\}$. We collect the trainable parameters of the stage networks and any separate endpoint network in $\Theta_{n+1}$. With $m=|\mathcal{I}|$, the local training loss is
    \begin{equation}\label{eq:hiq_local_loss}
        \mathcal{L}^{\mathrm{res}}_n(\Theta_{n+1};\bar\theta_n)
        =\frac{1}{m}\sum_{i\in\mathcal{I}}
        \|r_{n,i}\|^{2}.
    \end{equation}
    Here $\|\cdot\|^2$ denotes the MSE over the spatial training grid $X_{\mathrm{train}}$.

    At each interval $[t_n,t_{n+1}]$, the preceding network $U_n$ is fixed at its trained parameters $\bar\theta_n$, and all unknown parameters in $\Theta_{n+1}$ are optimized jointly. Once the local training is finished, its endpoint approximation $U_{n+1}$ becomes the fixed input for the next interval, preserving temporal causality. We evaluate the spatial derivatives in $\mathcal{N}$ by automatic differentiation. Boundary conditions can enter through a boundary loss as in Eq.~\eqref{eq:ceen_review_step_loss}, or through the network architecture as in the periodic networks used here~\cite{dong2021method}. Section~\ref{subsubsec:irk_choice} describes the four IRK schemes implemented within this formulation.

\subsubsection{Selected implicit Runge--Kutta schemes}\label{subsubsec:irk_choice}

    We use four IRK schemes to examine how temporal order and integrator properties affect accuracy and training cost: Radau IIA of order three (Radau3), Gauss--Legendre of order four (Gauss4), Lobatto IIIC of order four (Lobatto4), and Radau IIA of order five (Radau5)~\cite{hairer1996solving,butcher2016numerical}. The numerical suffix denotes the order rather than the number of stages. Radau3 and Radau5 provide an order comparison within the same family, whereas Gauss4 and Lobatto4 allow comparison at the same order with different stage counts and damping properties. Table~\ref{tab:hiq_irk_methods} summarizes these methods, and their Butcher tableaux are provided in Appendix~B.

    \begin{table}[!htbp]
        \centering
        \caption{IRK methods used in HiQ-CEEN. The $m$ trainable networks per interval include a separate endpoint network only for Gauss4. Stability properties refer to exactly solved RK equations.}
        \label{tab:hiq_irk_methods}
        \small
        \setlength{\tabcolsep}{4pt}
        \begin{tabular}{llcccll}
            \hline
            Method & Family & $p$ & $s$ & $m$ & Endpoint & Stability \\
            \hline
            Radau3 & Radau IIA & 3 & 2 & 2 & $Y_{n,2}$ & A- and L-stable \\
            Gauss4 & Gauss--Legendre & 4 & 2 & 3 & Separate network & A-stable \\
            Lobatto4 & Lobatto IIIC & 4 & 3 & 3 & $Y_{n,3}$ & A- and L-stable \\
            Radau5 & Radau IIA & 5 & 3 & 3 & $Y_{n,3}$ & A- and L-stable \\
            \hline
        \end{tabular}
    \end{table}

    The endpoint approximation determines the number of networks trained in each time interval $[t_n,t_{n+1}]$. For a stiffly accurate method, $a_{sj}=b_j$ and $c_s=1$, so the last stage directly provides the endpoint approximation, $U_{n+1}=Y_{n,s}$, and the endpoint residual coincides with the last-stage residual, $r_{n,0}=r_{n,s}$. Radau3, Lobatto4, and Radau5 therefore require only $s$ stage networks, which are trained jointly using the residuals indexed by $\mathcal{I}=\{1,\ldots,s\}$. On the other hand, for Gauss4 that is not stiffly accurate, we use a separate endpoint network $U_{n+1}$ and jointly train $s+1$ networks using the coupled residuals indexed by $\mathcal{I}=\{0,1,\ldots,s\}$. The additional network represents the endpoint approximation and does not contribute another stage to the IRK sums.

    Integrator selection must also account for the PDE dynamics, since accumulated phase and amplitude errors matter for transport and dispersion, whereas dissipative dynamics require appropriate damping~\cite{durran2010numerical}. For the scalar test equation $v'=\lambda v$, the amplification factor $R(z)$, $z=h\lambda$, characterizes these properties~\cite{hairer1996solving}. All four methods are A-stable, satisfying $|R(z)|\leq1$ for $\operatorname{Re}z\leq0$; Radau3, Lobatto4, and Radau5 are also L-stable, with $R(z)\to0$ as $z\to-\infty$, strongly damping rapidly decaying components. Gauss4 is not L-stable and satisfies $|R(i\omega h)|=1$ for real $\omega$, preserving the amplitude of oscillatory test solutions while generally introducing phase error. These stability properties refer to exactly solved RK equations.

    At a fixed final time $T$, the trapezoidal discretization used in the original CEENs contributes an $O(h^2)$ term to the error bound in Eq.~\eqref{eq:ceen_review_global_error}. For a $p$th-order IRK scheme, the corresponding temporal discretization term is expected to be $O(h^p)$ under suitable regularity and stability assumptions~\cite{hairer1996solving,butcher2016numerical}.

\subsection{Quasi-Newton optimization of local CEENs problems}\label{subsec:highorder_optimization}
    Realizing the accuracy gains of high-order time integration in the learned solution requires sufficiently small local residuals. In the vanilla CEENs experiments in Fig.~\ref{fig:ceen_optimization_attainment}, Adam often fails to satisfy the stricter residual-MSE tolerances. In HiQ-CEEN, the IRK residuals in Eq.~\eqref{eq:hiq_analysis_residuals} couple the parameters of multiple spatial networks, so the Gauss--Newton matrix of the local loss in Eq.~\eqref{eq:hiq_local_loss} generally contains nonzero off-diagonal blocks. We therefore use dense quasi-Newton optimization to solve the local training problems in HiQ-CEEN. In contrast to Adam, which scales the update separately for each parameter, the quasi-Newton optimizer in HiQ-CEEN uses a dense inverse-Hessian approximation to account for these interactions when forming the search direction.

    Let $\mathbf{g}_k=\nabla_{\Theta_{n+1}}\mathcal{L}_n^{\mathrm{res}}(\Theta_{n+1}^{(k)};\bar{\theta}_n)$ denote the gradient of the local loss at iteration $k$ and $H_k$ the inverse-Hessian approximation. The search direction and parameter update are given by
    \begin{equation}\label{eq:hiq_ssbfgs_step}
        \mathbf{d}_k=-H_k\mathbf{g}_k,
        \qquad
        \Theta_{n+1}^{(k+1)}
        =\Theta_{n+1}^{(k)}+\alpha_k\mathbf{d}_k,
    \end{equation}
    where the step length $\alpha_k>0$ is selected by a strong-Wolfe line search.

    We use self-scaled Broyden (SSBroyden) as the primary optimizer, with the SSBroyden2 parameter-selection rule described in~\cite{urban2025unveiling,jnini2026curvature}. After accepting a parameter step, we compute the parameter change and gradient difference,
    \begin{equation}\label{eq:hiq_qn_differences}
        \mathbf{s}_k=\Theta_{n+1}^{(k+1)}-\Theta_{n+1}^{(k)},
        \qquad
        \mathbf{y}_k=\mathbf{g}_{k+1}-\mathbf{g}_k.
    \end{equation}
    For a symmetric positive-definite approximation $H_k$ and a pair $(\mathbf{s}_k,\mathbf{y}_k)$ satisfying $\mathbf{y}_k^\top\mathbf{s}_k>0$, the SSBroyden update is given by
    \begin{equation}\label{eq:hiq_ssbroyden_update}
        H_{k+1}
        =\frac{1}{\tau_k}
        \left[
            H_k
            -\frac{H_k\mathbf{y}_k\mathbf{y}_k^\top H_k}
                {\mathbf{y}_k^\top H_k\mathbf{y}_k}
            +\phi_k\mathbf{v}_k\mathbf{v}_k^\top
        \right]
        +\frac{\mathbf{s}_k\mathbf{s}_k^\top}
            {\mathbf{y}_k^\top\mathbf{s}_k},
    \end{equation}
    where
    \begin{equation}\label{eq:hiq_ssbroyden_v}
        \mathbf{v}_k
        =\sqrt{\mathbf{y}_k^\top H_k\mathbf{y}_k}
        \left(
            \frac{\mathbf{s}_k}{\mathbf{y}_k^\top\mathbf{s}_k}
            -\frac{H_k\mathbf{y}_k}{\mathbf{y}_k^\top H_k\mathbf{y}_k}
        \right).
    \end{equation}
    Here, $\tau_k>0$ controls the scaling, and $\phi_k$ determines the Broyden correction.
    The updated matrix satisfies the inverse secant condition $H_{k+1}\mathbf{y}_k=\mathbf{s}_k$. Appendix~C describes the self-scaled Broyden family, the line-search conditions, and the numerical safeguards.
    
    The coupled IRK residuals and the limited number of parameters trained per local problem make dense quasi-Newton optimization practical in HiQ-CEEN. For a fixed network architecture and IRK scheme, the dimension of $H_k$ is independent of the total number of time steps. In our experiments, the number of parameters per interval is small enough to keep dense matrix storage and updates manageable. 
    
\subsection{Error analysis and training algorithm}\label{subsec:highorder_algorithm}
    We extend the preceding CEENs error analysis in Eq.~\eqref{eq:ceen_review_global_error} to an IRK formulation of order $p$, allowing for an initial approximation error instead of assuming an exactly represented initial condition. Define $e_n=\|U_n-u(\cdot,t_n)\|_{L^2(\Omega)}$, with $e_0=\|U_0-g\|_{L^2(\Omega)}$. We assume sufficiently regular solutions and that every local residual loss satisfies the prescribed residual-MSE tolerance $\epsilon$. Relating the residual MSE on the spatial training grid to the squared continuous residual norm involves a spatial quadrature error~\cite[Section~2.2]{mishra2023estimates}. At the optimized parameters $\bar\Theta_{n+1}$, we assume that this quadrature error is sufficiently small for the residual tolerance to imply
    \begin{equation}\label{eq:hiq_analysis_spatial_control}
        \rho_n=\max_{i\in\mathcal{I}}\|r_{n,i}\|_{L^2(\Omega)}
        \le C_\Omega\sqrt{\epsilon},
        \qquad n=0,\ldots,N-1,
    \end{equation}
    where factor $C_\Omega$ accounts for spatial residual control and loss normalization.
    
    Let $\Phi_h(U_n)$ denote the numerical solution at $t_{n+1}$ obtained by solving the IRK equations exactly, starting from the learned solution $U_n$. Hundsdorfer and Spijker~\cite{hundsdorfer1987algebraic} analyze the solvability of the IRK stage equations and their sensitivity to internal perturbations. For the local IRK problem considered here, we assume well-posedness and internal stability and impose the endpoint perturbation bound
    \begin{equation}\label{eq:hiq_analysis_internal_stability}
        \|U_{n+1}-\Phi_h(U_n)\|_{L^2(\Omega)}
        \le K_{\mathrm{IRK}}h\rho_n
        \le K_{\mathrm{IRK}}C_\Omega h\sqrt{\epsilon}.
    \end{equation}

    For error propagation and temporal consistency~\cite{hairer1996solving,butcher2016numerical}, we assume
    \begin{equation}\label{eq:hiq_analysis_stability_consistency}
        \begin{aligned}
            \|\Phi_h(U_n)-\Phi_h(u(\cdot,t_n))\|_{L^2(\Omega)}
                &\le(1+\kappa h)e_n,\\
            \|\Phi_h(u(\cdot,t_n))-u(\cdot,t_{n+1})\|_{L^2(\Omega)}
                &\le C_p h^{p+1},
        \end{aligned}
    \end{equation}
    Here $\kappa\geq0$, and $C_\Omega$, $K_{\mathrm{IRK}}$, $\kappa$, and $C_p$ are independent of $h$ and $\epsilon$ uniformly over the considered trajectories at fixed $T$. Eq.~\eqref{eq:hiq_analysis_internal_stability} bounds the local training contribution, including incomplete optimization and limitations of the neural representation through their effect on the residual.

    These assumptions separate the next-step error into the local training contribution, the propagated error from the preceding step, and the temporal discretization contribution. Inserting $\Phi_h(U_n)$ and $\Phi_h(u(\cdot,t_n))$ and applying the triangle inequality gives
    \begin{equation}\label{eq:hiq_analysis_split_detail}
        \begin{aligned}
            e_{n+1}\leq{}&\|U_{n+1}-\Phi_h(U_n)\|_{L^2(\Omega)}\\
                &+\|\Phi_h(U_n)-\Phi_h(u(\cdot,t_n))\|_{L^2(\Omega)}\\
                &+\|\Phi_h(u(\cdot,t_n))-u(\cdot,t_{n+1})\|_{L^2(\Omega)}.
        \end{aligned}
    \end{equation}
    Substituting Eqs.~\eqref{eq:hiq_analysis_internal_stability} and~\eqref{eq:hiq_analysis_stability_consistency} yields the recurrence
    \begin{equation}\label{eq:hiq_analysis_recurrence}
        e_{n+1}\le(1+\kappa h)e_n
        +\underbrace{K_{\mathrm{IRK}}C_\Omega h\sqrt{\epsilon}}_{\text{local training}}
        +\underbrace{C_p h^{p+1}}_{\text{temporal discretization}}.
    \end{equation}

    Iterating this recurrence over $N$ steps gives the final-time error bound. Writing $a=K_{\mathrm{IRK}}C_\Omega\sqrt{\epsilon}+C_ph^p$, we obtain
    \begin{align}
        e_N=e(T)&\leq(1+\kappa h)^N e_0
            +ha\sum_{j=0}^{N-1}(1+\kappa h)^j,
            \label{eq:hiq_analysis_accumulation_detail}\\
        &\leq S(T)\left[e_0+K_{\mathrm{IRK}}C_\Omega T\sqrt{\epsilon}
            +C_pTh^p\right],
            \qquad S(T)=e^{\kappa T}.
            \label{eq:hiq_analysis_uniform_error}
    \end{align}
    The last inequality uses $Nh=T$ and $(1+\kappa h)^j\leq e^{\kappa T}$ for $0\leq j\leq N$. Thus, the local contributions $h\sqrt{\epsilon}$ and $h^{p+1}$ accumulate into terms proportional to $\sqrt{\epsilon}$ and $h^p$ at fixed $T$, alongside the propagated initial error. With exact initial data and $p=2$, the bound recovers the form of Eq.~\eqref{eq:ceen_review_global_error}.

    The bound explains why the benefit of higher-order integration depends on sufficiently accurate local training and initial condition approximation. At fixed final time, the intended temporal order is preserved in the bound when the initial and training contributions decrease at least as rapidly as the temporal contribution.

    \begin{figure}[!htbp]
        \centering
        \includegraphics[width=\linewidth]{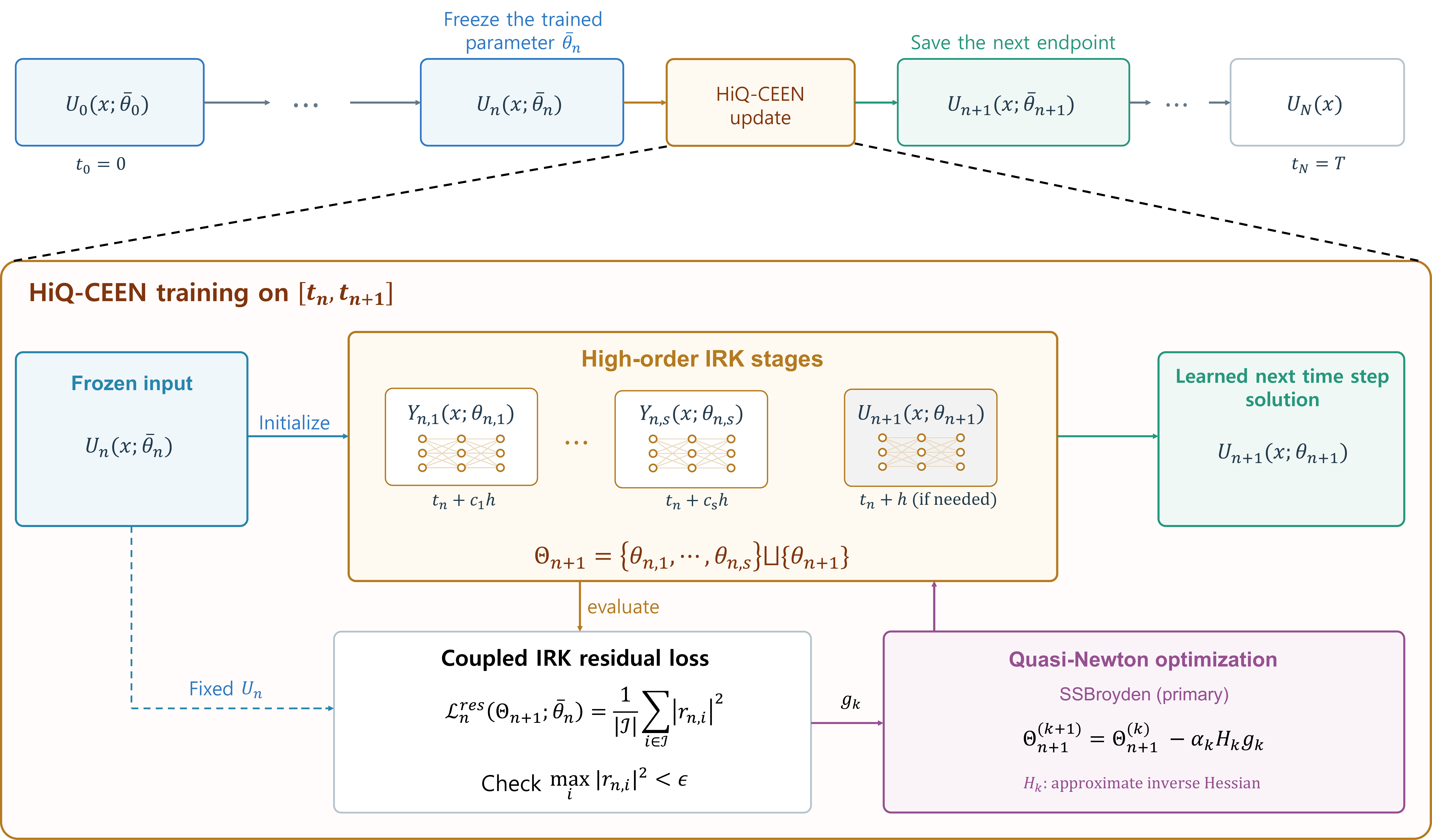}
        \caption{Sequential training in HiQ-CEEN. The top row shows how the trained solution advances from the initial condition to the final time. The enlarged view illustrates the HiQ-CEEN training procedure on a single time interval. The fixed solution network initializes the IRK stage networks and, when needed, a separate endpoint network. These networks are trained jointly by minimizing the coupled IRK residual loss with quasi-Newton optimization. The learned endpoint becomes the fixed input for the next time step.}
        \label{fig:hiq_ceen_schematic}
    \end{figure}

    \begin{algorithm}[!htbp]
        \caption{Training of HiQ-CEEN}
        \label{alg:highorder_ceen}
        \textbf{Input:} IRK tableau $(A,b,c)$, $h$, $N$, initial condition $g$,
        training grid $X_{\mathrm{train}}$, tolerances $\epsilon_{\mathrm{IC}},\epsilon$.
        \begin{algorithmic}[1]
            \State Initialize and train $\theta_0$ using $\mathcal{L}^{\mathrm{ic}}$ with target $\epsilon_{\mathrm{IC}}$; $\bar\theta_0\leftarrow\theta_0$.
            \For{$n=0,\ldots,N-1$}
                \State $\Theta_{n+1}^{(0)}\leftarrow(\bar\theta_n)_{i\in\mathcal{I}}$, $H_0\leftarrow I$, $k\leftarrow0$.
                \State $\mathcal{L}^{\mathrm{res}}_n(\Theta_{n+1};\bar\theta_n)=\dfrac{1}{m}\sum_{i\in\mathcal{I}}\|r_{n,i}\|^2$ using Eq.~\eqref{eq:hiq_analysis_residuals}.
                \While{$\max_{i\in\mathcal{I}}\|r_{n,i}\|^2>\epsilon$ }
                    \State $\mathbf{g}_k\leftarrow\nabla_{\Theta_{n+1}}\mathcal{L}^{\mathrm{res}}_n(\Theta_{n+1}^{(k)};\bar\theta_n)$, $\mathbf{d}_k\leftarrow-H_k\mathbf{g}_k$.
                    \State $\alpha_k\leftarrow\text{line search}$, $\Theta_{n+1}^{(k+1)}\leftarrow\Theta_{n+1}^{(k)}+\alpha_k\mathbf{d}_k$.
                    \State Update $H_{k+1}$ by the quasi-Newton rule; $k\leftarrow k+1$.
                \EndWhile
                \State Restore the best iterate; stop if acceptance checks fail.
                \State Freeze $U_{n+1}(\cdot;\bar\theta_{n+1})$ using the endpoint rule in Section~\ref{subsubsec:irk_choice}.
            \EndFor
        \end{algorithmic}
        \par\textbf{Output:} Learned networks $\{U_n\}_{n=0}^{N}$.
    \end{algorithm}

    Fig.~\ref{fig:hiq_ceen_schematic} provides a schematic overview of HiQ-CEEN. After fitting $U_0$ to the initial condition, we keep $U_n$ fixed on each interval $[t_n,t_{n+1}]$ and use its trained parameters $\bar\theta_n$ to initialize the stage networks and any separate endpoint network. We then train these networks jointly by minimizing the averaged residual loss in Eq.~\eqref{eq:hiq_local_loss}. To check whether every residual meets the prescribed tolerance, we use the largest residual MSE as the convergence criterion:
    \begin{equation}\label{eq:hiq_local_monitor}
        \max_{i\in\mathcal{I}}\|r_{n,i}\|^2\leq\epsilon,
    \end{equation}
    where $\epsilon$ denotes the prescribed residual-MSE tolerance. The resulting endpoint network $U_{n+1}$ is held fixed for the next interval, and this procedure is repeated until the final time. Algorithm~\ref{alg:highorder_ceen} summarizes the training procedure.

    The numerical experiments in Section~\ref{sec:numerical_results} examine temporal convergence and sensitivity to the local training tolerance using the achieved residuals and solution errors. They also compare total training time at prescribed final solution accuracy to evaluate the computational benefit of combining higher-order integration with quasi-Newton optimization.

%
%
\section{Numerical Results}\label{sec:numerical_results}
    We evaluate HiQ-CEEN on three one-dimensional problems, namely convection, KdV, and Schr\"odinger, and two two-dimensional problems, namely Allen--Cahn and Burgers equations. Together, they cover transport, dispersion, and diffusion in one and two spatial dimensions. We vary the time step $h$ and local residual-MSE tolerance $\epsilon$ to assess temporal convergence and training cost. We also extend the one-dimensional integrations to $T=100$ and examine how time integration and local training affect stability.

    We compare HiQ-CEEN with CEENs~\cite{jung2024ceens}, Causal PINN~\cite{wang2022respecting}, TINNs~\cite{dai2026tinns}, and TENG~\cite{chen2024teng}. The TENG variants use Heun's method and the classical fourth-order RK method (RK4) and are denoted TENG-Heun and TENG-RK4, respectively. The baseline CEENs use Adam, following the original formulation. For the Schr\"odinger equation, we also train CEENs with SSBroyden, the optimizer used in HiQ-CEEN, to assess the effects of the optimizer and time integrator separately. For problems with periodic boundary conditions, we enforce periodicity by embedding the spatial coordinates with Fourier features~\cite{dong2021method}. All experiments reported in this section were run on a single NVIDIA A100 GPU with 40 GB of memory. Appendix~D provides further details on the training and evaluation protocols for HiQ-CEEN and the baselines.

    We measure solution accuracy against exact or reference solutions using the relative $L_2$ error $E(T)$ at the final time. For long-time integrations, we also report the relative $L_2$ error $E_{[0,T]}$ over the full space-time domain. For the Schr\"odinger equation, the main accuracy comparisons use the amplitude $|\psi|$. We measure computational cost using wall-clock training time.

    Table~\ref{tab:hceen_accuracy_cost_transposed} compares training times at a prescribed accuracy, with $T=5$ for the one-dimensional problems and $T=4$ for the two-dimensional problems. For each method and problem, we report the shortest recorded training time among the tested settings satisfying $E(T)<10^{-3}$. For TINNs, we also consider intermediate training epochs at which the solution is evaluated over the full time interval. HiQ-CEEN with Radau5 records the shortest training time among the qualifying runs for all three one-dimensional problems. Table~\ref{tab:hceen_long_time_overview} shows that HiQ-CEEN with Radau5 also integrates all three problems to $T=100$ with final relative errors of order $10^{-3}$. Detailed results for all 35 long-time experiments with different time-step sizes and stage tolerances are provided in Table~\ref{tab:appendix_f_long_time_combined} in Appendix~E.

    \begin{table}[!htbp]
        \centering
        \caption{Final relative $L_2$ errors and training times for the fastest tested setting satisfying $E(T)<10^{-3}$ for each method and problem. Here $T=5$ for one-dimensional problems and $T=4$ for two-dimensional problems.}
        \label{tab:hceen_accuracy_cost_transposed}
        \footnotesize
        \setlength{\tabcolsep}{3pt}
        \renewcommand{\arraystretch}{1.15}
        \resizebox{\linewidth}{!}{%
            \begin{tabular}{l|l|*{8}{c}}
                \hline
                \multirow{2}{*}{Problem} & \multirow{2}{*}{Metric}
                    & \multirow{2}{*}{\makecell{Causal\\PINN}}
                    & \multirow{2}{*}{TINNs}
                    & \multirow{2}{*}{\makecell{TENG-\\RK4}}
                    & \multirow{2}{*}{CEENs}
                    & \multicolumn{4}{c}{HiQ-CEEN} \\
                \cline{7-10}
                    & & & & & & Radau3 & Gauss4 & Lobatto4 & Radau5 \\
                \hline
                \multirow{2}{*}{Convection} & $E(T)$
                    & $9.947\mathrm{e}{-4}$ & $8.161\mathrm{e}{-4}$ & $3.179\mathrm{e}{-4}$ & NT
                    & $4.451\mathrm{e}{-4}$ & $8.386\mathrm{e}{-4}$ & $8.467\mathrm{e}{-5}$ & $9.125\mathrm{e}{-5}$ \\
                \cline{2-10}
                    & \makecell[l]{Training\\time (s)}
                    & $4\,875.3$ & $942.2$ & $106.6$ & --
                    & $206.9$ & $75.7$ & $133.0$ & $51.3$ \\
                \hline
                \multirow{2}{*}{KdV} & $E(T)$
                    & NT & NT & NT & $6.330\mathrm{e}{-4}$
                    & $2.293\mathrm{e}{-4}$ & $8.176\mathrm{e}{-4}$ & $1.929\mathrm{e}{-4}$ & $2.208\mathrm{e}{-4}$ \\
                \cline{2-10}
                    & \makecell[l]{Training\\time (s)}
                    & -- & -- & -- & $25\,058.7$
                    & $296.6$ & $122.2$ & $160.4$ & $87.7$ \\
                \hline
                \multirow{2}{*}{Schr\"odinger} & $E(T)$
                    & $3.296\mathrm{e}{-4}$ & $9.420\mathrm{e}{-4}$ & $2.777\mathrm{e}{-4}$ & $8.587\mathrm{e}{-4}$
                    & $2.125\mathrm{e}{-4}$ & $4.174\mathrm{e}{-5}$ & $5.481\mathrm{e}{-5}$ & $1.677\mathrm{e}{-4}$ \\
                \cline{2-10}
                    & \makecell[l]{Training\\time (s)}
                    & $6\,944.4$ & $612.6$ & $3\,836.2$ & $2\,106.0$
                    & $151.8$ & $136.1$ & $100.8$ & $44.6$ \\
                \hline
                \multirow{2}{*}{\makecell[l]{Allen--Cahn\\2D}} & $E(T)$
                    & NT & $3.573\mathrm{e}{-4}$ & $9.487\mathrm{e}{-4}$ & --
                    & $3.491\mathrm{e}{-4}$ & $2.047\mathrm{e}{-4}$ & $2.069\mathrm{e}{-4}$ & $2.057\mathrm{e}{-4}$ \\
                \cline{2-10}
                    & \makecell[l]{Training\\time (s)}
                    & -- & $14\,022.8$ & $369.7$ & --
                    & $33.9$ & $120.4$ & $136.3$ & $127.7$ \\
                \hline
                \multirow{2}{*}{\makecell[l]{Burgers\\2D}} & $E(T)$
                    & NT & NT & $3.232\mathrm{e}{-4}$ & --
                    & $9.079\mathrm{e}{-4}$ & $1.043\mathrm{e}{-4}$ & $9.500\mathrm{e}{-5}$ & $9.337\mathrm{e}{-5}$ \\
                \cline{2-10}
                    & \makecell[l]{Training\\time (s)}
                    & -- & -- & $1\,536.0$ & --
                    & $68.2$ & $194.1$ & $227.8$ & $218.6$ \\
                \hline
            \end{tabular}%
        }
        \par\smallskip
        \begin{minipage}{\linewidth}
            \footnotesize
            NT indicates that no tested setting meets the target. A dash denotes an unreported value.
        \end{minipage}
    \end{table}

    \begin{table}[!htbp]
        \centering
        \caption{Summary of long-time accuracy and training time of HiQ-CEEN with Radau5 at $T = 100$ for one-dimensional problems. Here $E(100)$ is the final relative $L_2$ error at $T=100$, and $E_{[0,100]}$ is the relative $L_2$ over whole space-time domain.}
        \label{tab:hceen_long_time_overview}
        \small
        \setlength{\tabcolsep}{5pt}
        \renewcommand{\arraystretch}{1.2}
        \begin{tabular}{llccccc}
            \hline
            Problem & Model & $h$ & $\epsilon_{\mathrm{stage}}$ & $E(100)$ & $E_{[0,100]}$ & \makecell{Training\\time (s)} \\
            \hline
            Convection & HiQ-CEEN, Radau5 & $0.025$ & $10^{-6}$ & $2.9560\times10^{-3}$ & $2.2197\times10^{-3}$ & $407.3$ \\
            KdV & HiQ-CEEN, Radau5 & $0.025$ & $10^{-7}$ & $2.4057\times10^{-3}$ & $1.1735\times10^{-3}$ & $1\,819.6$ \\
            Schr\"odinger & HiQ-CEEN, Radau5 & $0.04$ & $10^{-7}$ & $4.7051\times10^{-3}$ & $4.5804\times10^{-3}$ & $1\,004.5$ \\
            \hline
        \end{tabular}
    \end{table}
%
%
\subsection{Convection equation}\label{subsec:numerical_convection}
    The first example evaluates HiQ-CEEN's temporal accuracy, training cost, and long-time performance on a linear transport benchmark. The convection equation takes the form
    \begin{equation}\label{eq:numerical_convection}
        \begin{aligned}
            &u_t+15u_x=0,\quad x\in[0,2\pi],\quad t\in(0,T],\\
            &u(x,0)=\sin x,\\
            &u(0,t)=u(2\pi,t),\\
            &u_x(0,t)=u_x(2\pi,t).
        \end{aligned}
    \end{equation}
    Since the exact solution $u(x,t)=\sin(x-15t)$ is available, we can directly evaluate solution errors and estimate the temporal convergence order. We first assess temporal convergence and training cost at $T=5$, then extend the integration to $T=100$ to evaluate long-time accuracy. We use $N_x=65$ uniformly spaced spatial points for training, with further details provided in Appendix~D.
    
    \begin{figure}[!htbp]
        \centering
        \includegraphics[width=0.75\linewidth]{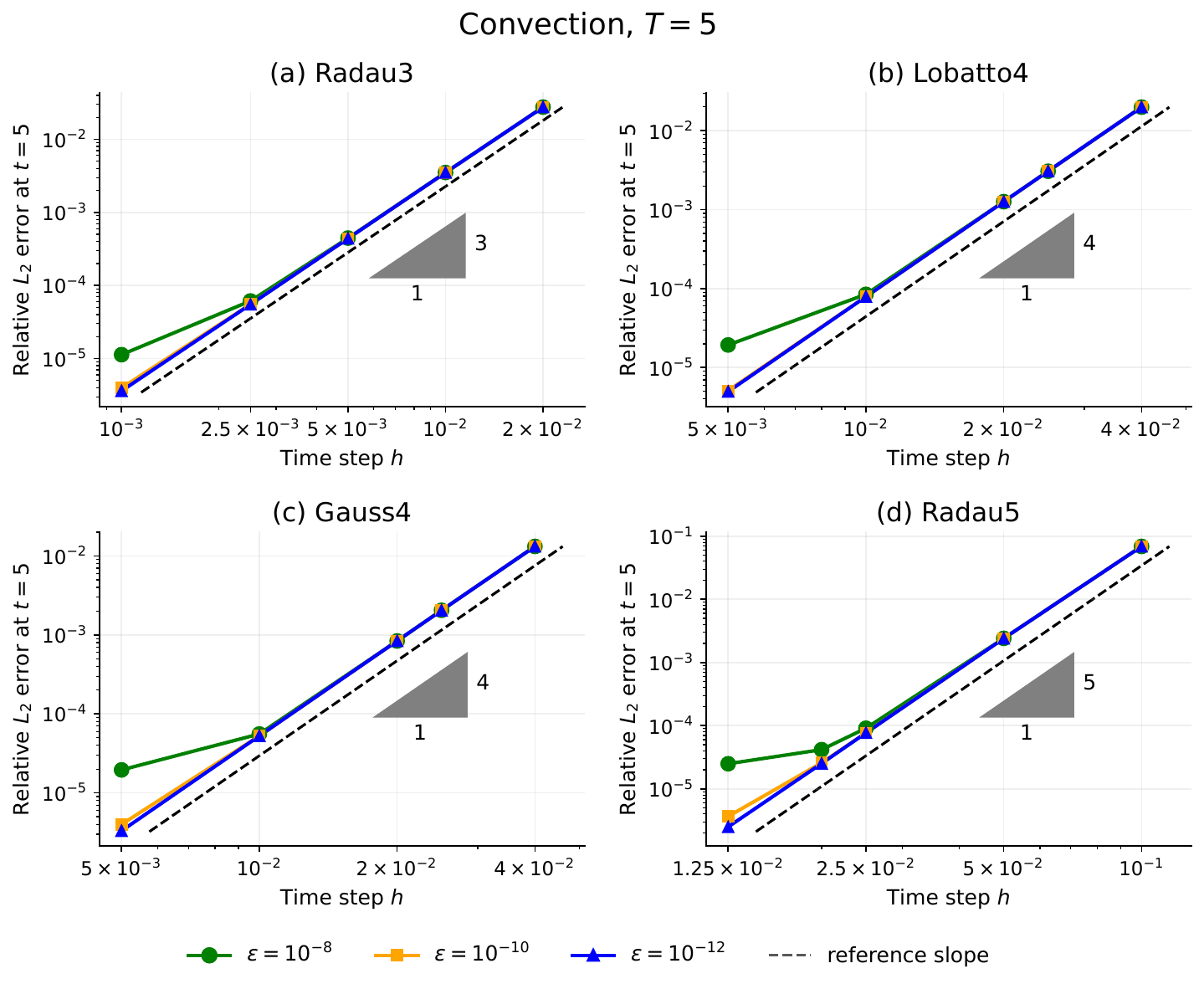}
        \caption{Temporal convergence and tolerance sensitivity of HiQ-CEEN for convection at $T=5$. Panels (a)--(d) plot the final relative $L_2$ error $E(5)$ against $h$ for Radau3, Lobatto4, Gauss4, and Radau5, respectively. Colors and markers distinguish the tolerances $\epsilon\in\{10^{-8},10^{-10},10^{-12}\}$. Dashed lines indicate the corresponding reference orders $p=3,4,4,5$, respectively. Tighter tolerances allow the expected convergence trends to persist at smaller time steps.}
        \label{fig:hceen_convection_order}
    \end{figure}

    \paragraph{Temporal accuracy}
    Fig.~\ref{fig:hceen_convection_order} compares the temporal order of convergence of the four IRK schemes at $T=5$. Each scheme is tested with five step sizes and three stage tolerances, $\epsilon\in\{10^{-8}, 10^{-10}, 10^{-12}\}$. At $\epsilon=10^{-12}$, the errors decrease approximately as $h^3$, $h^4$, $h^4$, and $h^5$ for Radau3, Lobatto4, Gauss4, and Radau5, respectively. With the looser tolerance $\epsilon=10^{-8}$, the improvement weakens at small $h$, indicating a tolerance-dependent error floor. Tightening $\epsilon$ lowers this floor and allows further accuracy gains. This behavior is consistent with Eq.~\eqref{eq:hiq_analysis_uniform_error}: local training must be sufficiently accurate to preserve the benefit of reducing the temporal discretization error.

    \begin{figure}[!htbp]
        \centering
        \includegraphics[width=0.6\linewidth]{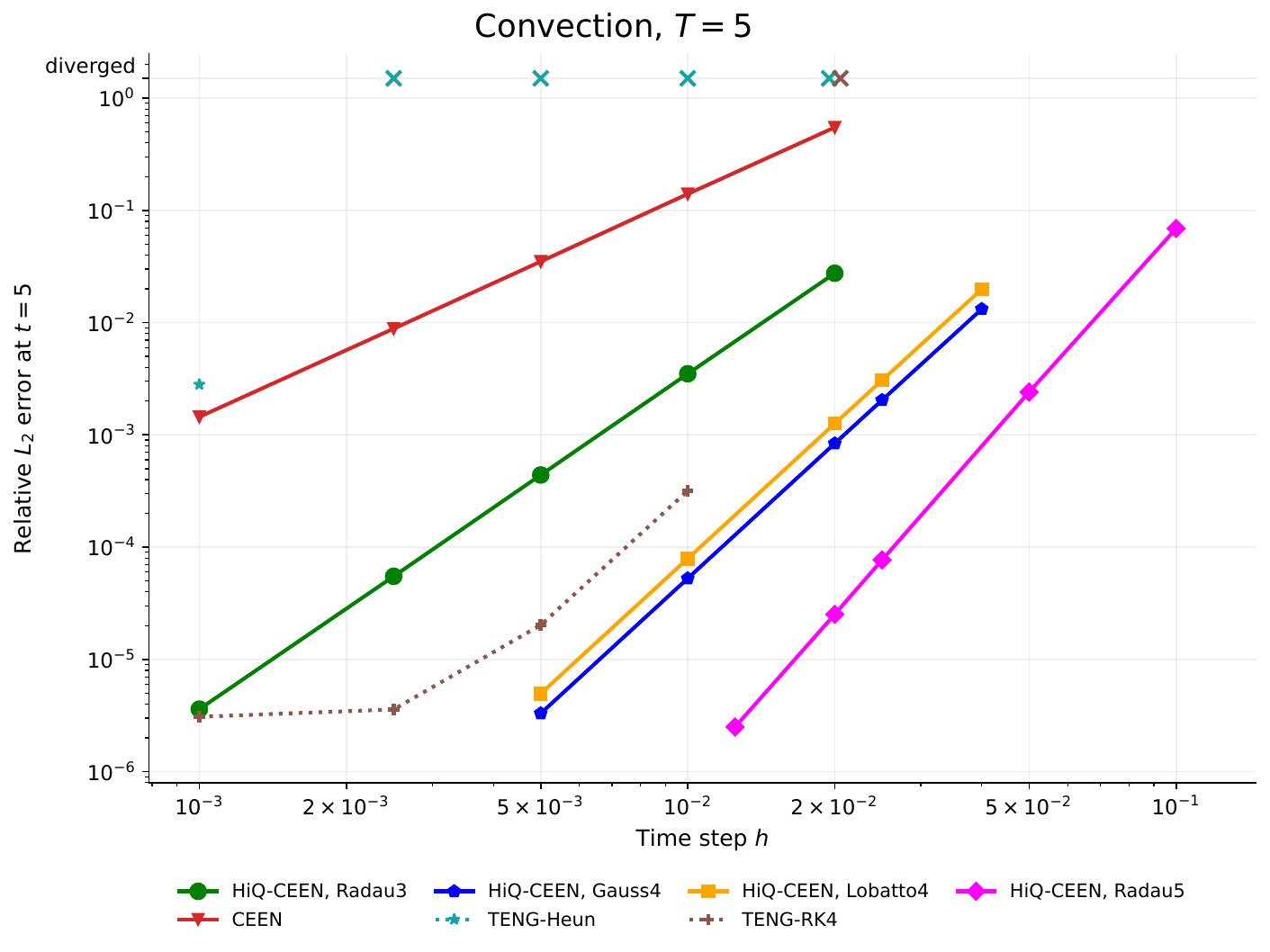}
        \caption{Final relative $L_2$ error $E(5)$ versus time-step size $h$ for HiQ-CEEN, CEENs with Adam, TENG-Heun, and TENG-RK4 on the convection equation. Colors and markers identify the methods. Crosses at the top of the plot, labeled "diverged", mark runs with $E(5)>1$.}
        \label{fig:hceen_convection_order_combined}
    \end{figure}

    Fig.~\ref{fig:hceen_convection_order_combined} compares HiQ-CEEN with the discrete-time baselines: CEENs with Adam, TENG-Heun, and TENG-RK4. Among the methods compared, HiQ-CEEN with Radau5 achieves comparable error levels at the largest time steps. For errors of order $10^{-6}$, Radau5 uses $h=0.0125$, compared with $h=0.001$ for Radau3 and $h=0.0025$ for TENG-RK4. The larger time step size reduces the number of local problems to be solved for reaching $T=5$. For some of the tested time-step sizes, the final relative errors of TENG-Heun and TENG-RK4 exceed unity. Section~\ref{subsubsec:numerical_convection_stability} examines the stability of both underlying schemes.
  
    \begin{figure}[!htbp]
        \centering
        \begin{subfigure}[t]{0.49\linewidth}
            \centering
            \includegraphics[width=\linewidth]{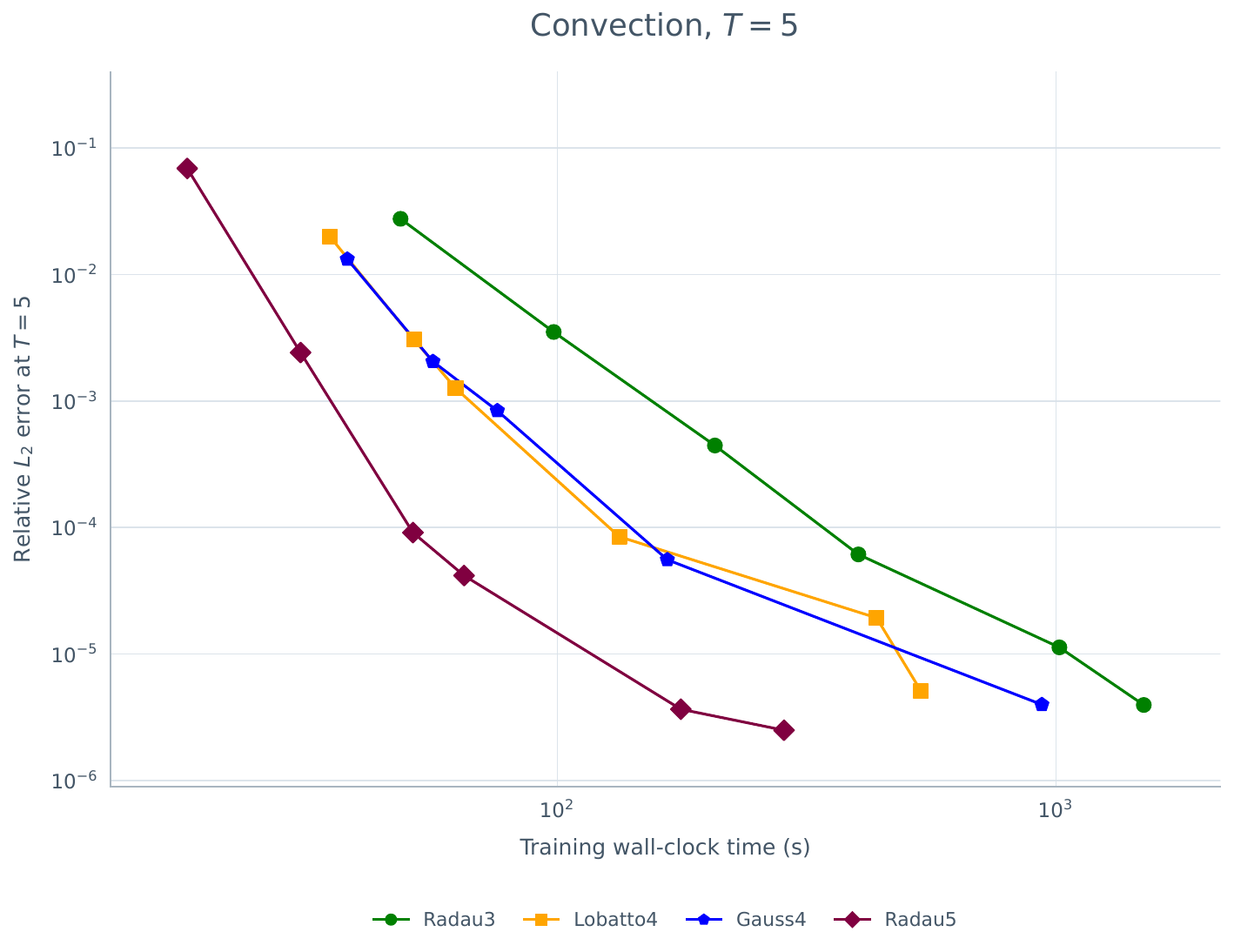}
            \caption{}
            \label{fig:convection_accuracy_time_a}
        \end{subfigure}
        \begin{subfigure}[t]{0.49\linewidth}
            \centering
            \includegraphics[width=\linewidth]{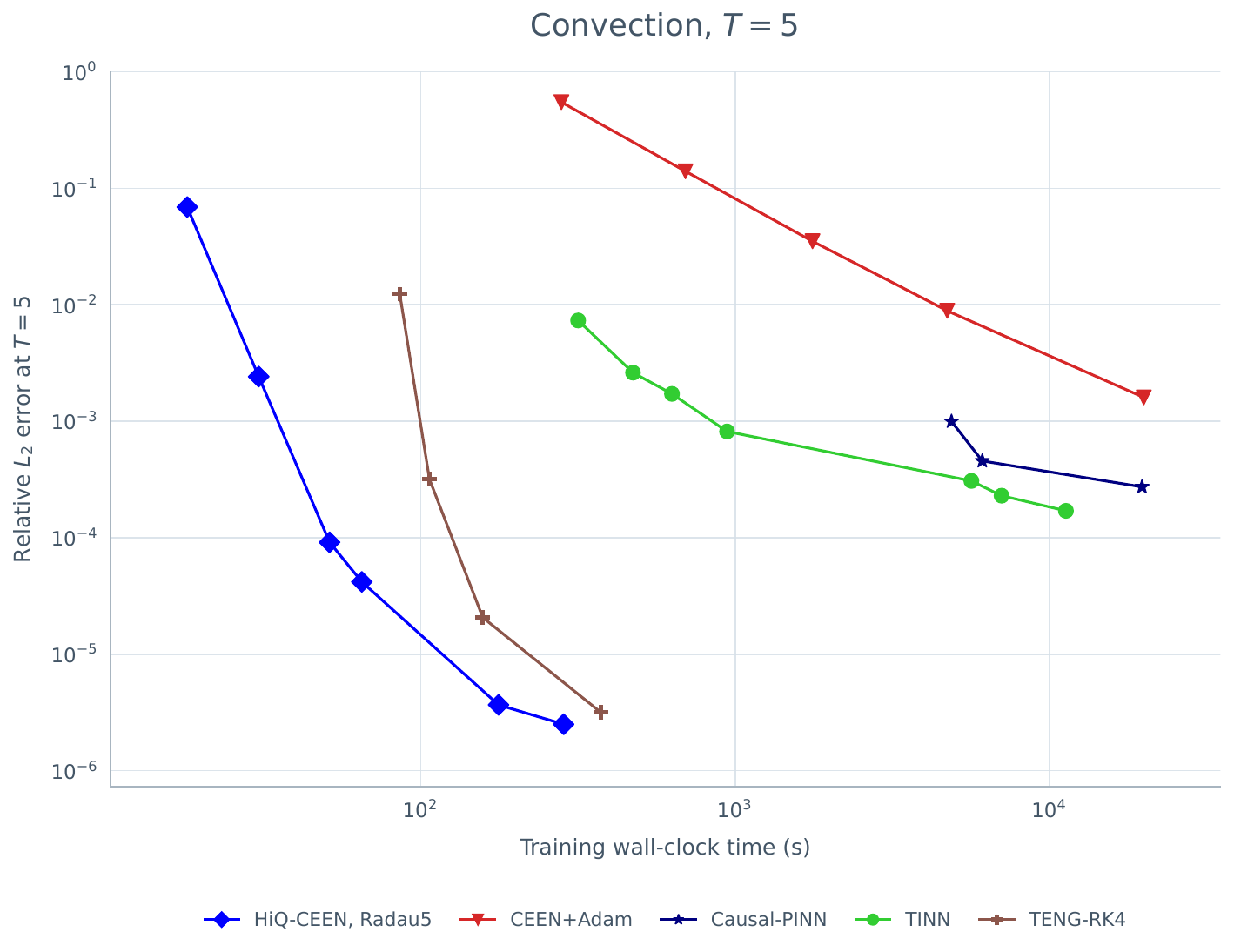}
            \caption{}
            \label{fig:convection_accuracy_time_b}
        \end{subfigure}
        \caption{Final relative $L_2$ error $E(5)$ versus training time for the convection equation: (a) comparison of the four IRK formulations within HiQ-CEEN; (b) comparison of HiQ-CEEN with Radau5 against CEENs+Adam, TENG-RK4, Causal PINN, and TINNs. Markers show selected settings with the lowest training times at comparable error levels, and only results with $E(5)<1$ are shown. Connecting lines serve as visual guides and do not represent individual training trajectories.}
        \label{fig:convection_accuracy_time}
    \end{figure}

    \paragraph{Accuracy and training cost}
    Fig.~\ref{fig:convection_accuracy_time} plots the final relative $L_2$ error $E(5)$ against training time, comparing the four IRK schemes within HiQ-CEEN in panel~(a) and HiQ-CEEN with Radau5 against the baselines in panel~(b).
    Fig.~\ref{fig:convection_accuracy_time}-(a) shows that Radau5 reaches both $E(5)<10^{-3}$ and $E(5)<10^{-5}$ with the lowest total training time among the four IRK schemes in the tested settings. For $E(5)<10^{-5}$, Radau3 and Radau5 attain similar final errors of $3.9622\times10^{-6}$ and $3.6665\times10^{-6}$ in $1499.3$ and $176.8$~s, respectively. Thus, Radau5 reduces training time by a factor of $8.48$ despite the additional stage per step. Fig.~\ref{fig:convection_accuracy_time}-(b) extends the comparison to CEENs with Adam, TENG-RK4, Causal PINN, and TINNs. At the prescribed error levels, the Radau5 curve lies furthest to the left, indicating the lowest recorded training time for reaching these accuracy targets among the methods compared.

\begin{figure}[H]
        \centering
        \begin{subfigure}[t]{\linewidth}
            \centering
            \includegraphics[width=\linewidth]{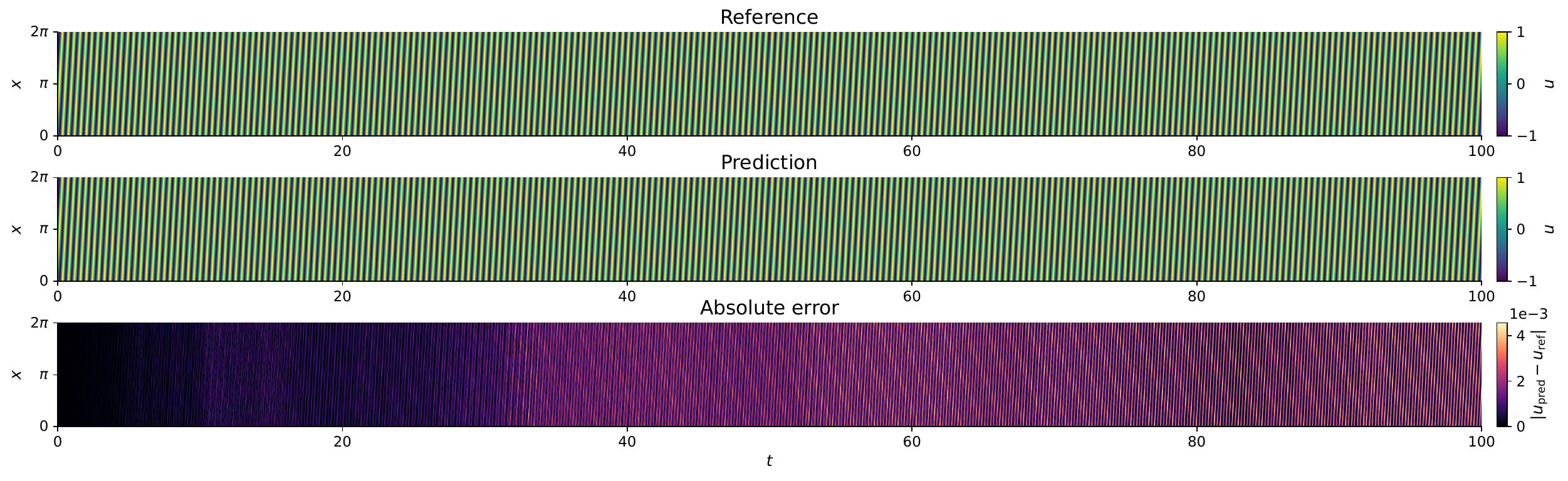}
            \caption{}
            \label{fig:convection_long_time_prediction}
        \end{subfigure}
        \par\medskip
        \begin{subfigure}[t]{\linewidth}
            \centering
            \includegraphics[width=0.85\linewidth]{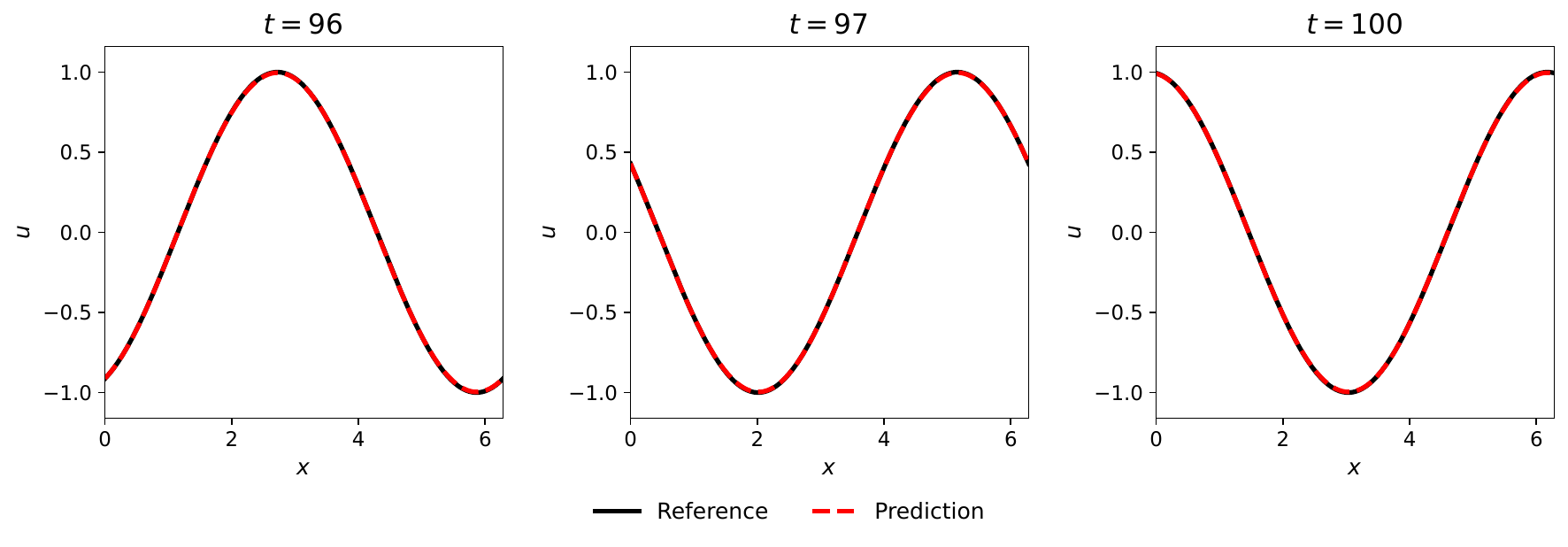}
            \caption{}
            \label{fig:convection_long_time_slices}
        \end{subfigure}
        \caption{Long-time convection prediction using HiQ-CEEN with Radau5 at $h=0.025$ and $\epsilon_{\mathrm{stage}}=10^{-6}$. (a) exact solution, HiQ-CEEN prediction, and pointwise absolute error over $t\in[0,100]$; (b) exact and predicted solution profiles at $t=96,97,100$. The final-time and global space-time relative $L_2$ errors are $2.9560\times10^{-3}$ and $2.2197\times10^{-3}$, respectively.}
        \label{fig:convection_long_time}
    \end{figure}

    \paragraph{Long-time integration}
    We extend the HiQ-CEEN simulation with Radau5 for long-time integration up to $T=100$. With $h=0.025$ and $\epsilon_{\mathrm{stage}}=10^{-6}$, the method completes $4000$ time steps in $407.3$~s, as reported in Table~\ref{tab:hceen_long_time_overview}. Fig.~\ref{fig:convection_long_time} shows close agreement with the exact traveling solution across the space-time domain and in the profiles at $t=96,97,100$. The final-time and global space-time relative $L_2$ errors are $2.9560\times10^{-3}$ and $2.2197\times10^{-3}$, respectively.
    
%
%
\subsection{KdV equation}\label{subsec:numerical_kdv}

    The KdV equation extends the experiments to nonlinear advection coupled with third-order dispersion. The KdV equation takes the form
    \begin{equation}\label{eq:numerical_kdv}
        \begin{aligned}
            &u_t+uu_x+0.0025u_{xxx}=0,\quad x\in[-1,1],\quad t\in(0,T],\\
            &u(x,0)=\cos(\pi x),\\
            &u(-1,t)=u(1,t),\\
            &u_x(-1,t)=u_x(1,t).
        \end{aligned}
    \end{equation}
    Here, the initial condition has zero spatial mean, which is preserved by the periodic KdV evolution. We therefore enforce zero spatial mean by subtracting the mean from each network output. We use $N_x=129$ uniformly spaced spatial points for training, with further details provided in Appendix~D. We evaluate solution errors against a Fourier Galerkin reference solution, comparing temporal convergence and training cost at $T=5$ and assessing long-time accuracy at $T=100$.

    \begin{figure}[!htbp]
        \centering
        \includegraphics[width=0.75\linewidth]{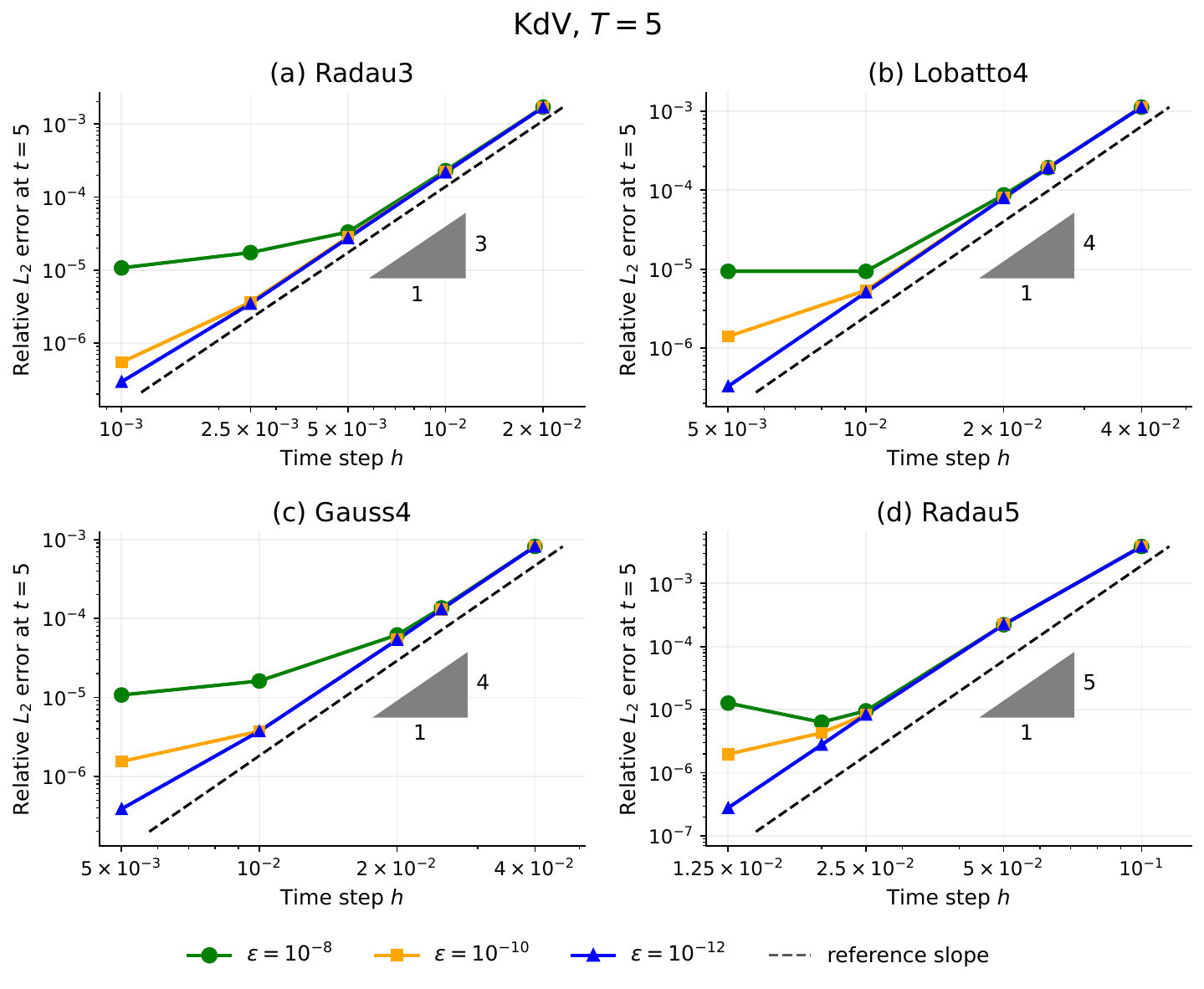}
        \caption{Temporal convergence and tolerance sensitivity of HiQ-CEEN for KdV at $T=5$. Panels (a)--(d) plot the final relative $L_2$ error $E(5)$ against $h$ for Radau3, Lobatto4, Gauss4, and Radau5, respectively. Colors and markers distinguish the tolerances $\epsilon\in\{10^{-8},10^{-10},10^{-12}\}$, and dashed lines indicate the reference orders $p=3,4,4,5$. Tighter tolerances reduce the errors at small $h$.}
        \label{fig:hceen_kdv_order}
    \end{figure}

    \paragraph{Temporal accuracy}
    Fig.~\ref{fig:hceen_kdv_order} shows the temporal convergence of the four IRK schemes of HiQ-CEEN for KdV at $T=5$. For $\epsilon=10^{-12}$, the error curves approximately follow the reference slopes of orders three, four, four, and five for Radau3, Lobatto4, Gauss4, and Radau5, respectively. With the looser tolerance $\epsilon=10^{-8}$, the curves flatten at small $h$, indicating a tolerance-dependent error floor.

    \begin{figure}[!htbp]
        \centering
        \includegraphics[width=0.6\linewidth]{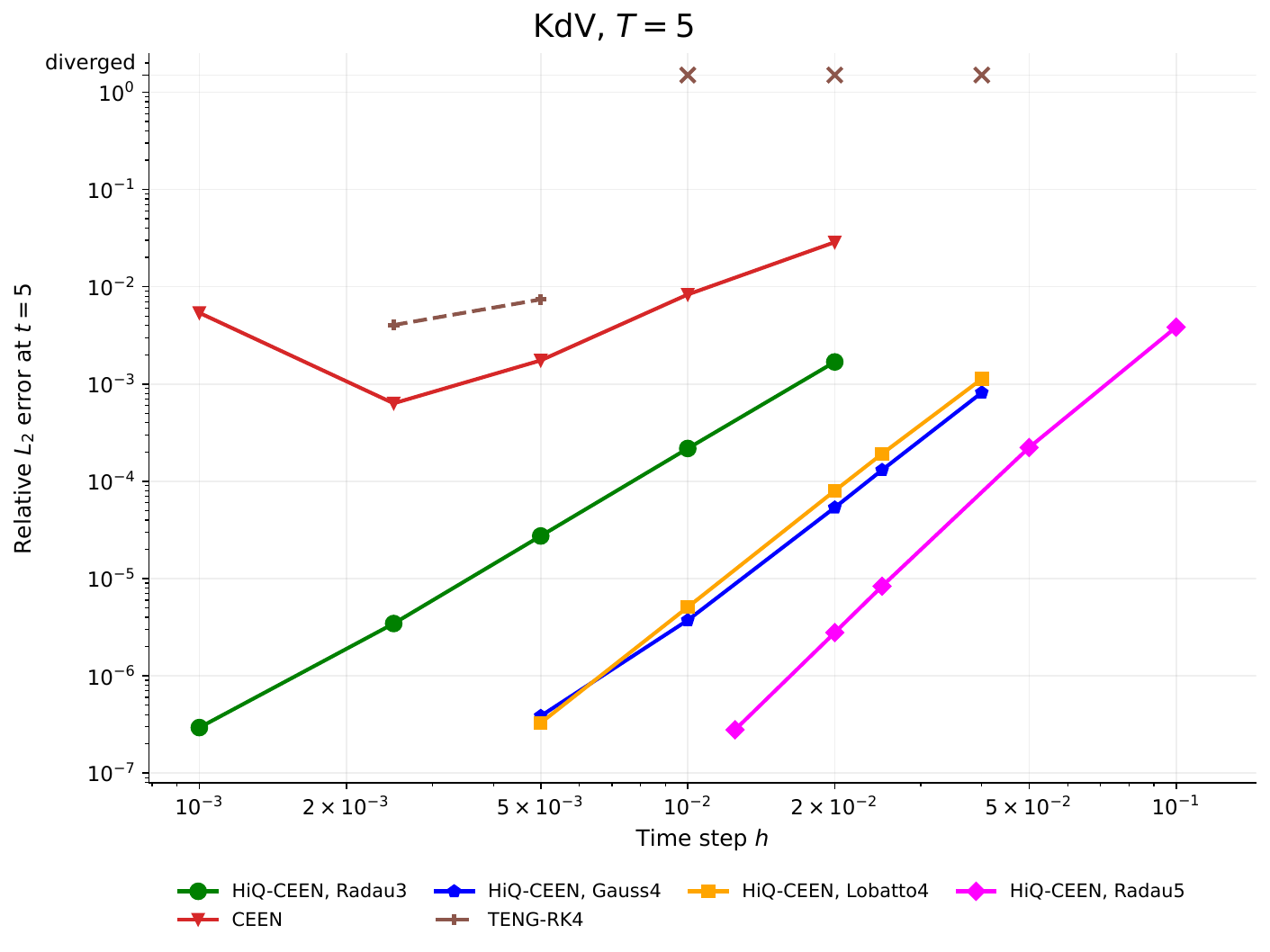}
        \caption{Final relative $L_2$ error $E(5)$ versus time-step size $h$ for HiQ-CEEN, CEENs with Adam, and TENG-RK4 on the KdV equation. Colors and markers identify the methods. Crosses at the top of the plot, labeled "diverged", mark runs with $E(5)>1$.}
        \label{fig:hceen_kdv_order_combined}
    \end{figure}

    Fig.~\ref{fig:hceen_kdv_order_combined} shows that Radau5 reaches errors comparable to those of the other schemes at larger step sizes. For example, final errors below $1\times10^{-6}$ are obtained with $h=0.001$ for Radau3, $h=0.005$ for Gauss4 and Lobatto4, and $h=0.0125$ for Radau5. The larger step reduces the number of local problems to be solved before $T=5$. Some TENG-RK4 runs reach the error limit or finish with relative errors of at least one.

    \begin{figure}[!htbp]
        \centering
        \begin{subfigure}[t]{0.49\linewidth}
            \centering
            \includegraphics[width=\linewidth]{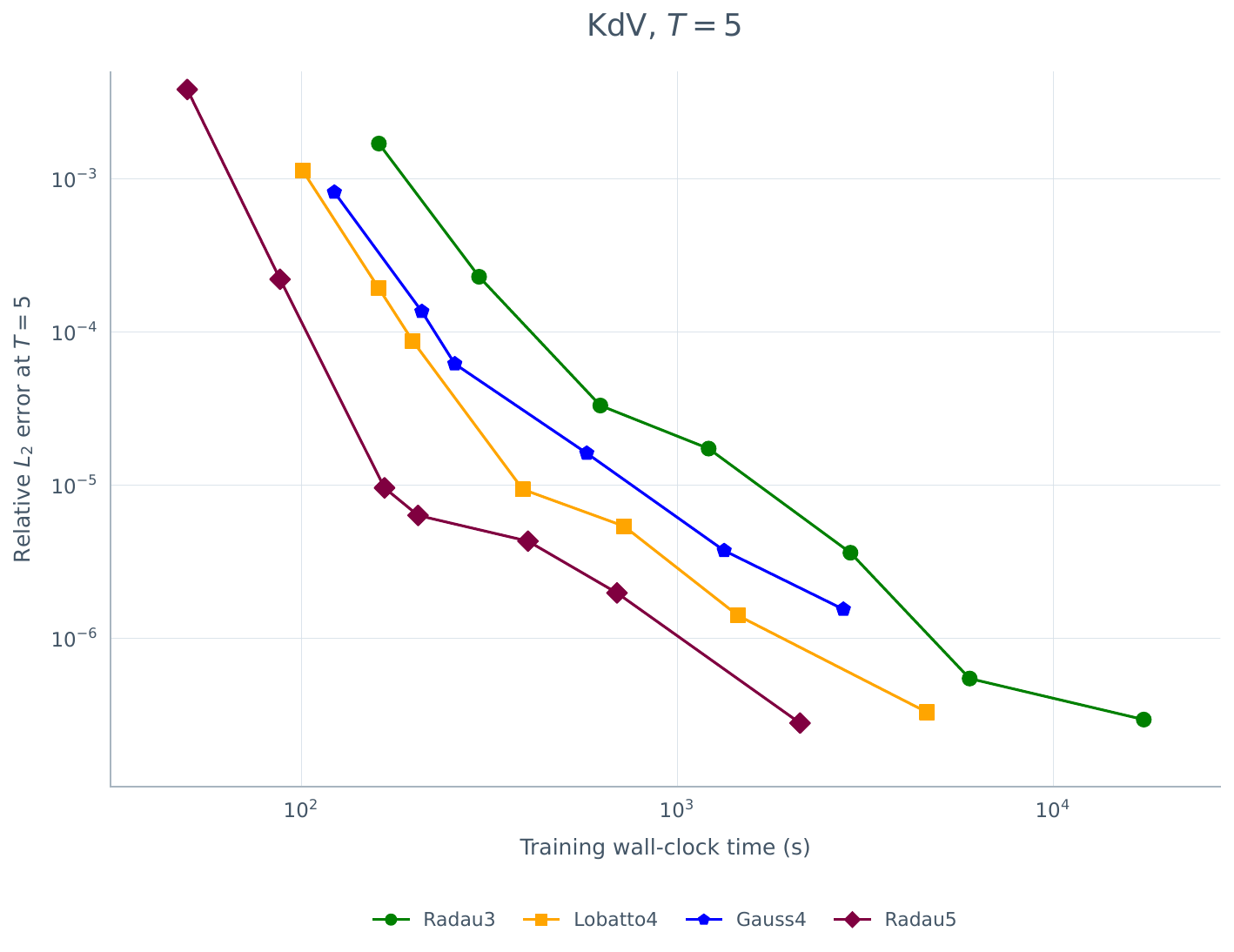}
            \caption{}
            \label{fig:kdv_accuracy_time_a}
        \end{subfigure}
        \begin{subfigure}[t]{0.49\linewidth}
            \centering
            \includegraphics[width=\linewidth]{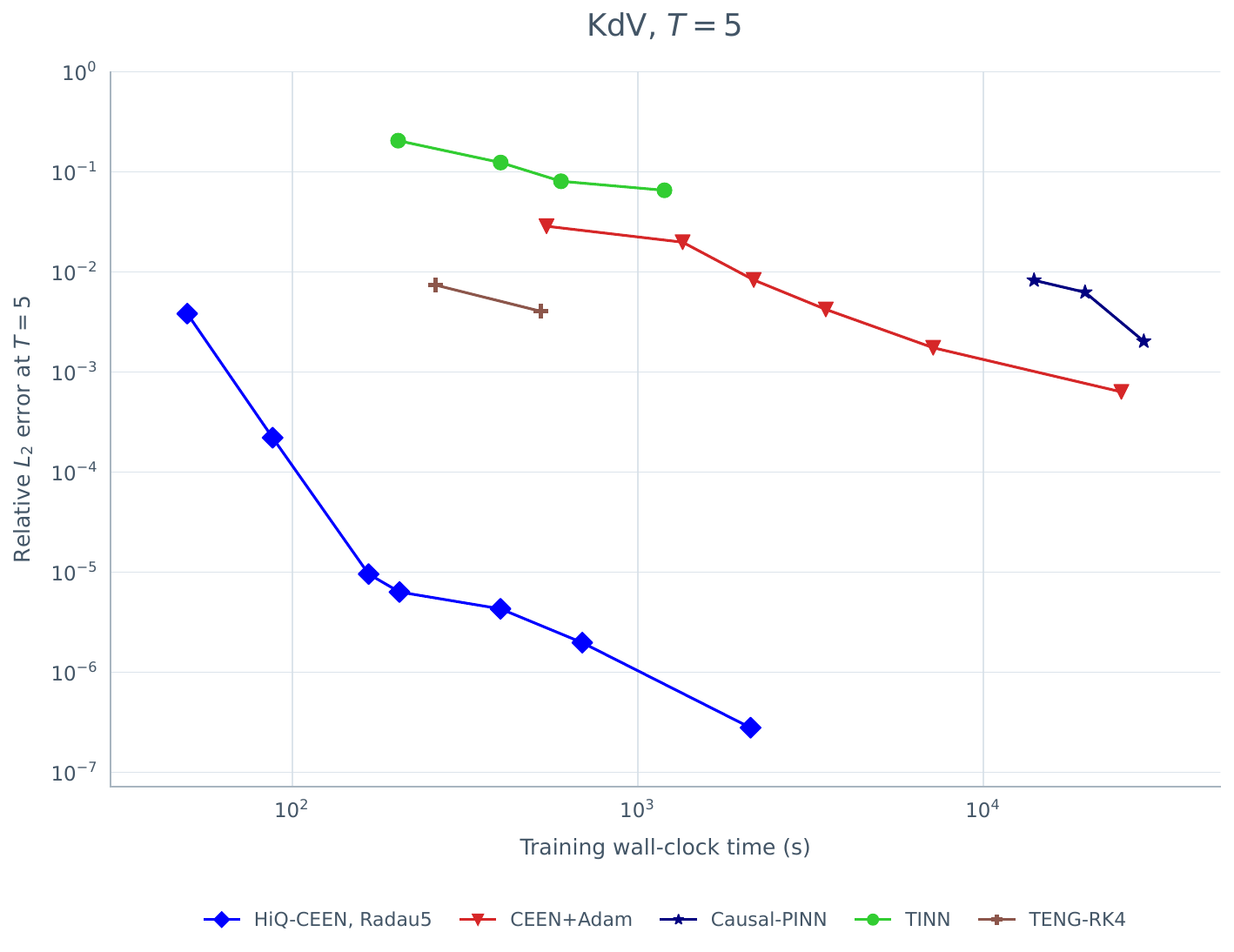}
            \caption{}
            \label{fig:kdv_accuracy_time_b}
        \end{subfigure}
        \caption{Final relative $L_2$ error $E(5)$ versus training time for the KdV equation: (a) comparison of the four IRK formulations within HiQ-CEEN; (b) comparison of HiQ-CEEN with Radau5 against CEENs with Adam, TENG-RK4, Causal PINN, and TINNs. Markers show selected settings with the lowest training times at comparable error levels. Only results with $E(5)<1$ are shown. Connecting lines serve as visual guides and do not represent individual training trajectories.}
        \label{fig:kdv_accuracy_time}
    \end{figure}

    \paragraph{Accuracy and training cost}
    Fig.~\ref{fig:kdv_accuracy_time} plots the final relative $L_2$ error $E(5)$ against training time, comparing the four IRK schemes within HiQ-CEEN in panel~(a) and HiQ-CEEN with Radau5 against the baselines in panel~(b). Panel~(a) shows that Radau5 has the shortest training time among the four IRK schemes at both error targets, $E(5)<10^{-3}$ and $E(5)<10^{-5}$. For the tighter target, Radau3 reaches $E(5)=3.6145\times10^{-6}$ in $2884.9$~s at $h=0.0025$, and Radau5 reaches $E(5)=9.5865\times10^{-6}$ in $166.2$~s at $h=0.025$. The larger step reduces the number of local problems from $2000$ to $200$, and the recorded training time decreases by a factor of $17.36$. In the baseline comparison in panel~(b), Radau5 reaches $E(5)<10^{-3}$ in $87.7$~s. Among the tested baselines, only CEENs with Adam reach this target, taking $25\,058.7$~s as shown in Table~\ref{tab:hceen_accuracy_cost_transposed}.

\begin{figure}[!htbp]
        \centering
        \begin{subfigure}[t]{\linewidth}
            \centering
            \includegraphics[width=\linewidth]{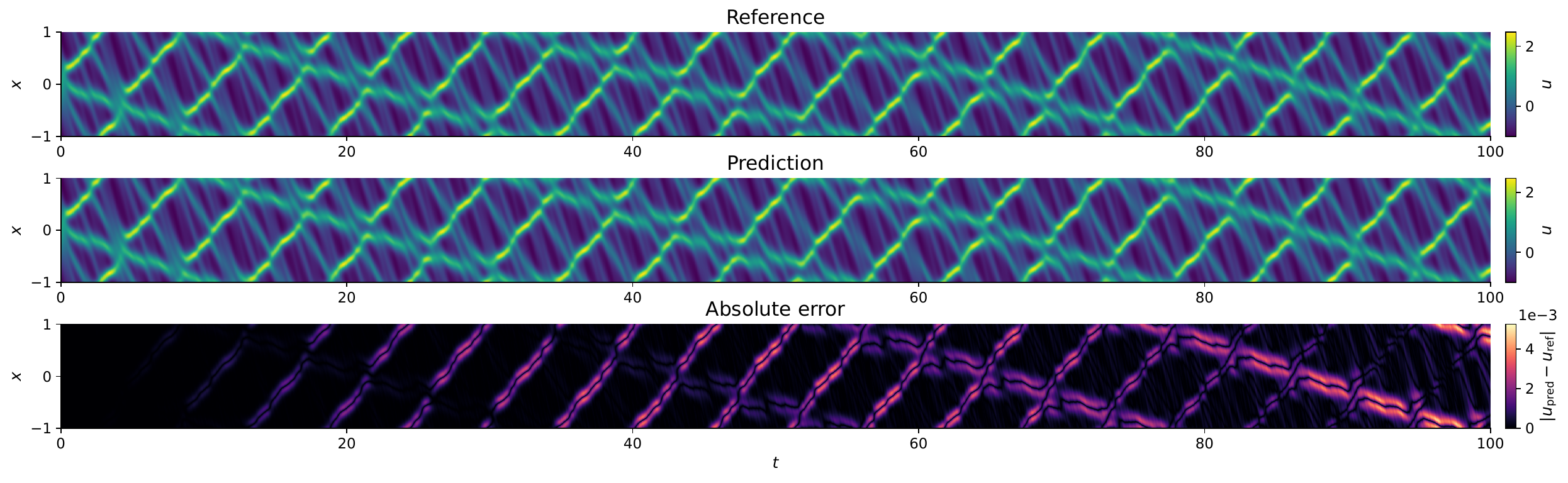}
            \caption{}
            \label{fig:kdv_long_time_prediction}
        \end{subfigure}
        \par\medskip
        \begin{subfigure}[t]{\linewidth}
            \centering
            \includegraphics[width=0.85\linewidth]{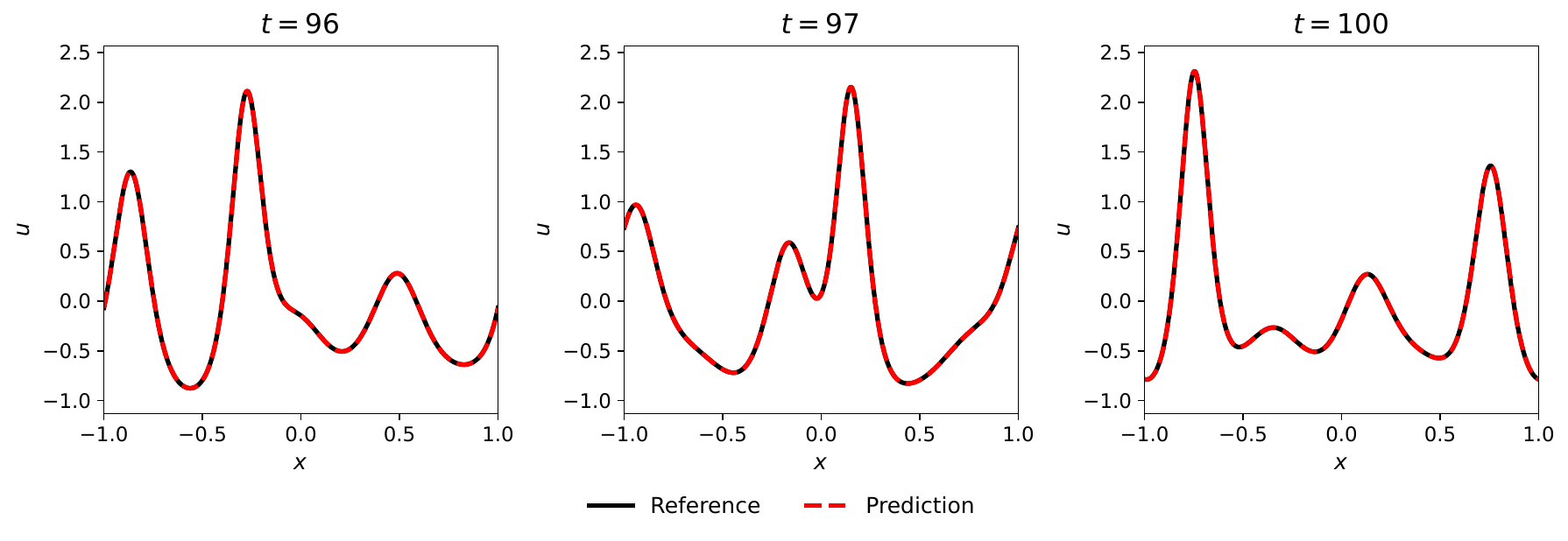}
            \caption{}
            \label{fig:kdv_long_time_slices}
        \end{subfigure}
        \caption{Long-time KdV prediction using HiQ-CEEN with Radau5. (a) Reference solution, prediction, and pointwise absolute error over $t\in[0,100]$. (b) Reference and predicted solution profiles at $t=96,97,100$.}
        \label{fig:kdv_long_time}
    \end{figure}

    \paragraph{Long-time integration}
    We extend the HiQ-CEEN simulation with Radau5 to $T=100$. With $h=0.025$ and $\epsilon_{\mathrm{stage}}=10^{-7}$, the method completes $4000$ time steps in $1819.6$~s, as reported in Table~\ref{tab:hceen_long_time_overview}. Fig.~\ref{fig:kdv_long_time} compares the predicted and reference wave profiles across the space-time domain and at $t=96,97,100$. The final-time and global space-time relative $L_2$ errors are $2.4057\times10^{-3}$ and $1.1735\times10^{-3}$, respectively.

%
%
\subsection{Schr\"odinger equation}\label{subsec:numerical_schrodinger}

    The nonlinear Schr\"odinger problem tests the evolution of a complex field under dispersion and cubic nonlinearity. We consider the focusing equation with periodic boundary conditions,
    \begin{equation}\label{eq:numerical_schrodinger_problem}
        \begin{aligned}
            &i\psi_t+\frac{1}{2}\psi_{xx}+|\psi|^2\psi=0,\quad x\in[-4,4],\quad t\in(0,T],\\
            &\psi(x,0)=1.5\cos^2\!\left(\frac{\pi x}{8}\right),\\
            &\psi(-4,t)=\psi(4,t),\\
            &\psi_x(-4,t)=\psi_x(4,t).
        \end{aligned}
    \end{equation}
    The initial field is real, with zero imaginary component. We use a neural network with two outputs to represent the real and imaginary components and train it on $N_x=257$ uniformly spaced spatial points, with further details provided in Appendix~D. We evaluate the relative $L_2$ error in the amplitude $|\psi|$ against a Fourier pseudospectral reference for the refinement and cost comparisons at $T=5$ and for the long-time integration at $T=100$.

    \begin{figure}[!htbp]
        \centering
        \includegraphics[width=0.75\linewidth]{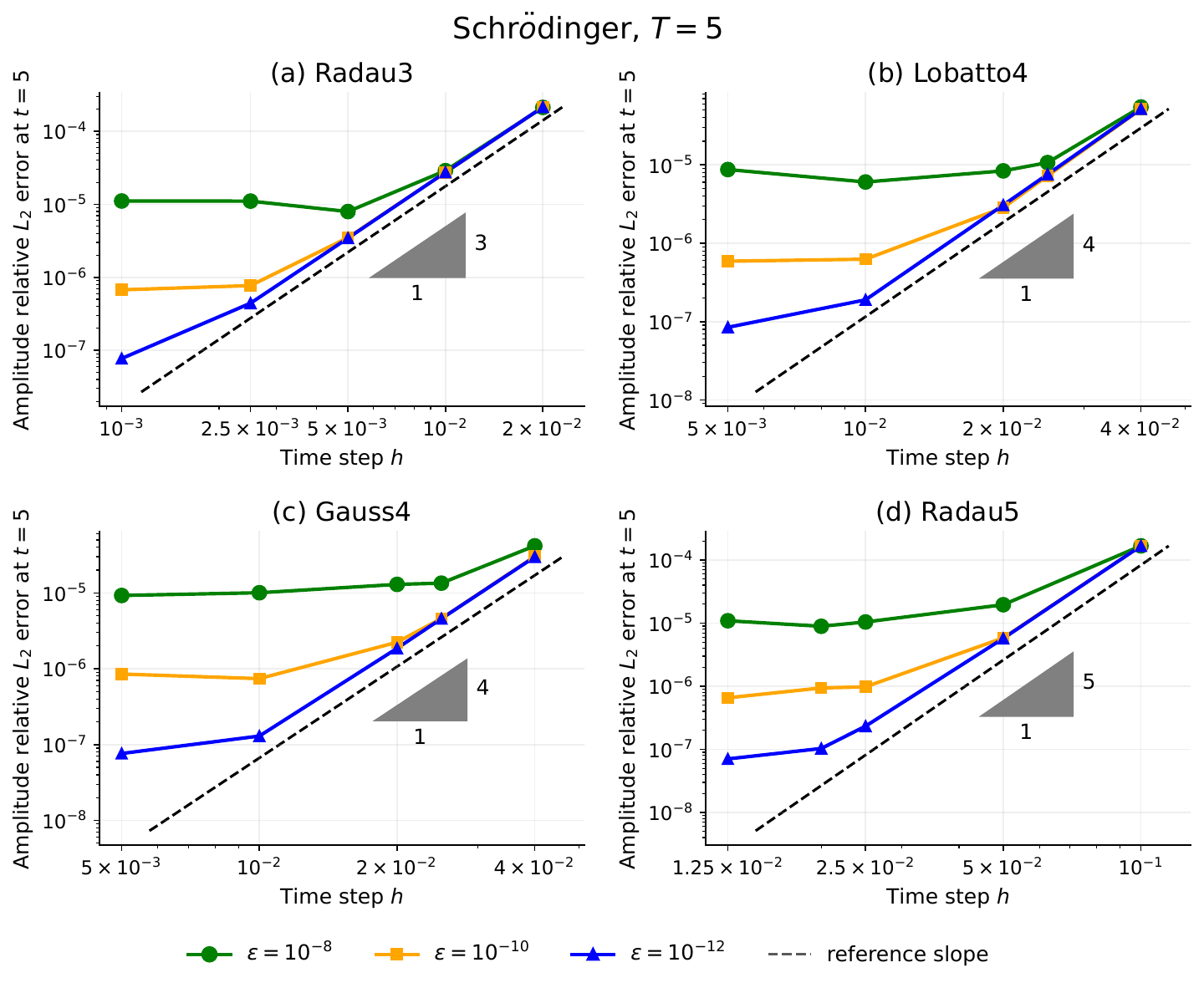}
        \caption{Temporal convergence and tolerance sensitivity of HiQ-CEEN for the nonlinear Schr\"odinger equation at $T=5$. Panels (a)--(d) plot the final relative $L_2$ error $E(5)$ in the amplitude $|\psi|$ against $h$ for Radau3, Lobatto4, Gauss4, and Radau5, respectively. Colors and markers distinguish the tolerances $\epsilon\in\{10^{-8},10^{-10},10^{-12}\}$, and dashed lines indicate the reference orders $p=3,4,4,5$. Tighter tolerances reduce the amplitude errors at small $h$, where the convergence curves can depart from the reference slopes.}
        \label{fig:hceen_schrodinger_order}
    \end{figure}

    \paragraph{Temporal accuracy}
    Fig.~\ref{fig:hceen_schrodinger_order} shows the temporal convergence of the four IRK schemes within HiQ-CEEN for the Schr\"odinger equation at $T=5$. At $\epsilon=10^{-12}$, the amplitude error curves approximately follow the reference slopes of orders three, four, four, and five for Radau3, Lobatto4, Gauss4, and Radau5, respectively, over the coarser part of the tested range. With the looser tolerance $\epsilon=10^{-8}$, the amplitude errors remain near $10^{-5}$ as $h$ decreases, indicating a tolerance-dependent error floor.

    \begin{figure}[!htbp]
        \centering
        \includegraphics[width=0.6\linewidth]{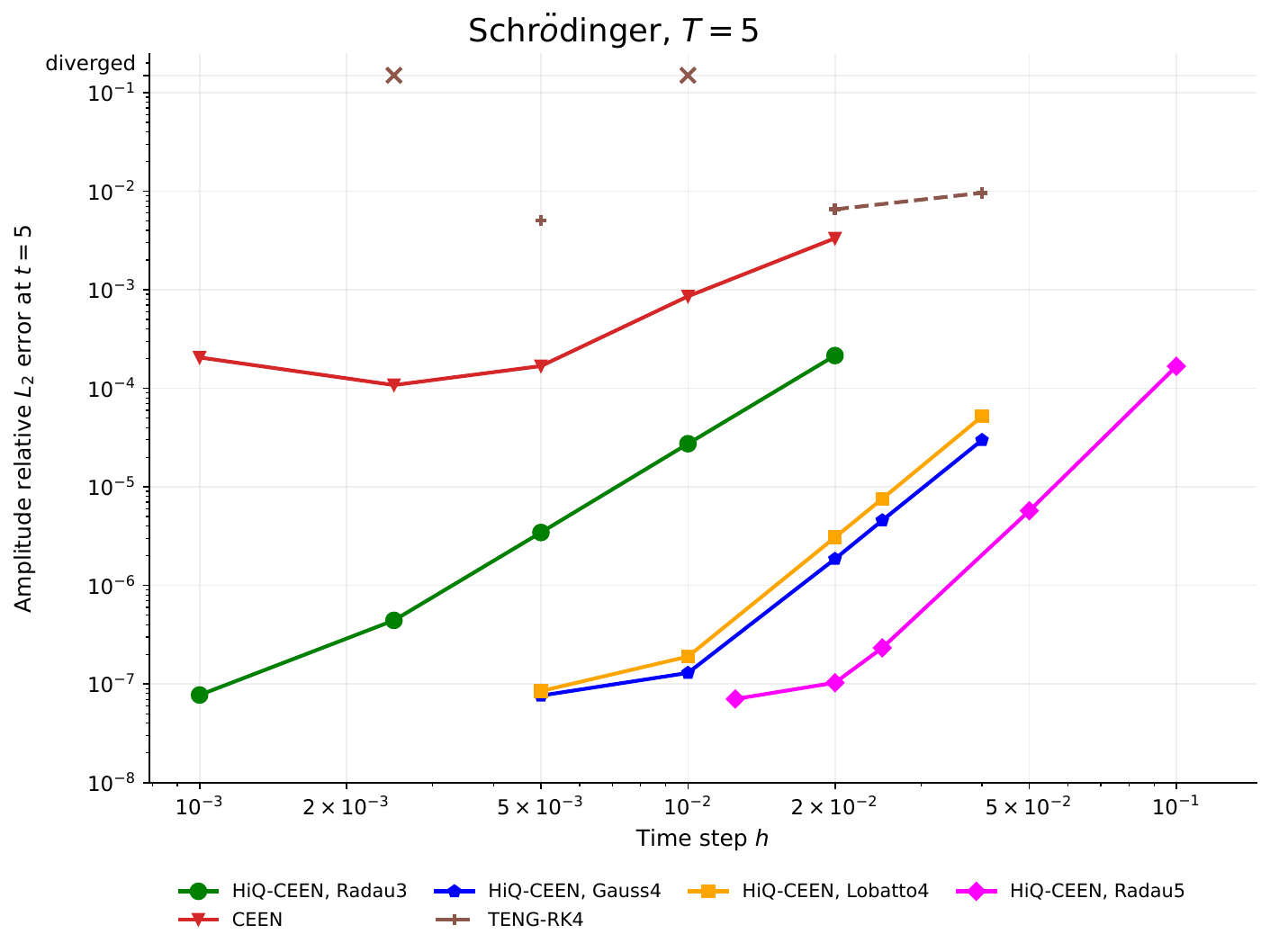}
        \caption{Final relative $L_2$ error $E(5)$ versus time-step size $h$ for HiQ-CEEN, CEENs with Adam, and TENG-RK4 on the Schr\"odinger equation. Colors and markers identify the methods. Crosses at the top of the plot, labeled "diverged", mark runs with $E(5)>1$.}
        \label{fig:hceen_schrodinger_order_combined}
    \end{figure}

    Fig.~\ref{fig:hceen_schrodinger_order_combined} compares HiQ-CEEN with the discrete-time baselines, CEENs with Adam and TENG-RK4. To reach an amplitude error below $2\times10^{-7}$, Radau3 uses $h=0.001$, Gauss4 and Lobatto4 use $h=0.01$, and Radau5 uses $h=0.02$. The larger step reduces the number of local problems needed to reach $T=5$. At the finest tested step size for each IRK scheme, the errors lie between $7.05\times10^{-8}$ and $8.47\times10^{-8}$, and the convergence curves flatten near this level.

    \begin{figure}[!htbp]
        \centering
        \begin{subfigure}[t]{0.49\linewidth}
            \centering
            \includegraphics[width=\linewidth]{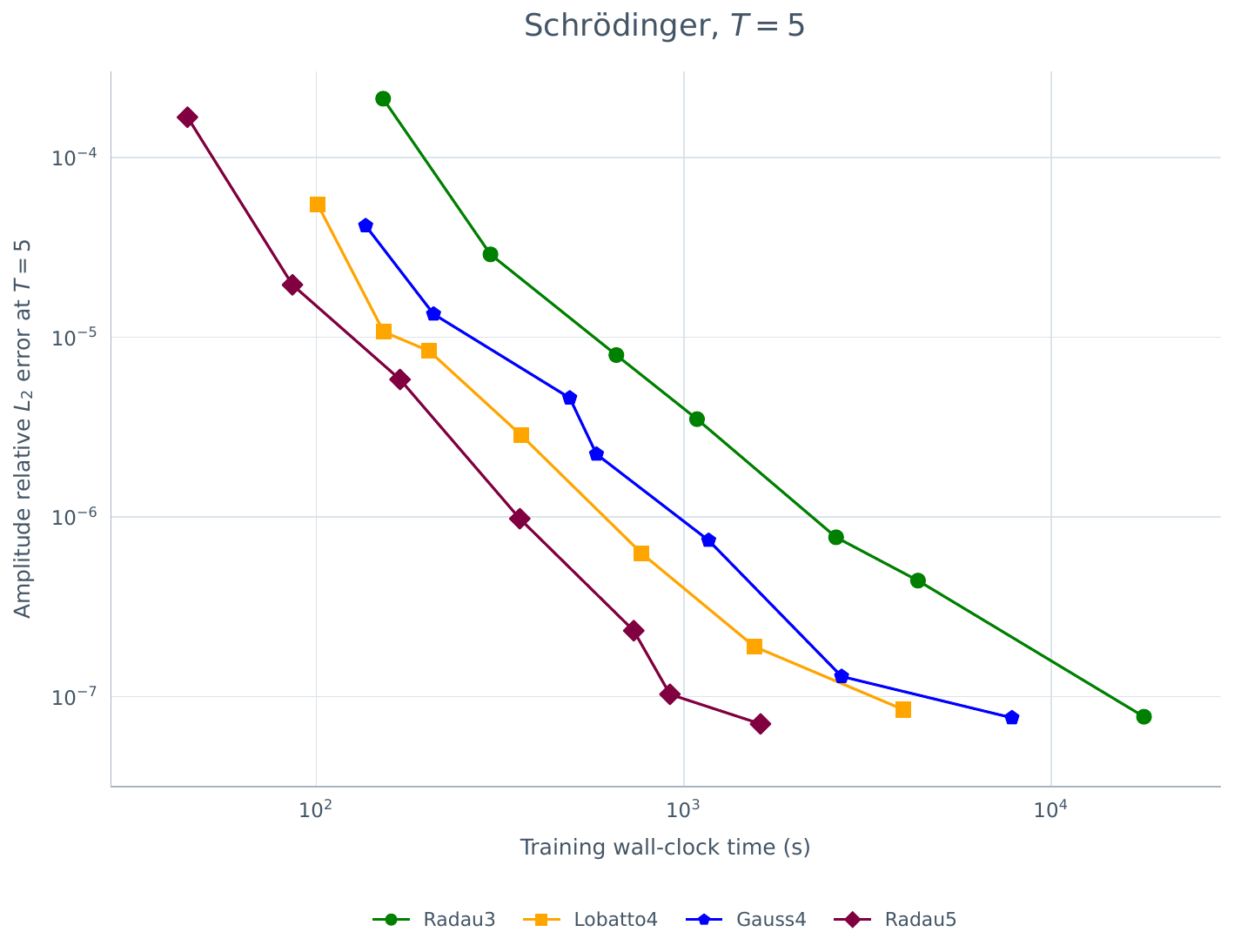}
            \caption{}
            \label{fig:schrodinger_accuracy_time_a}
        \end{subfigure}
        \begin{subfigure}[t]{0.49\linewidth}
            \centering
            \includegraphics[width=\linewidth]{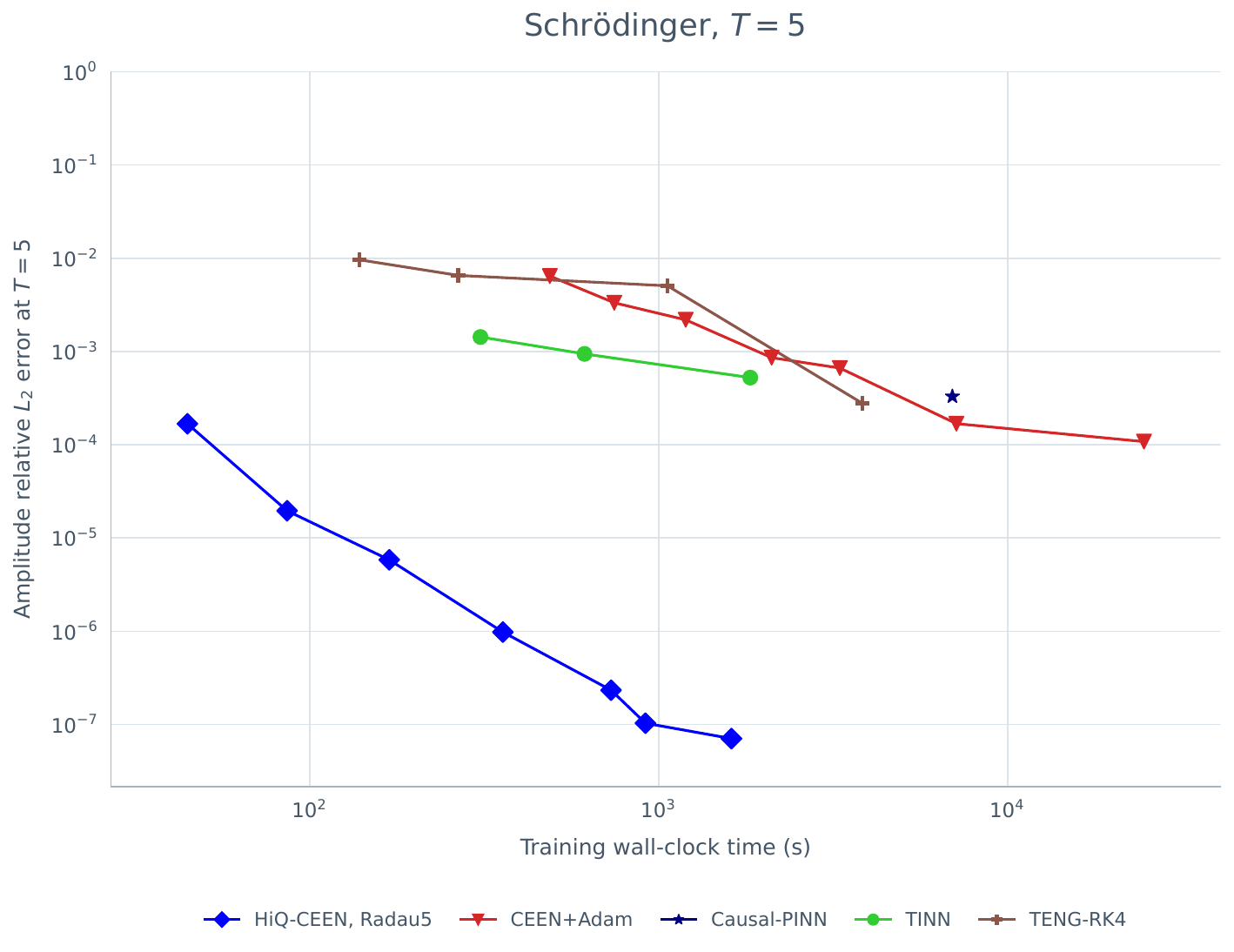}
            \caption{}
            \label{fig:schrodinger_accuracy_time_b}
        \end{subfigure}
        \caption{Final relative $L_2$ error $E(5)$ in the amplitude $|\psi|$ versus training time for the nonlinear Schr\"odinger equation: (a) comparison of the four IRK formulations within HiQ-CEEN; (b) comparison of HiQ-CEEN with Radau5 against CEENs with Adam, TENG-RK4, Causal PINN, and TINNs. Markers show selected settings with the lowest training times at comparable error levels. Only results with $E(5)<1$ are shown. Connecting lines serve as visual guides and do not represent individual training trajectories.}
        \label{fig:schrodinger_accuracy_time}
    \end{figure}

    \paragraph{Accuracy and training cost}
    Fig.~\ref{fig:schrodinger_accuracy_time} plots the final relative $L_2$ error in the amplitude against training time, comparing the four IRK schemes within HiQ-CEEN in panel~(a) and HiQ-CEEN with Radau5 against the baselines in panel~(b). Panel~(a) shows that Radau5 has the shortest training time among the four IRK schemes at both error targets, $E(5)<10^{-3}$ and $E(5)<10^{-5}$. For the tighter target, Radau3 reaches $E(5)=7.9584\times10^{-6}$ in $654.5$~s at $h=0.005$, and Radau5 reaches $E(5)=5.8226\times10^{-6}$ in $168.8$~s at $h=0.05$. The larger step reduces the number of local problems from $1000$ to $100$, and the recorded training time decreases by a factor of $3.88$. In panel~(b), Radau5 reaches $E(5)<10^{-3}$ in $44.6$~s, the shortest recorded time among the methods compared. CEENs with Adam take $2106.0$~s to reach this target, and TENG-RK4 achieves an amplitude error of $2.777\times10^{-4}$ in $3836.2$~s, as reported in Table~\ref{tab:hceen_accuracy_cost_transposed}.

    \begin{figure}[!htbp]
        \centering
        \includegraphics[width=0.8\linewidth]{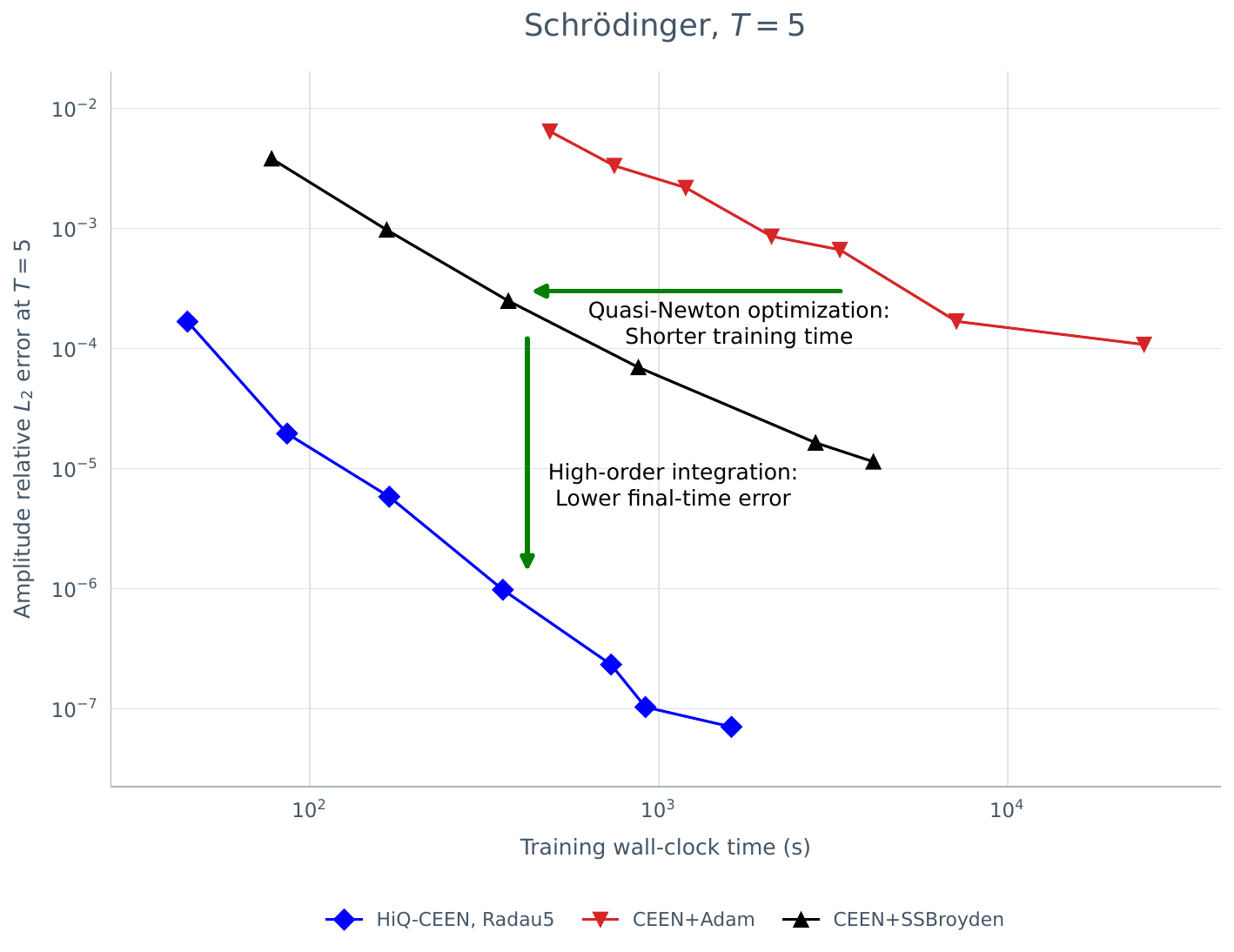}
        \caption{Final relative $L_2$ error $E(5)$ in the amplitude $|\psi|$ versus training time for the nonlinear Schr\"odinger equation. The ablation compares CEENs with Adam, CEENs with SSBroyden, and HiQ-CEEN with Radau5 and SSBroyden. Markers show selected settings for each method, and connecting lines serve as visual guides.}
        \label{fig:schrodinger_ceen_ablation_time}
    \end{figure}

    To assess the contributions of quasi-Newton optimization and high-order time integration, we also train CEENs with SSBroyden while retaining the trapezoidal rule. Fig.~\ref{fig:schrodinger_ceen_ablation_time} plots the final relative $L_2$ error in the amplitude $|\psi|$ against wall-clock training time for CEENs with Adam, CEENs with SSBroyden, and HiQ-CEEN with Radau5 and SSBroyden. Within the trapezoidal formulation, SSBroyden reduces the training time required to reach comparable amplitude errors. With SSBroyden used in both formulations, HiQ-CEEN with Radau5 achieves lower amplitude errors at comparable training times in the tested settings.

\begin{figure}[!htbp]
        \centering
        \begin{subfigure}[t]{\linewidth}
            \centering
            \includegraphics[width=\linewidth]{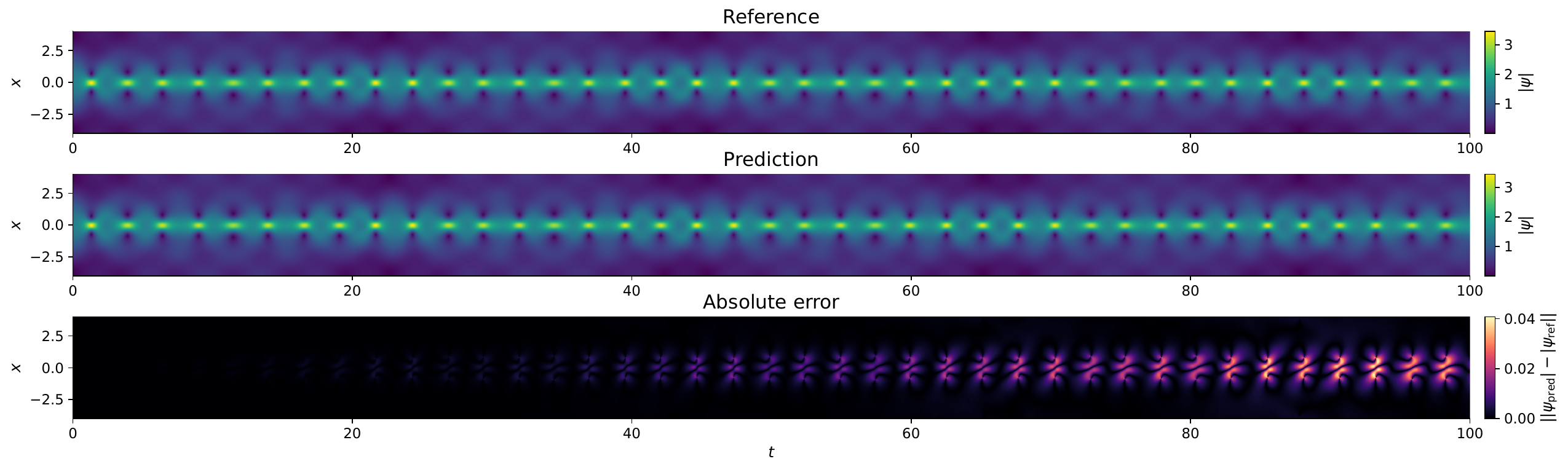}
            \caption{}
            \label{fig:schrodinger_long_time_prediction}
        \end{subfigure}
        \par\medskip
        \begin{subfigure}[t]{\linewidth}
            \centering
            \includegraphics[width=0.85\linewidth]{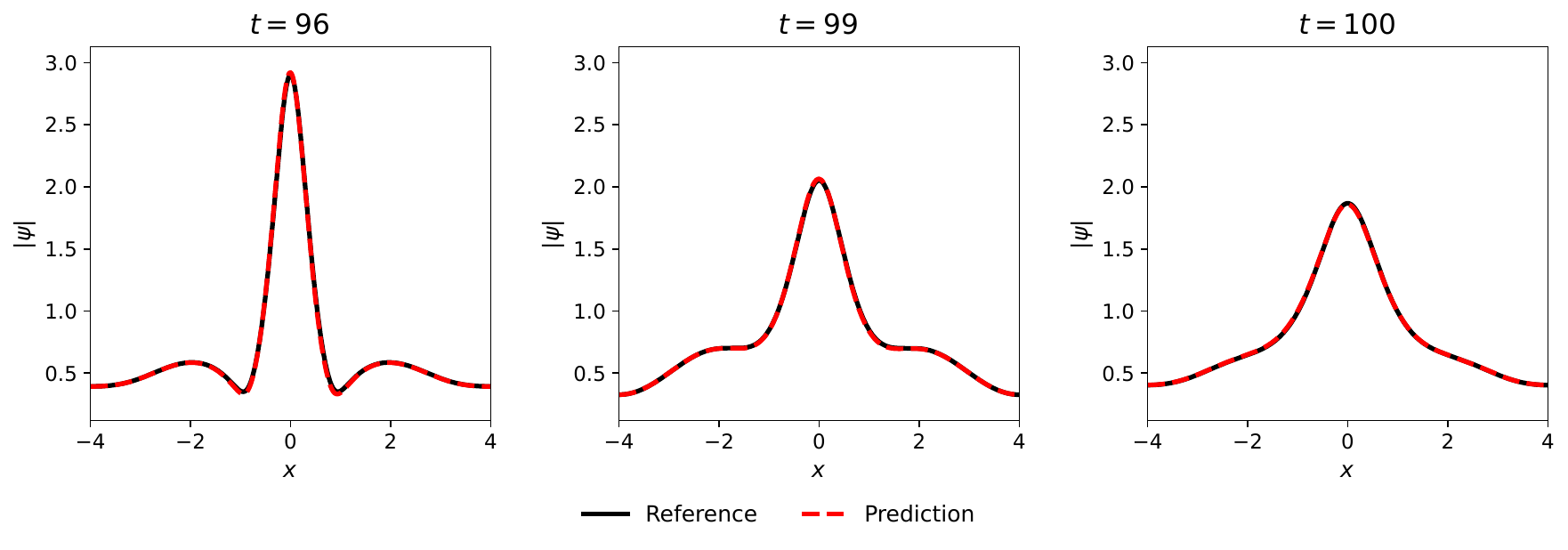}
            \caption{}
            \label{fig:schrodinger_long_time_slices}
        \end{subfigure}
        \caption{Long-time prediction of the Schr\"odinger amplitude $|\psi|$ using HiQ-CEEN with Radau5. (a) Reference amplitude, predicted amplitude, and pointwise absolute amplitude error over $t\in[0,100]$. (b) Reference and predicted amplitude profiles at $t=96,99,100$.}
        \label{fig:schrodinger_long_time}
    \end{figure}

    \paragraph{Long-time integration}
    We extend the HiQ-CEEN simulation with Radau5 to $T=100$. With $h=0.04$ and $\epsilon_{\mathrm{stage}}=10^{-7}$, the method completes $2500$ time steps in $1004.5$~s, as reported in Table~\ref{tab:hceen_long_time_overview}. In addition, Fig.~\ref{fig:schrodinger_long_time} compares the predicted and reference amplitudes across the space-time domain and at $t=96,99,100$. The final-time and global space-time relative $L_2$ errors are $4.7051\times10^{-3}$ and $4.5804\times10^{-3}$ in amplitude, respectively.

%
%
\subsection{Time integration and local training stability}\label{subsec:numerical_stability}
    The error analysis in Section~\ref{subsec:highorder_algorithm} relies on stable error propagation over successive time steps. Even when the local training residuals are sufficiently small, the time integrator can amplify high-frequency perturbations in the learned solution. We illustrate this effect using the third-order Adams--Moulton method (AM3) for the convection equation, whose exact solution preserves the amplitude of each Fourier mode. We then compare the stability properties of explicit Runge--Kutta methods with those of the IRK schemes used in HiQ-CEEN.

\subsubsection{High-frequency error amplification in CEENs with Adams-Moulton integration}
    The original CEENs study suggested using linear multistep methods, such as the Adams--Moulton family, to construct higher-order local losses~\cite{jung2024ceens}. To examine this extension, we apply AM3 to the convection problem with a time step of $h=0.02$ and use SSBroyden for local training (CEEN-AM3). The first AM3 update at $t_2=2h$ requires solution approximations at both $t_0=0$ and $t_1=h$. As in CEENs and HiQ-CEEN, we obtain $U_0$ by minimizing the initial condition loss. To limit the startup error, we obtain $U_1$ using a single Radau5 step of size $h$ with a prescribed stage residual-MSE tolerance of $10^{-12}$.

\begin{figure}[!htbp]
        \centering
        \begin{subfigure}[t]{\linewidth}
            \centering
            \includegraphics[width=0.45\linewidth]{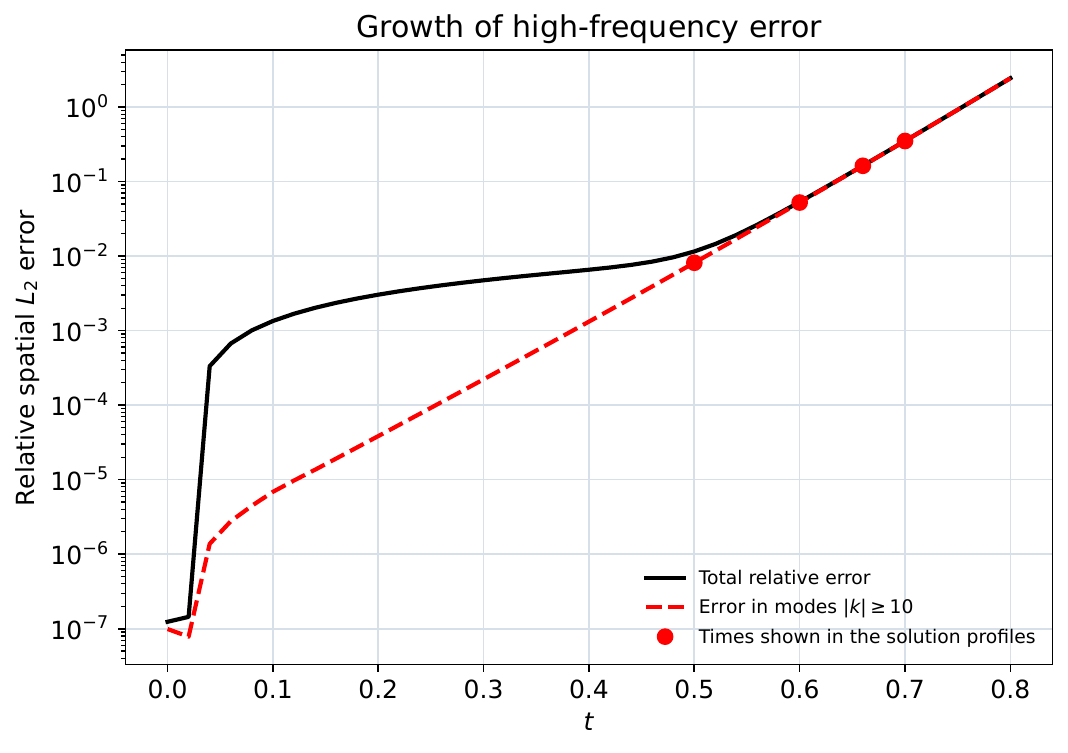}
            \caption{}
        \end{subfigure}
        \par\medskip
        \begin{subfigure}[t]{\linewidth}
            \centering
            \includegraphics[width=0.85\linewidth]{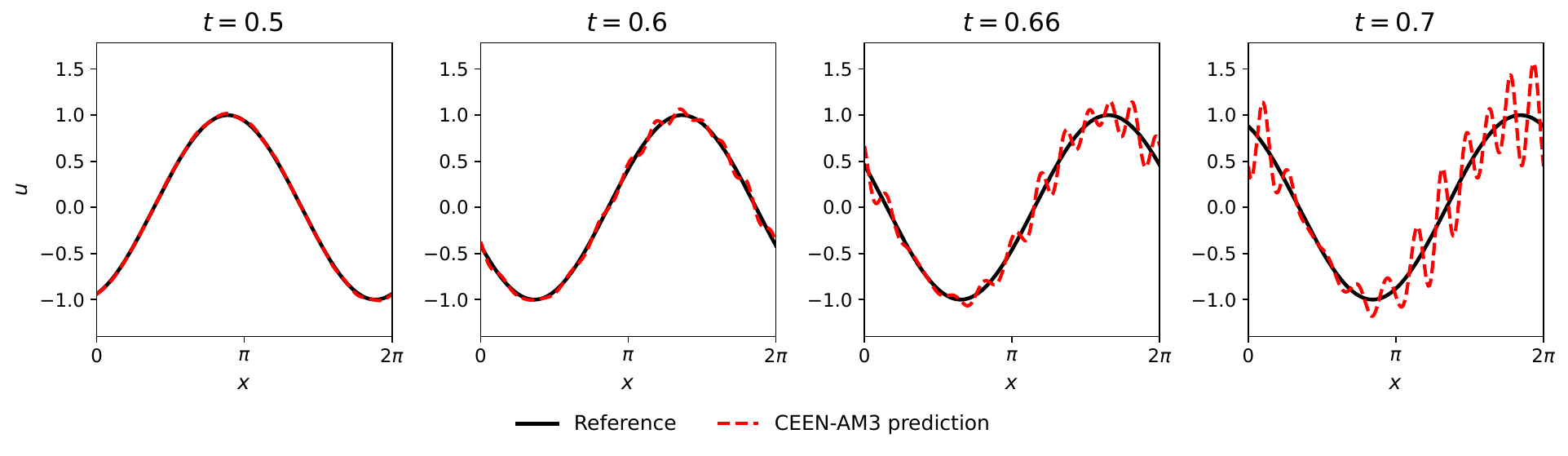}
            \caption{}
        \end{subfigure}
        \caption{Growth of high-frequency error in the CEEN-AM3 convection run with SSBroyden at $h=0.02$ and a local loss tolerance of $10^{-8}$. (a) Total relative spatial $L_2$ error and the contribution from Fourier modes $|k|\geq10$ over time. Markers indicate the times shown in (b). (b) Exact and predicted solution profiles at $t=0.50$, $0.60$, $0.66$, and $0.70$.}
        \label{fig:convection_am3}
    \end{figure}

    The convection experiment illustrates how short-wavelength errors can grow with AM3 integration. Fig.~\ref{fig:convection_am3}-(a) shows the total relative $L_2$ error of CEEN-AM3 and its high-frequency component from Fourier modes with $|k|\geq10$. The high-frequency component comes to dominate the total error as the integration proceeds. At $t=0.70$, its $L_2$ norm reaches $0.3498$, close to the total relative error of $0.3504$. Fig.~\ref{fig:convection_am3}-(b) shows the corresponding growth of short-wavelength oscillations in the predicted profiles.

\begin{figure}[!htbp]
        \centering
        \includegraphics[width=0.8\linewidth]{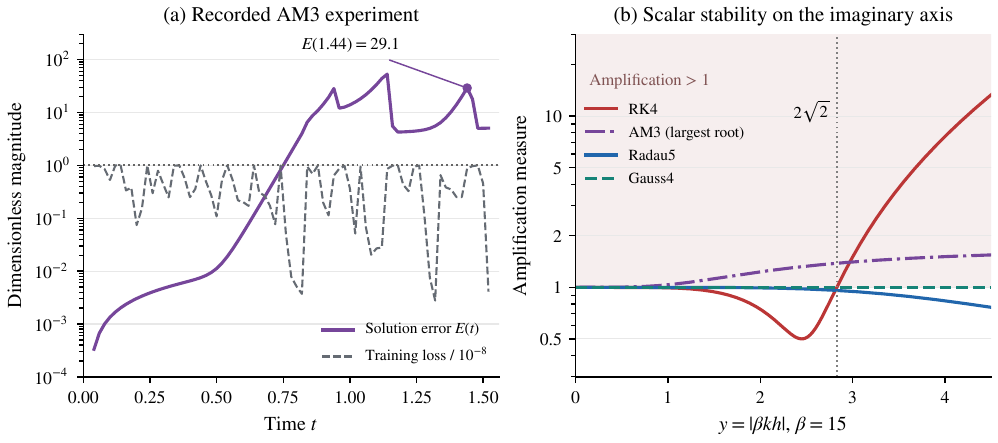}
        \caption{Training loss and linear stability for the convection problem. (a) Relative solution error and normalized training loss for CEEN-AM3. (b) Scalar amplification along the imaginary axis for exactly solved time discretizations. The curves show $|R(iy)|$ for RK4, Radau5, and Gauss4 and the largest characteristic-root modulus for AM3. The shaded region indicates amplification factors greater than one, and the vertical line marks the RK4 stability limit $|y|=2\sqrt{2}$.}
        \label{fig:convection_integrator_choice}
    \end{figure}

    Fig.~\ref{fig:convection_integrator_choice}-(a) shows that the solution error grows even though every training step satisfies the local training tolerance of $10^{-8}$. The scalar stability analysis in Fig.~\ref{fig:convection_integrator_choice}-(b) illustrates how AM3 can amplify perturbations. For the convection equation, a Fourier mode with wavenumber $k$ corresponds to $z=-15ikh$. The largest AM3 characteristic-root modulus exceeds one for some purely imaginary $z$, so AM3 fails the A-stability condition and can amplify perturbations even when its discrete equations are solved exactly.

    Small high-frequency perturbations can arise during neural training and grow under subsequent CEEN-AM3 training. In the run shown in Fig.~\ref{fig:convection_am3}, the amplitude of the $|k|=10$ mode grows by a geometric mean factor of $1.407$ per step over $0.20\leq t\leq0.70$. This factor matches the modulus of the dominant AM3 root at that wavenumber, supporting the interpretation that AM3 amplified the high-frequency perturbations present in the learned solution. This result highlights the importance of choosing a time integrator whose stability properties are suited to the dynamics of the PDE.

\subsubsection{Stability of explicit and implicit Runge--Kutta methods}\label{subsubsec:numerical_convection_stability}
    Explicit Runge--Kutta methods can also amplify high-frequency perturbations. In the convection problem, a Fourier mode with wavenumber $k$ has eigenvalue $\lambda_k=-15ik$. For $z=h\lambda_k$, the stability functions of the explicit Heun method and the classical fourth-order Runge--Kutta method (RK4) are
    \begin{equation}\label{eq:convection_explicit_rk_stability}
        R_{\mathrm{H}}(z)=1+z+\frac{z^2}{2},
        \qquad
        R_{\mathrm{RK4}}(z)=1+z+\frac{z^2}{2}+\frac{z^3}{6}+\frac{z^4}{24}.
    \end{equation}
    For explicit Heun, $|R_{\mathrm{H}}(iy)|=(1+y^4/4)^{1/2}$ for real $y$, so every nonzero imaginary-axis mode is amplified~\cite{leveque2007finite}. At $h=0.001$, exact Heun updates amplify an initial perturbation in the $|k|=10$ mode by a factor of $1.0000633$ per time step, or $1.37$ over $T=5$. Increasing $h$ to $0.0025$ raises the cumulative amplification factor to $138.61$ over the same interval. This increase in amplification is consistent with the TENG-Heun results in Fig.~\ref{fig:hceen_convection_order_combined}, where $E(5)\approx2.8\times10^{-3}$ at $h=0.001$ but $E(5)>1$ at all larger tested step sizes. On the other hand, with exact stage evaluations, RK4 leaves the amplitude of a mode unchanged or reduces it for $|h\lambda_k|\leq2\sqrt{2}$, as shown in Fig.~\ref{fig:convection_integrator_choice}-(b). For $|k|=10$, the one-step amplification factor is $0.99885$ at $h=0.005$ and $1.50520$ at $h=0.02$. Similarly, Fig.~\ref{fig:hceen_convection_order_combined} shows that TENG-RK4 achieves a small final error at $h=0.005$ but diverges at $h=0.02$.

    All four IRK schemes used in HiQ-CEEN are A-stable and therefore satisfy $|R(-15ikh)|\leq1$ for every Fourier mode. As shown in Fig.~\ref{fig:convection_integrator_choice}-(b), Gauss4 preserves the amplitude of each mode, whereas Radau5 damps high-frequency perturbations. For $|k|=10$ and $h=0.02$, their one-step amplification factors are $1$ and $0.94651$, respectively. By Parseval's identity, the bound on each mode implies that the time-stepping map $\Phi_h$ of each exactly solved IRK scheme is nonexpansive in $L^2(\Omega)$ for this periodic convection problem. Thus, the error propagation bound in Eq.~\eqref{eq:hiq_analysis_stability_consistency} holds with $\kappa=0$.

    These amplification factors describe the propagation of existing errors when the stage equations are solved exactly. In neural time integration, each local solve can introduce additional errors. For example, the accuracy of TENG-RK4 can depend strongly on the number of stage projection iterations even at a fixed time-step size (Appendix~F). In HiQ-CEEN, the choice of an A-stable IRK scheme controls error propagation for the convection problem, while joint minimization of the coupled residuals aims to reduce the local training contribution in Eq.~\eqref{eq:hiq_analysis_recurrence}.

%
%
\subsection{2D Allen-Cahn equation}\label{subsec:numerical_allencahn2d}

    The two-dimensional Allen--Cahn equation tests nonlinear reaction--diffusion dynamics. Following the benchmark in~\cite{chen2024teng}, we solve
    \begin{equation}\label{eq:numerical_allencahn2d}
        \begin{aligned}
            &u_t=\nu\Delta u+u-u^3,\quad (x,y)\in[0,2\pi]^2, \quad t\in (0,T]\\
            &u(x,y,0)=\frac{1}{25}\cosh(3\sin x)\sinh(\sin y),
        \end{aligned}
    \end{equation}
    where $\nu=0.005$ with periodic boundary conditions. We evaluate the final relative $L_2$ error at $T=4$ against a resolved Fourier reference. In the HiQ-CEEN refinement experiments, we keep the network architecture and spatial grids fixed while varying the time step $h$ and the stage residual-MSE tolerance $\epsilon$. HiQ-CEEN uses a $96^2$ grid for training, a $128^2$ grid for residual validation, and $512^2$ grid for test.

    \begin{figure}[!htbp]
        \centering
        \begin{subfigure}[t]{0.49\linewidth}
            \centering
            \includegraphics[width=\linewidth]{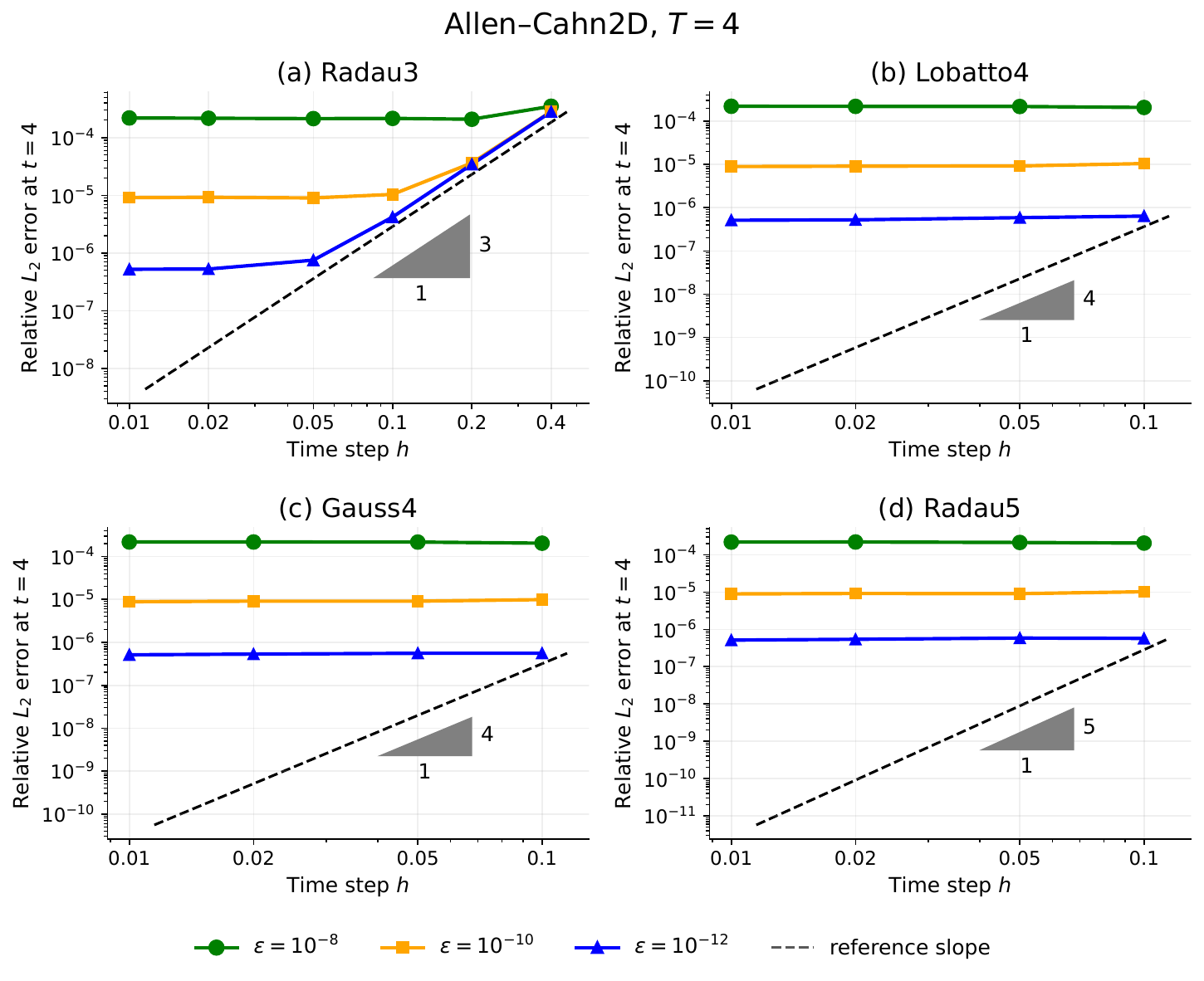}
            \caption{}
        \end{subfigure}
        \begin{subfigure}[t]{0.49\linewidth}
            \centering
            \includegraphics[width=\linewidth]{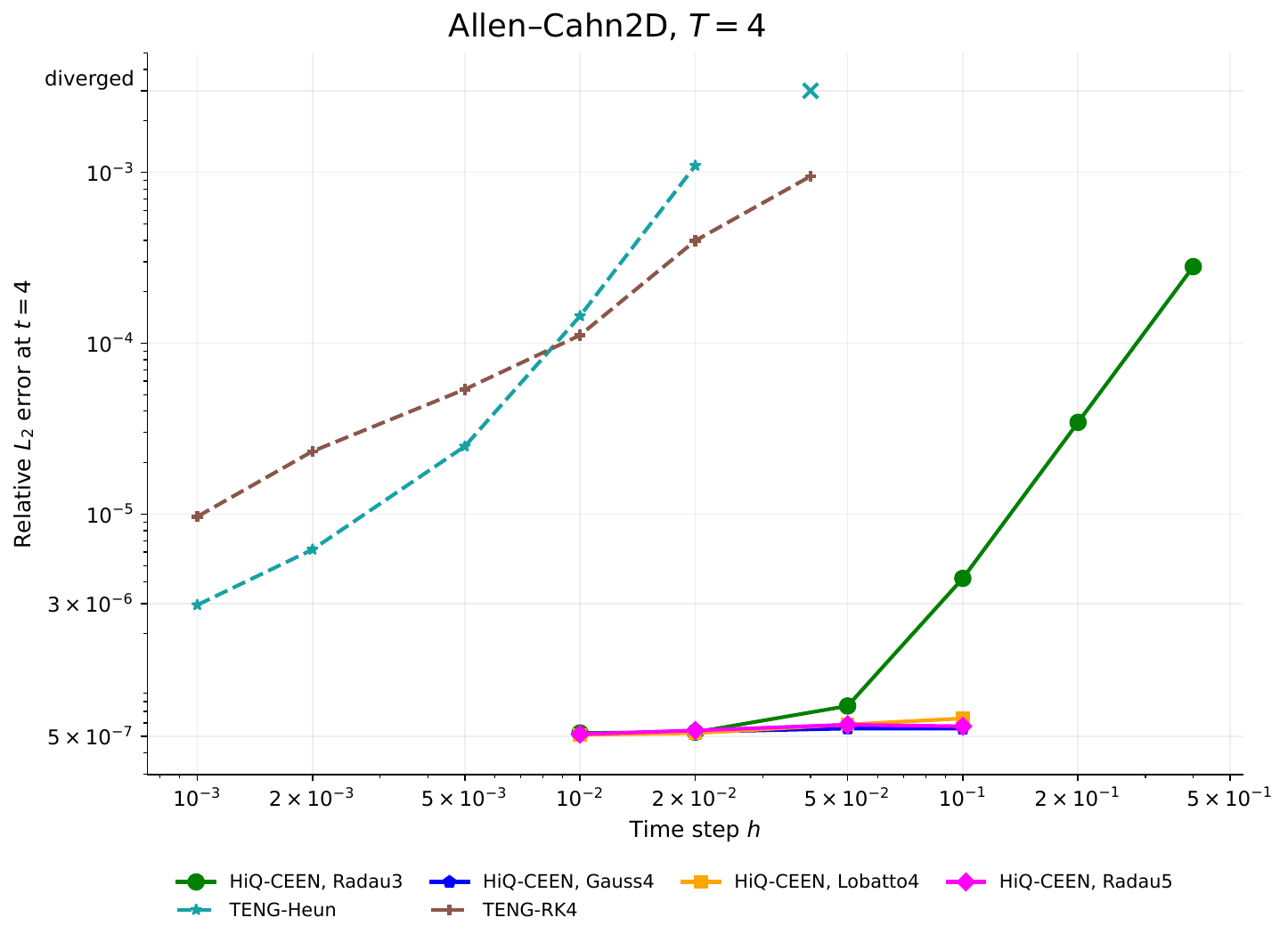}
            \caption{}
        \end{subfigure}
        \caption{Temporal convergence and tolerance sensitivity for the two-dimensional Allen--Cahn equation at $T=4$. (a) Final relative $L_2$ error $E(4)$ versus time step $h$ for the four IRK schemes within HiQ-CEEN at $\epsilon\in\{10^{-8},10^{-10},10^{-12}\}$. Dashed lines indicate the formal temporal orders. (b) Comparison of HiQ-CEEN at $\epsilon=10^{-12}$ with TENG-Heun and TENG-RK4 initialized from the official TENG checkpoint. The cross marks a completed run with $E(4)\geq1$.}
        \label{fig:allencahn2d_slope}
    \end{figure}

    \paragraph{Temporal accuracy}
    Fig.~\ref{fig:allencahn2d_slope}-(a) shows the temporal convergence of the four IRK schemes within HiQ-CEEN at $T=4$. At $\epsilon=10^{-12}$, Radau3 exhibits approximately third-order convergence between $h=0.05$ and $h=0.4$. Gauss4, Lobatto4, and Radau5 show nearly flat error curves across their tested ranges, and Radau3 reaches a similar plateau at small $h$. Tightening $\epsilon$ lowers the observed plateau by more than two orders of magnitude over the tested tolerance range.

    The final-time error bound in Eq.~\eqref{eq:hiq_analysis_uniform_error} helps explain the observed error plateau. Under the stability and residual-control assumptions, the bound consists of the propagated initial condition error, an $O(h^p)$ temporal discretization term, and an $O(\sqrt{\epsilon})$ local training term. When the temporal discretization error is sufficiently small, local training errors may limit further improvements in solution accuracy. In Fig.~\ref{fig:allencahn2d_slope}-(a), the mean final errors across the four HiQ-CEEN schemes at $h=0.02$ are $2.18\times10^{-4}$, $9.15\times10^{-6}$, and $5.32\times10^{-7}$ for $\epsilon=10^{-8}$, $10^{-10}$, and $10^{-12}$, respectively. These values are approximately $2.18$, $0.92$, and $0.53$ times $\sqrt{\epsilon}$, consistent with local training accuracy limiting the gains from further time-step refinement. The relatively slow evolution of the Allen--Cahn solution may partly explain the high accuracy observed even at large time steps. An independent Fourier-collocation calculation with Radau5 on a $256^2$ grid yields a final relative error of $5.94\times10^{-10}$ even at $h=0.1$.
    
    Fig.~\ref{fig:allencahn2d_slope}-(b) compares HiQ-CEEN at $\epsilon=10^{-12}$ with TENG-Heun and TENG-RK4. As discussed above, the error curves for Gauss4, Lobatto4, and Radau5 remain nearly flat over the tested step sizes, obscuring their formal fourth- and fifth-order convergence. All three schemes nonetheless achieve lower final errors at larger time steps than either TENG variant in this benchmark. At $h=0.1$, their final errors are below $6.4\times10^{-7}$. The lowest errors in the TENG sweeps are $2.94\times10^{-6}$ for TENG-Heun and $9.67\times10^{-6}$ for TENG-RK4, both obtained at $h=0.001$.

%
%
\subsection{2D Burgers' equation}\label{subsec:numerical_burgers2d}
    Finally, we consider the two-dimensional viscous Burgers equation, which combines nonlinear transport with diffusion. The governing equation can be expressed as follows:
    \begin{equation}\label{eq:numerical_burgers2d}
        \begin{aligned}
            &u_t + u(u_x+u_y) = \nu\Delta u,
            \quad (x,y)\in[0,2\pi]^2,\quad t\in(0,T],\\
            &u(x,y,0)=\frac{1}{25}\cosh(3\sin x)\sinh(\sin y),
        \end{aligned}
    \end{equation}
    where $\nu=0.01$ and we enforce periodic boundary conditions in both spatial directions using sine and cosine input features~\cite{chen2024teng}. We evaluate the final relative $L_2$ error $E(4)$ against the reference solution. HiQ-CEEN uses a $96^2$ grid for training, a $128^2$ grid for residual validation, and $512^2$ grid for test.

    \begin{figure}[!htbp]
        \centering
        \begin{subfigure}[t]{0.49\linewidth}
            \centering
            \includegraphics[width=\linewidth]{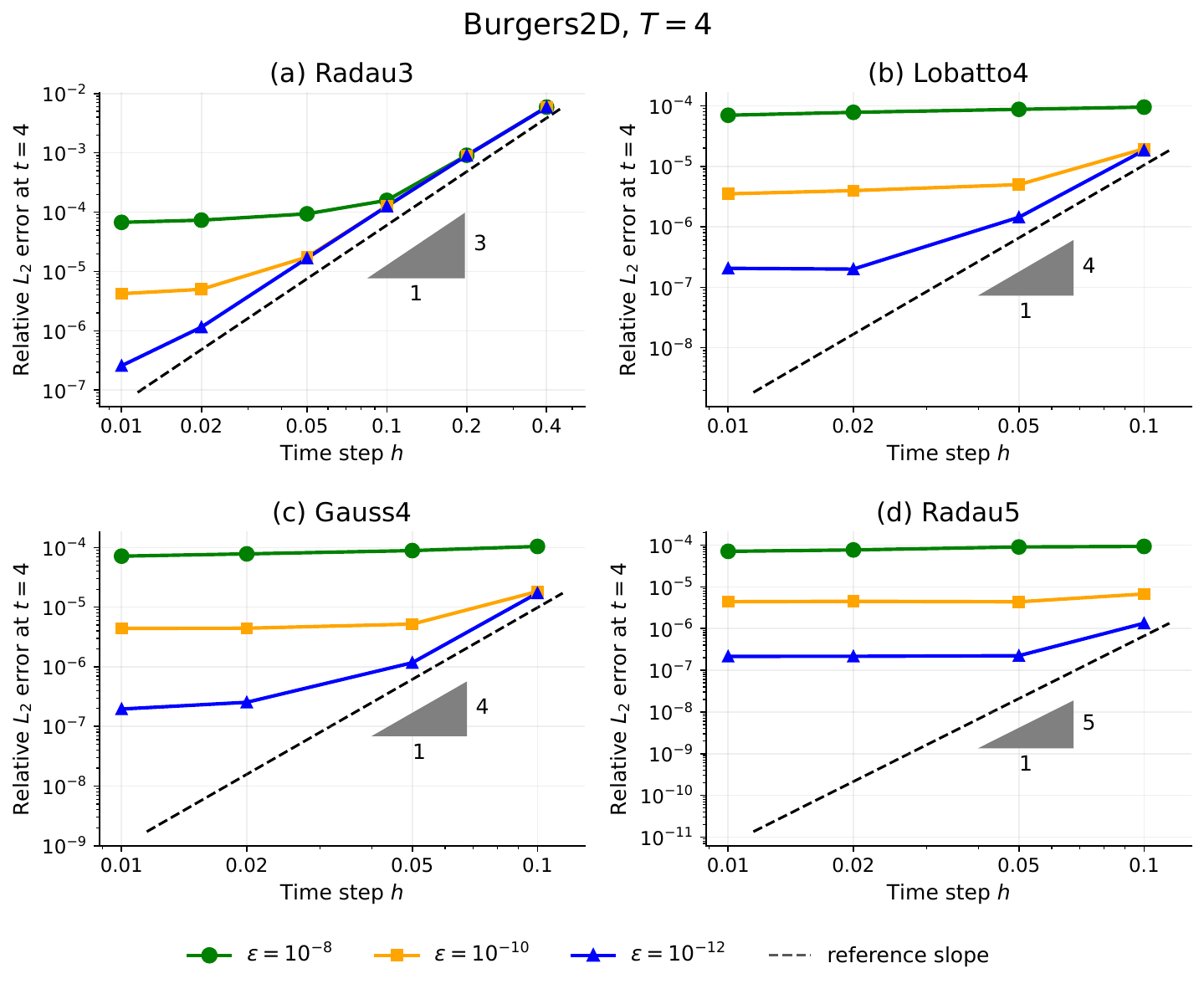}
            \caption{}
        \end{subfigure}
        \begin{subfigure}[t]{0.49\linewidth}
            \centering
            \includegraphics[width=\linewidth]{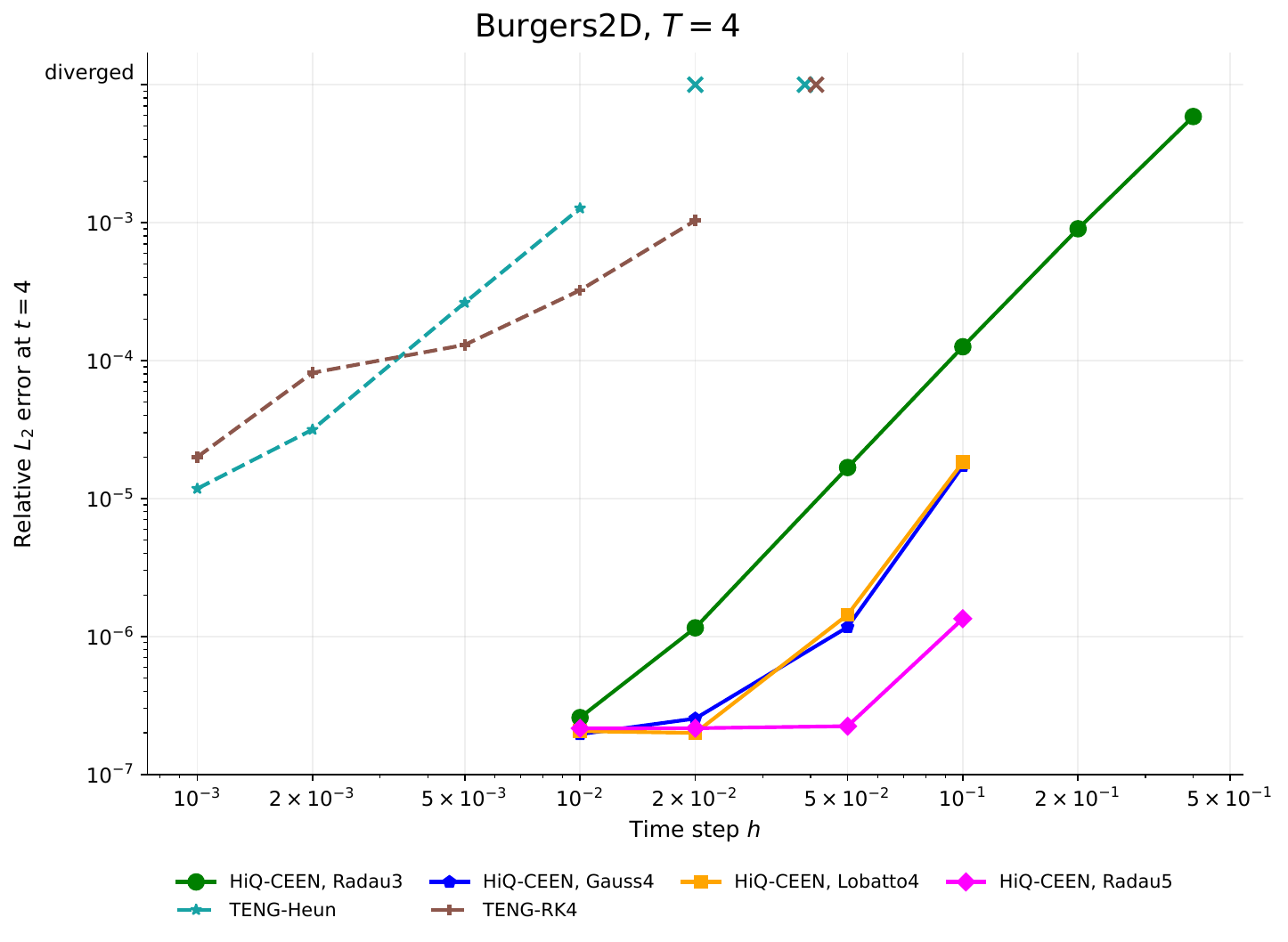}
            \caption{}
        \end{subfigure}
        \caption{Temporal convergence for the two-dimensional Burgers equation at $T=4$. (a) Final relative $L_2$ error $E(4)$ versus time step $h$ for four HiQ-CEEN schemes at stage tolerances $\epsilon\in\{10^{-8},10^{-10},10^{-12}\}$. Dashed lines indicate the formal temporal orders. (b) HiQ-CEEN at $\epsilon=10^{-12}$ compared with TENG-Heun and TENG-RK4. Crosses mark completed runs with $E(4)\geq1$.}
        \label{fig:burgers2d_slope}
    \end{figure}

    \paragraph{Temporal accuracy}
    Fig.~\ref{fig:burgers2d_slope}-(a) shows how the time step $h$ and stage tolerance $\epsilon$ affect the accuracy of HiQ-CEEN. At $\epsilon=10^{-12}$, the Burgers results follow the formal temporal orders more closely at larger step sizes than the Allen--Cahn results, particularly for Radau3, Gauss4 and Lobatto4. As $h$ decreases, the error curves flatten at levels that depend on the tolerance. At $h=0.01$, the smallest step size tested for all four schemes, the mean final errors are $7.00\times10^{-5}$, $4.14\times10^{-6}$, and $2.19\times10^{-7}$ for $\epsilon=10^{-8}$, $10^{-10}$, and $10^{-12}$, respectively. These error levels are consistent in magnitude with the $O(\sqrt{\epsilon})$ local training contribution in Eq.~\eqref{eq:hiq_analysis_uniform_error}.

    Fig.~\ref{fig:burgers2d_slope}-(b) compares the final relative $L_2$ error $E(4)$ as a function of the time step $h$ for the four HiQ-CEEN schemes at $\epsilon=10^{-12}$, TENG-Heun, and TENG-RK4. In the tested sweeps, HiQ-CEEN achieves comparable or smaller errors than the TENG methods at larger time steps. Within HiQ-CEEN, the higher-order schemes also achieve comparable accuracy at larger step sizes. For example, final errors on the order of $10^{-6}$ are obtained at $h=0.02$ with Radau3, $h=0.05$ with Lobatto4 and Gauss4, and $h=0.1$ with Radau5.

    \begin{figure}[!htbp]
        \centering
        \begin{subfigure}[t]{0.49\linewidth}
            \centering
            \includegraphics[width=\linewidth]{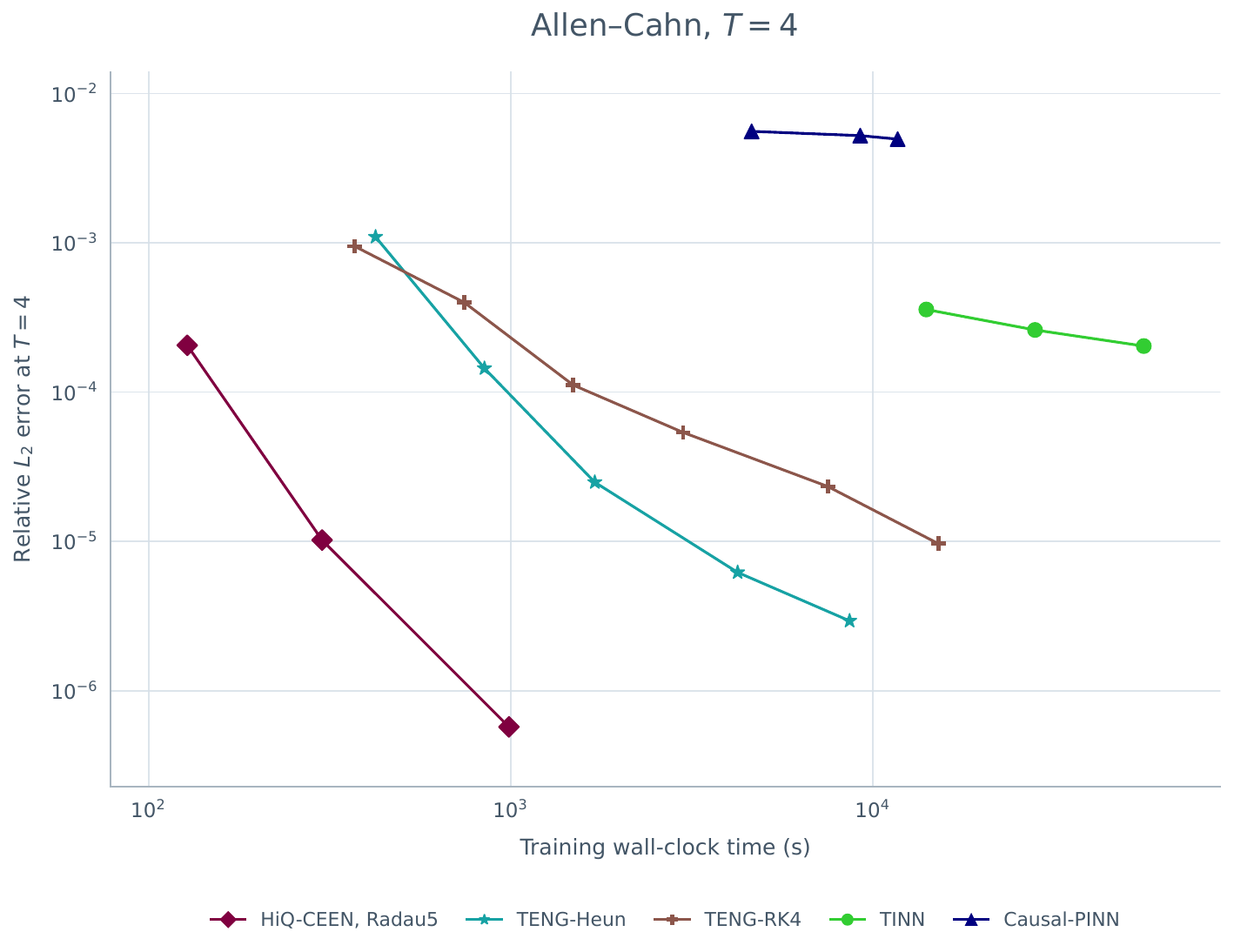}
            \caption{}
        \end{subfigure}
        \begin{subfigure}[t]{0.49\linewidth}
            \centering
            \includegraphics[width=\linewidth]{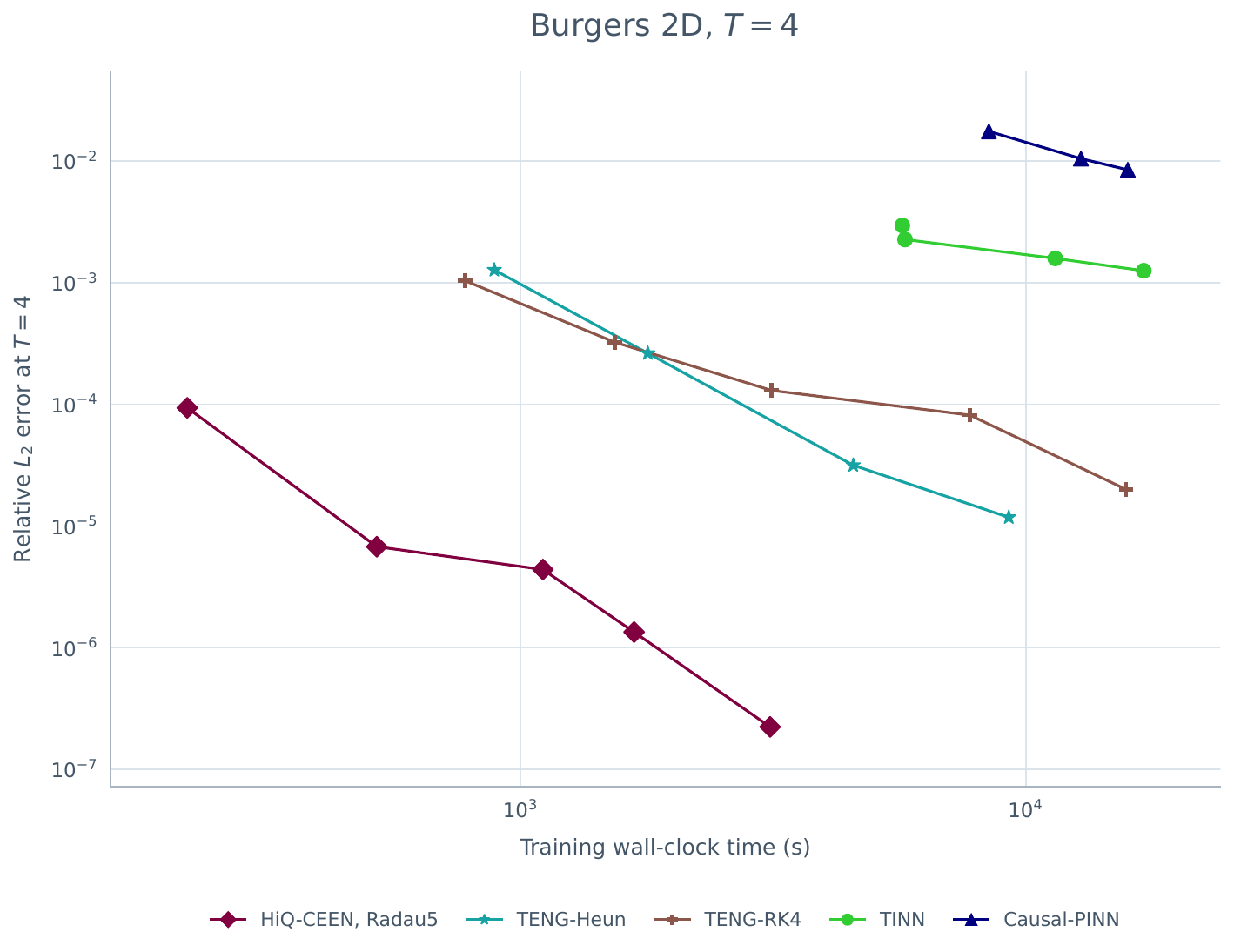}
            \caption{}
        \end{subfigure}
        \caption{Final relative $L_2$ error $E(4)$ versus wall-clock training time for the two-dimensional Allen--Cahn (a) and Burgers (b) equations. Both panels compare HiQ-CEEN with Radau5 against TENG-Heun, TENG-RK4, TINNs, and Causal PINN. Connecting lines serve as visual guides.}
        \label{fig:2d_accuracy_time}
    \end{figure}

    \paragraph{Accuracy and training cost}
    Fig.~\ref{fig:2d_accuracy_time} compares the final relative $L_2$ error $E(4)$ against wall-clock training time for HiQ-CEEN with Radau5 and four baselines on both two-dimensional problems. For the Allen--Cahn equation in panel~(a), Radau5 reaches $E(4)<10^{-3}$ in $127.7$~s, compared with $369.7$~s for TENG-RK4, $844.8$~s for TENG-Heun, and $14\,022.8$~s for TINNs. The lowest plotted error for Causal PINN is $4.94\times10^{-3}$, above this target. For the Burgers equation in panel~(b), Radau5 reaches the same target in $218.6$~s, compared with $1536.0$~s for TENG-RK4 and $1783.4$~s for TENG-Heun. TINNs and Causal PINN reach minimum plotted errors of $1.25\times10^{-3}$ and $8.46\times10^{-3}$, respectively, both above this target. In both panels, Radau5 is the only method to reach $E(4)<10^{-6}$, achieving an error of $5.73\times10^{-7}$ in $987.0$~s for the Allen--Cahn equation.

\section{Conclusion}\label{sec:conclusion}
    This study extends CEENs with higher-order time integration and quasi-Newton optimization for accurate and efficient long-time simulation of PDEs. HiQ-CEEN preserves CEENs' sequential training structure, constructs coupled local residuals from IRK schemes of orders three to five and solves the resulting least-squares problems using self-scaled quasi-Newton methods. Under the stability and residual-control assumptions of our analysis, the $O(h^p)$ temporal discretization term can dominate the final-time error bound at fixed $T$ when the initial condition error and the local training contribution are sufficiently small.
    
    The convection and KdV experiments show convergence at rates close to the formal temporal orders, and the Schr\"odinger amplitude follows the expected rates over the coarser part of the tested step-size range. Among the tested settings of the four IRK schemes, Radau5 reaches both $E(5)<10^{-3}$ and $E(5)<10^{-5}$ with the shortest recorded training time on all three one-dimensional benchmarks. In the Schr\"odinger ablation study, replacing Adam with SSBroyden in trapezoidal CEENs reduces the time required to reach comparable errors. With SSBroyden used in both formulations, HiQ-CEEN with Radau5 achieves lower errors at comparable training times. The reported Radau5 configurations also integrate all three problems to $T=100$ with final relative $L_2$ errors of order $10^{-3}$.

    Realizing these accuracy gains requires stable error propagation and sufficiently accurate local solves. In the convection tests, high-frequency perturbations grow with AM3 even when the local residuals satisfy the prescribed tolerance. In the Schr\"odinger, Allen--Cahn, and Burgers experiments, the solution errors level off at small time steps, and tightening the local residual tolerance lowers the observed plateau. For both two-dimensional problems, Radau3 reaches the $10^{-3}$ accuracy target in the shortest training time among the four IRK schemes, indicating that the most efficient scheme can depend on the problem and the prescribed accuracy.

    Future work will investigate how to select the time step and local residual tolerance adaptively to balance temporal discretization and training errors. We will also examine how to extend the local residual formulation to complex geometries and nonperiodic boundary conditions.

\section*{Acknowledgements}
This work was supported by Institute of
Information \& communications Technology Planning \& Evaluation (IITP) grant funded by the Korea government (MSIT) (No. RS-2026-25587486).

\section*{Appendix A. Experimental protocol for the CEENs convection studies}\label{sec:appendix_a}

    The experiments in Section~\ref{sec:ceen} use trapezoidal CEENs with Adam to solve the periodic convection problem in Eq.~\eqref{eq:ceen_dt_convection_problem} up to $T=5$. Each experiment uses a Fourier-embedded MLP with modes $1$ and $2$, sine activation, and two hidden layers of width 15. We train in double precision on a single NVIDIA GeForce RTX 4090 GPU, using 65 spatial points for training and 2049 for error evaluation. We use a parallel block size of $M=5$ for CEENs, and Adam uses a learning rate of $10^{-3}$ and moment coefficients $(0.999,0.999)$. A local fit stops when it meets the tolerance, reaches $10^5$ updates, or shows no improvement for $2\times10^4$ updates.

    Tables~\ref{tab:ceen_dt_budget} and~\ref{tab:ceen_optimization_attainment_transposed} provide detailed numerical results for the temporal refinement and tolerance-sweep experiments in Sections~\ref{subsec:ceen_dt_cost} and~\ref{subsec:ceen_optimization_cost}, respectively. Here, $L_n$ denotes the saved residual MSE on the training grid at time step $n$, and ``Attained'' denotes the percentage of time steps satisfying $L_n\leq\epsilon$.

    \begin{table}[!htbp]
        \centering
        \caption{Accuracy--cost trade-off for trapezoidal CEENs on the convection equation $T=5$ with $\epsilon=10^{-5}$.}
        \label{tab:ceen_dt_budget}
        \small
        \setlength{\tabcolsep}{5pt}
        \begin{tabular}{rrrrrr}
            \hline
            $h$ & $N$ & $E$ & \makecell{Adam updates\\($10^6$)} & \makecell{Attained\\($\%$)} & \makecell{Total training\\time (hours)} \\
            \hline
            0.02     & 250  & $5.4795\times10^{-1}$ & 2.898   & 100.00 & 0.217 \\
            0.01     & 500  & $1.4033\times10^{-1}$ & 7.846   & 99.40  & 0.579 \\
            0.005    & 1000 & $3.5102\times10^{-2}$ & 22.254  & 97.10  & 1.568 \\
            0.0025   & 2000 & $8.6796\times10^{-3}$ & 66.093  & 90.00  & 4.617 \\
            0.00125  & 4000 & $2.1952\times10^{-3}$ & 209.627 & 74.43  & 14.530 \\
            0.000625 & 8000 & $5.4504\times10^{-4}$ & 660.599 & 32.75  & 46.086 \\
            \hline
        \end{tabular}
    \end{table}

    \begin{table}[!htbp]
        \centering
        \caption{Tolerance-sweep results at $T=5$, with tolerances in columns and metrics grouped by time-step size.}
        \label{tab:ceen_optimization_attainment_transposed}
        \footnotesize
        \setlength{\tabcolsep}{2pt}
        \renewcommand{\arraystretch}{1.05}
        \resizebox{\linewidth}{!}{%
        \begin{tabular}{@{}l*{8}{r}@{}}
            \hline
            Metric / $\epsilon$ & $10^{-2}$ & $10^{-3}$ & $10^{-4}$ & $10^{-5}$ & $10^{-6}$ & $10^{-7}$ & $10^{-8}$ & $10^{-9}$ \\
            \hline
            \multicolumn{9}{l}{\rule{0pt}{2.3ex}$h=0.02$} \\
            Attained (\%) & 100.00 & 100.00 & 100.00 & 100.00 & 98.00 & 86.00 & 30.80 & 0.80 \\
            Median $L_n$ & $8.66\mathrm{e}{-3}$ & $9.39\mathrm{e}{-4}$ & $9.62\mathrm{e}{-5}$ & $9.79\mathrm{e}{-6}$ & $9.91\mathrm{e}{-7}$ & $9.94\mathrm{e}{-8}$ & $1.52\mathrm{e}{-8}$ & $1.60\mathrm{e}{-8}$ \\
            Final $E$ & $5.703\mathrm{e}{-1}$ & $5.388\mathrm{e}{-1}$ & $5.491\mathrm{e}{-1}$ & $5.474\mathrm{e}{-1}$ & $5.483\mathrm{e}{-1}$ & $5.481\mathrm{e}{-1}$ & $5.481\mathrm{e}{-1}$ & $5.481\mathrm{e}{-1}$ \\
            Training time (h) & 0.04 & 0.06 & 0.13 & 0.21 & 0.36 & 0.65 & 1.47 & 1.74 \\
            \hline
            \multicolumn{9}{l}{\rule{0pt}{2.3ex}$h=0.01$} \\
            Attained (\%) & 100.00 & 100.00 & 100.00 & 99.60 & 92.60 & 63.60 & 4.80 & 0.00 \\
            Median $L_n$ & $9.29\mathrm{e}{-3}$ & $9.54\mathrm{e}{-4}$ & $9.63\mathrm{e}{-5}$ & $9.85\mathrm{e}{-6}$ & $9.94\mathrm{e}{-7}$ & $9.96\mathrm{e}{-8}$ & $5.88\mathrm{e}{-8}$ & $6.09\mathrm{e}{-8}$ \\
            Final $E$ & $1.960\mathrm{e}{-1}$ & $1.398\mathrm{e}{-1}$ & $1.422\mathrm{e}{-1}$ & $1.396\mathrm{e}{-1}$ & $1.404\mathrm{e}{-1}$ & $1.401\mathrm{e}{-1}$ & $1.401\mathrm{e}{-1}$ & $1.401\mathrm{e}{-1}$ \\
            Training time (h) & 0.09 & 0.19 & 0.33 & 0.55 & 1.03 & 2.19 & 3.44 & 3.54 \\
            \hline
            \multicolumn{9}{l}{\rule{0pt}{2.3ex}$h=0.005$} \\
            Attained (\%) & 100.00 & 100.00 & 100.00 & 96.60 & 81.80 & 21.10 & 0.50 & 0.00 \\
            Median $L_n$ & $9.57\mathrm{e}{-3}$ & $9.59\mathrm{e}{-4}$ & $9.76\mathrm{e}{-5}$ & $9.92\mathrm{e}{-6}$ & $9.94\mathrm{e}{-7}$ & $2.63\mathrm{e}{-7}$ & $2.45\mathrm{e}{-7}$ & $2.52\mathrm{e}{-7}$ \\
            Final $E$ & $1.165\mathrm{e}{-1}$ & $3.710\mathrm{e}{-2}$ & $3.812\mathrm{e}{-2}$ & $3.440\mathrm{e}{-2}$ & $3.550\mathrm{e}{-2}$ & $3.512\mathrm{e}{-2}$ & $3.516\mathrm{e}{-2}$ & $3.515\mathrm{e}{-2}$ \\
            Training time (h) & 0.28 & 0.54 & 0.87 & 1.60 & 3.13 & 6.24 & 7.07 & 7.05 \\
            \hline
            \multicolumn{9}{l}{\rule{0pt}{2.3ex}$h=0.0025$} \\
            Attained (\%) & 100.00 & 100.00 & 99.70 & 90.00 & 47.50 & 1.60 & 0.00 & 0.00 \\
            Median $L_n$ & $9.51\mathrm{e}{-3}$ & $9.69\mathrm{e}{-4}$ & $9.87\mathrm{e}{-5}$ & $9.94\mathrm{e}{-6}$ & $1.06\mathrm{e}{-6}$ & $9.45\mathrm{e}{-7}$ & $9.74\mathrm{e}{-7}$ & $9.74\mathrm{e}{-7}$ \\
            Final $E$ & $8.936\mathrm{e}{-2}$ & $2.011\mathrm{e}{-2}$ & $1.365\mathrm{e}{-2}$ & $8.184\mathrm{e}{-3}$ & $9.145\mathrm{e}{-3}$ & $8.788\mathrm{e}{-3}$ & $8.806\mathrm{e}{-3}$ & $8.783\mathrm{e}{-3}$ \\
            Training time (h) & 0.82 & 1.49 & 2.41 & 4.72 & 10.34 & 13.90 & 14.03 & 14.09 \\
            \hline
        \end{tabular}%
        }
    \end{table}

\section*{Appendix B. Butcher tableaux for the implicit Runge--Kutta schemes}\label{sec:appendix_b}
    Eq.~\eqref{eq:hiq_irk_tableaux} lists the Butcher tableaux for the four IRK schemes introduced in Section~\ref{subsubsec:irk_choice}. In each tableau, the left column contains the stage nodes $c$, the upper-right block contains the stage coefficients $A=(a_{ij})$, and the row below the horizontal line contains the endpoint weights $b^\top$. Row $i$ of $A$ supplies the coefficients for the $i$th stage equation in Eq.~\eqref{eq:hiq_irk_equations}, and $b^\top$ supplies the coefficients for the endpoint update.

    \begin{equation}\label{eq:hiq_irk_tableaux}
        \begin{gathered}
            \text{Radau3:}\quad
            \begin{array}{c|cc}
                \frac13 & \frac5{12} & -\frac1{12}\\
                1 & \frac34 & \frac14\\\hline
                  & \frac34 & \frac14
            \end{array}
            \qquad
            \text{Radau5:}\quad
            \begin{array}{c|ccc}
                \frac{4-\sqrt6}{10} & \frac{88-7\sqrt6}{360} & \frac{296-169\sqrt6}{1800} & \frac{-2+3\sqrt6}{225}\\
                \frac{4+\sqrt6}{10} & \frac{296+169\sqrt6}{1800} & \frac{88+7\sqrt6}{360} & \frac{-2-3\sqrt6}{225}\\
                1 & \frac{16-\sqrt6}{36} & \frac{16+\sqrt6}{36} & \frac19\\\hline
                  & \frac{16-\sqrt6}{36} & \frac{16+\sqrt6}{36} & \frac19
            \end{array}\\[1.2em]
            \text{Gauss4:}\quad
            \begin{array}{c|cc}
                \frac12-\frac{\sqrt3}{6} & \frac14 & \frac14-\frac{\sqrt3}{6}\\
                \frac12+\frac{\sqrt3}{6} & \frac14+\frac{\sqrt3}{6} & \frac14\\\hline
                  & \frac12 & \frac12
            \end{array}
            \qquad
            \text{Lobatto4:}\quad
            \begin{array}{c|ccc}
                0 & \frac16 & -\frac13 & \frac16\\
                \frac12 & \frac16 & \frac5{12} & -\frac1{12}\\
                1 & \frac16 & \frac23 & \frac16\\\hline
                  & \frac16 & \frac23 & \frac16
            \end{array}
        \end{gathered}
    \end{equation}

\section*{Appendix C. Details of self-scaled quasi-Newton optimization}\label{sec:hiq_optimizer_details}
    For a given scaling coefficient $\tau_k>0$, setting $\phi_k=0$ or $\phi_k=1$ in Eq.~\eqref{eq:hiq_ssbroyden_update} gives the self-scaled Davidon--Fletcher--Powell (SS-DFP) or SSBFGS update, respectively. Let $\gamma_k=(\mathbf{y}_k^\top\mathbf{s}_k)^{-1}$. The two updates are
    \begin{equation}\label{eq:hiq_ssdfp_update}
        H_{k+1}^{\mathrm{SS\text{-}DFP}}
        =\frac{1}{\tau_k}
        \left(
            H_k
            -\frac{H_k\mathbf{y}_k\mathbf{y}_k^\top H_k}
                {\mathbf{y}_k^\top H_k\mathbf{y}_k}
        \right)
        +\gamma_k\mathbf{s}_k\mathbf{s}_k^\top,
    \end{equation}
    \begin{equation}\label{eq:hiq_ssbfgs_update}
        H_{k+1}^{\mathrm{SS\text{-}BFGS}}
        =\frac{1}{\tau_k}
        \left(I-\gamma_k\mathbf{s}_k\mathbf{y}_k^\top\right)
        H_k
        \left(I-\gamma_k\mathbf{y}_k\mathbf{s}_k^\top\right)
        +\gamma_k\mathbf{s}_k\mathbf{s}_k^\top.
    \end{equation}
    Using the same $H_k$, $\mathbf{s}_k$, $\mathbf{y}_k$, and $\tau_k$ in both updates, we can express Eq.~\eqref{eq:hiq_ssbroyden_update} as
    \begin{equation}\label{eq:hiq_ssbroyden_combination}
        H_{k+1}
        =(1-\phi_k)H_{k+1}^{\mathrm{SS\text{-}DFP}}
        +\phi_k H_{k+1}^{\mathrm{SS\text{-}BFGS}}.
    \end{equation}
    
    For a descent direction $\mathbf{d}_k$, define the local loss along that direction by
    \begin{equation}\label{eq:hiq_line_search_loss}
        \ell_k(\alpha)
        =\mathcal{L}_n^{\mathrm{res}}
        \left(\Theta_{n+1}^{(k)}+\alpha\mathbf{d}_k;\bar{\theta}_n\right).
    \end{equation}
    With $\ell_k'(0)=\mathbf{g}_k^\top\mathbf{d}_k<0$, a step length $\alpha_k>0$ is accepted if it satisfies the strong-Wolfe conditions
    \begin{equation}\label{eq:hiq_strong_wolfe}
        \ell_k(\alpha_k)\leq\ell_k(0)+c_1\alpha_k\ell_k'(0),
        \qquad
        \left|\ell_k'(\alpha_k)\right|\leq c_2\left|\ell_k'(0)\right|,
        \qquad
        0<c_1<c_2<1.
    \end{equation}
    The first condition requires sufficient decrease in the loss, and the second bounds the magnitude of the directional derivative at the accepted point.

    For each local problem, we initialize $H_0=I$. If the search direction fails the descent test, we reset $H_k$ to the identity and use the negative gradient direction $-\mathbf{g}_k$. If the line search does not yield an acceptable step, we terminate the local optimization. After accepting a step, we use the pair $(\mathbf{s}_k,\mathbf{y}_k)$ in the matrix update only if
    \begin{equation}\label{eq:hiq_curvature_test}
        \mathbf{y}_k^\top\mathbf{s}_k
        >\delta_{\mathrm{curv}}\|\mathbf{s}_k\|_2\|\mathbf{y}_k\|_2,
    \end{equation}
    where $\delta_{\mathrm{curv}}>0$ is a numerical tolerance. If this test fails, we retain the accepted parameter step and skip the matrix update.

\section*{Appendix D. Benchmark protocols and supplementary solution plots}\label{appendix:training_protocol}

    Table~\ref{tab:hiq_ceen_training_hyperparameters} summarizes the hyperparameters used in the HiQ-CEEN experiments and the trapezoidal CEEN baselines. Here, the CEEN experiments use $M=5$ for parallel training. In addition, Table~\ref{tab:hiq_baseline_settings_compact} summarizes the training settings for Causal PINN, TINNs, and TENG.

    \begin{table}[!htbp]
        \centering
        \caption{Hyperparameters for the HiQ-CEEN refinement and trapezoidal CEEN baseline experiments in Section~\ref{sec:numerical_results}. Layer sizes denote hidden-layer widths, and grid sizes give the numbers of spatial points. Iteration limits are listed for the initial condition fit and each time-step fit, in that order.}
        \label{tab:hiq_ceen_training_hyperparameters}
        \small
        \setlength{\tabcolsep}{4pt}
        \renewcommand{\arraystretch}{1.25}
        \begin{tabular}{@{}>{\raggedright\arraybackslash}p{0.2\linewidth}ccccc@{}}
            \hline
            Problem & Layer size & Activation & Training grid & Test grid & \makecell{Iteration\\limits} \\
            \hline
            \multicolumn{6}{@{}l}{\textit{HiQ-CEEN}} \\
            Convection & $[15,15]$ & $\sin$ & 65 & 2049 & $10^5/10^5$ \\
            KdV & $[16,16]$ & $\tanh$ & 129 & 2049 & $10^5/10^5$ \\
            Schr\"odinger & $[16,16]$ & $\tanh$ & 257 & 512 & $10^5/10^5$ \\
            \makecell[l]{Allen--Cahn and\\Burgers (2D)} & $[30,30,30]$ & $\tanh$ & $96^2$ & $512^2$ & $2\times10^4/3\times10^4$ \\
            \hline
            \multicolumn{6}{@{}l}{\textit{CEEN baselines}} \\
            Convection & $[15,15]$ & $\sin$ & 65 & 2049 & $10^5/10^5$ \\
            KdV & $[16,16]$ & $\tanh$ & 129 & 2049 & $10^5/10^5$ \\
            Schr\"odinger & $[16,16]$ & $\tanh$ & 257 & 512 & $10^5/10^5$ \\
            \hline
        \end{tabular}
    \end{table}

    \begin{table}[!htbp]
        \centering
        \caption{Hyperparameters for the Causal PINN, TINN, and TENG experiments in Section~\ref{sec:numerical_results}. Training samples count residual points for Causal PINN and TINNs and spatial grid points for TENG. For TENG, $(a,b)$ denotes $a$ natural-gradient iterations for the first projection and $b$ for each subsequent projection within a time step. Superscript $\dagger$ marks supplementary experiments.}
        \label{tab:hiq_baseline_settings_compact}
        \footnotesize
        \setlength{\tabcolsep}{5pt}
        \renewcommand{\arraystretch}{1.2}
        \begin{tabular}{@{}llccl@{}}
            \hline
            Problem & Hidden-layer widths & Training samples & Test grid & Training setting \\
            \hline
            \multicolumn{4}{@{}l}{\textit{Causal PINN}} & \textit{Window length} \\
            Convection & $[w,w,w]$, $w\in\{64,128,256\}$ & $65\times32$ & 2049 & $0.1,0.2,0.5$ \\
            KdV & $[w,w,w]$, $w\in\{64,128\}$ & $129\times32$ & 2049 & $0.1,0.2,0.5$ \\
            Schr\"odinger & $[w,w,w]$, $w\in\{64,128\}$ & $257\times32$ & 512 & $0.1,0.2,0.5$ \\
            \makecell[l]{Allen--Cahn and\\Burgers (2D)} & $[128,128,128]$ & $576\times32$ & $512^2$ & $0.4,0.5,1.0$ \\
            \hline
            \multicolumn{4}{@{}l}{\textit{TINNs}} & \textit{Epoch limit} \\
            Convection & $[20,20]/[w_t,w_t]$, $w_t\in\{10,25,50\}$ & $10\,010$--$66\,560$ & 2049 & $5\,000$--$100\,000$ \\
            KdV & $[20,20]/[w_t,w_t]$, $w_t\in\{25,50\}$ & $15\,000$ -- $132\,096$ & 2049 & $30\,000$--$40\,000$ \\
            Schr\"odinger & $[20,20]/[w_t,w_t]$, $w_t\in\{25,50\}$ & $15\,000$ -- $263\,168$ & 512 & $10\,000$--$40\,000$ \\
            Allen--Cahn (2D) & $[50,50]/[50,50]$ & $80^2\times64$ & $512^2$ & $10\,000$ \\
            Burgers (2D) & $[50,50]/[50,50]$ & $80^2\times64$ & $512^2$ & $5\,000$ \\
            \hline
            \multicolumn{4}{@{}l}{\textit{TENG-Heun}} & \textit{Projection iterations} \\
            Convection & $[15,15]$ & 65 & 2049 & $(3,2),\ (7,5),\ (10,8)$ \\
            KdV$^{\dagger}$ & $[15,15]$ & 129 & 2049 & $(3,2),\ (7,5),\ (10,8)$ \\
            Schr\"odinger$^{\dagger}$ & $[15,15]$ & 257 & 512 & $(3,2),\ (7,5),\ (10,8)$ \\
            \makecell[l]{Allen--Cahn and\\Burgers (2D)} & $[40,40,40,40,40]$ & $96^2$ & $512^2$ & $(7,5)$ \\
            \hline
            \multicolumn{4}{@{}l}{\textit{TENG-RK4}} & \textit{Projection iterations} \\
            Convection & $[15,15]$ & 65 & 2049 & $(3,2),\ (7,5),\ (10,8)$ \\
            KdV & $[15,15]$, $[20]$ & 129 & 2049 & $(3,2),\ (7,5),\ (10,8)$ \\
            Schr\"odinger & $[15,15]$, $[20]$ & 257 & 512 & $(3,2),\ (7,5),\ (10,8)$ \\
            \makecell[l]{Allen--Cahn and\\Burgers (2D)} & $[40,40,40,40,40]$ & $96^2$ & $512^2$ & $(7,5)$ \\
            \hline
        \end{tabular}
    \end{table}

    \paragraph{Reference solutions}
    For KdV, we use a Fourier Galerkin discretization with 256 periodic grid points and $3/2$ padding for the quadratic term. We integrate the semidiscrete equations using an integrating-factor formulation of adaptive DOP853 with relative and absolute tolerances of $2.5\times10^{-14}$ and $10^{-18}$, respectively. The $T=5$ and $T=100$ experiments use reference trajectories generated to $T=10$ and $T=100$, with maximum internal time steps of $5\times10^{-5}$ and $2.5\times10^{-5}$, respectively. Spatial refinement to 512 points, halving the maximum time step, and direct DOP853 integration give relative $L_2$ differences below $1.2\times10^{-12}$ and $4.4\times10^{-11}$ at the sampled times of the two reference trajectories, respectively.

    For Schr\"odinger, we use a Fourier pseudospectral discretization on 512 periodic cell centers and adaptive DOP853 with relative and absolute tolerances of $5\times10^{-14}$ and $10^{-15}$, respectively. Doubling the spatial resolution, tightening the integration tolerances, and using an independent interaction-picture RK45 solver give relative $L_2$ differences in the complex field below $2.4\times10^{-11}$ at sampled times through $T=100$.

    For the two-dimensional Allen--Cahn and Burgers problems, we follow the Fourier spectral reference procedure of Chen et al.~\cite{chen2024teng}. We compute the initial Fourier coefficients on a $2048^2$ grid and evaluate the nonlinear terms using zero padding to remove aliasing in the retained modes. The maximum Fourier mode in each coordinate is 128 for Allen--Cahn and 192 for Burgers on $[0,4]$. We use classical RK4 with time steps of $2\times10^{-4}$ and $10^{-4}$, respectively, and save both solutions at intervals of $10^{-3}$. Independent DOP853 calculations with maximum modes of 160 and 320 give maximum relative $L_2$ differences of $3.04\times10^{-11}$ and $5.69\times10^{-13}$, respectively, over 81 comparison times through $T=4$.

\begin{figure}[H]
        \centering
        \begin{subfigure}[t]{0.45\linewidth}
            \centering
            \includegraphics[width=\linewidth]{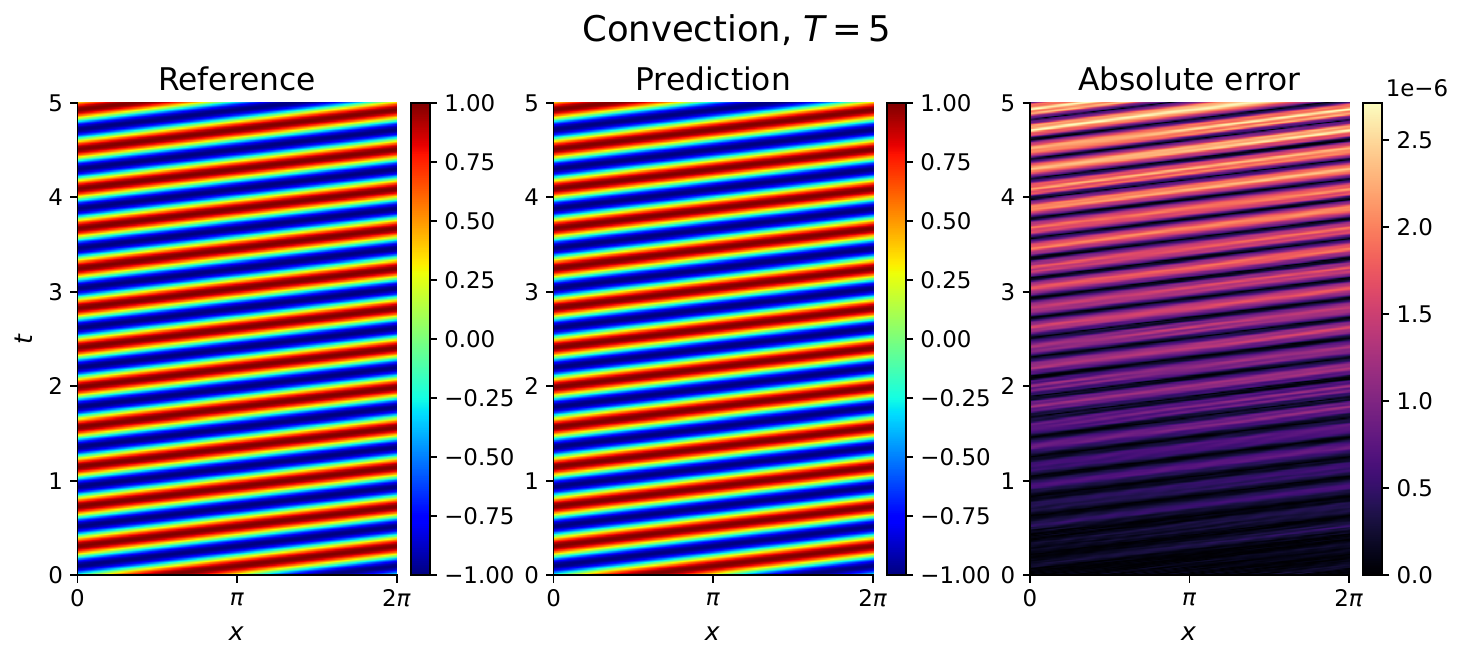}
            \par\smallskip
            \includegraphics[width=\linewidth]{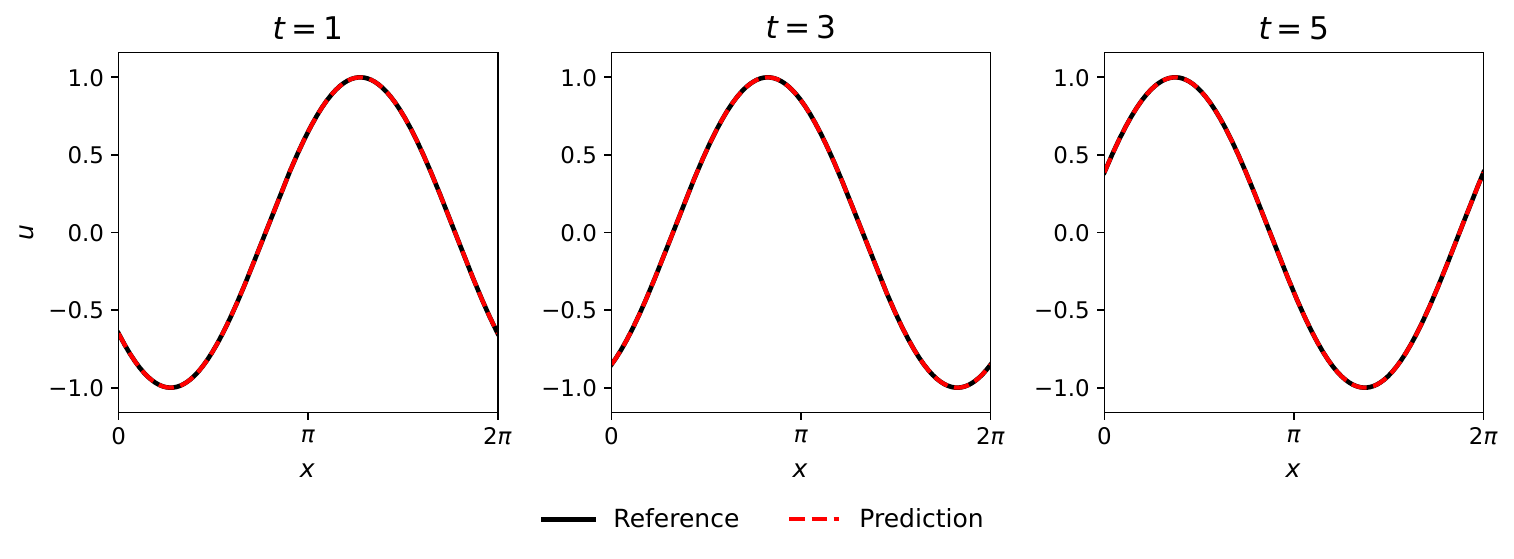}
            \caption{Convection equation.}
            \label{fig:convection_t5_prediction}
        \end{subfigure}\hfill
        \begin{subfigure}[t]{0.45\linewidth}
            \centering
            \includegraphics[width=\linewidth]{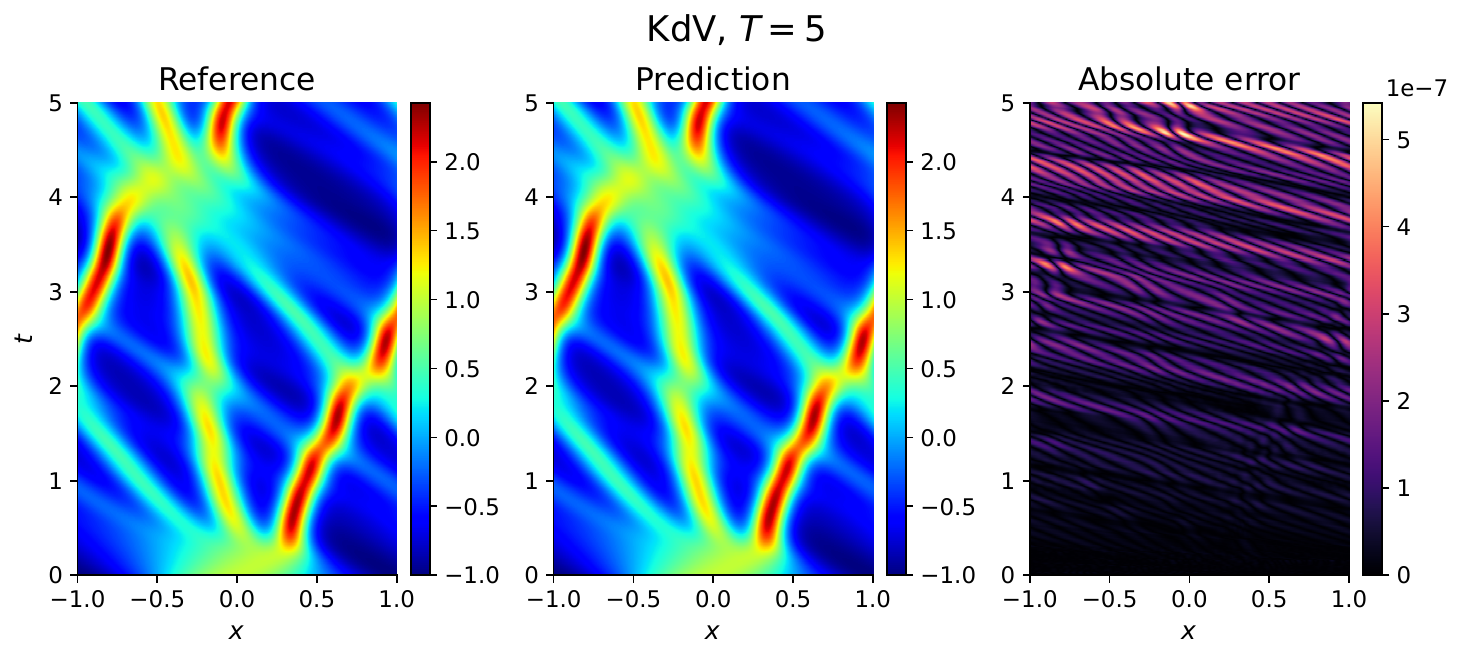}
            \par\smallskip
            \includegraphics[width=\linewidth]{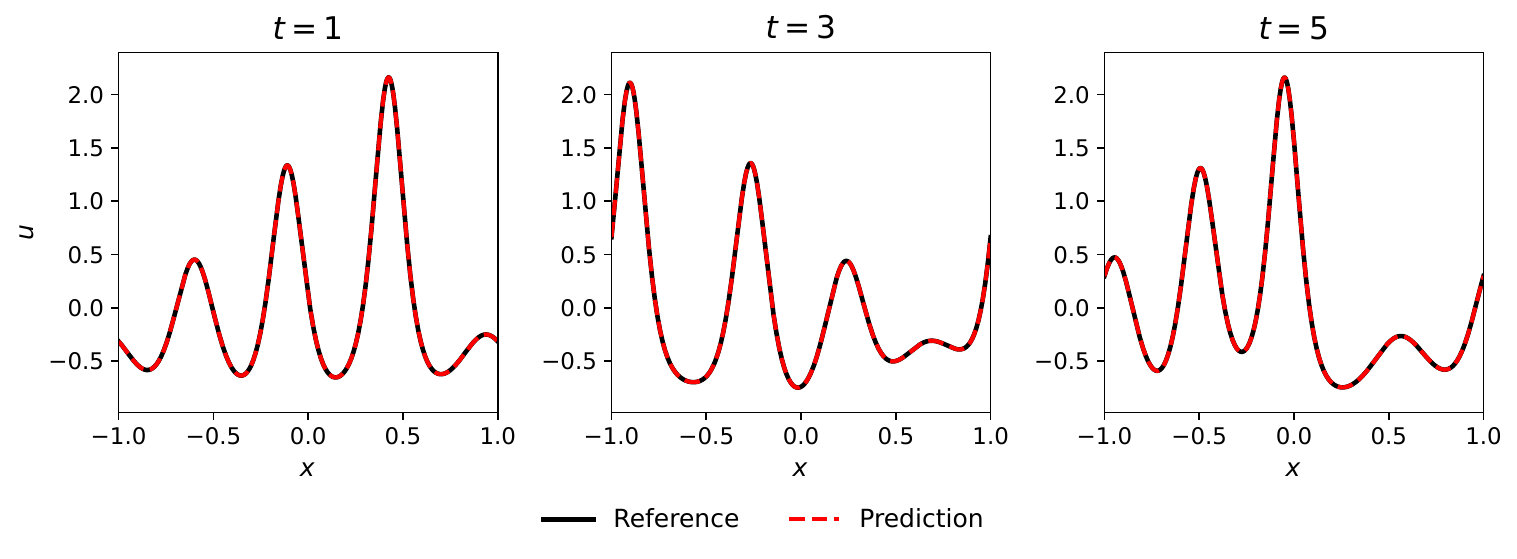}
            \caption{KdV equation.}
            \label{fig:kdv_t5_prediction}
        \end{subfigure}
        \par\medskip
        \begin{subfigure}[t]{0.45\linewidth}
            \centering
            \includegraphics[width=\linewidth]{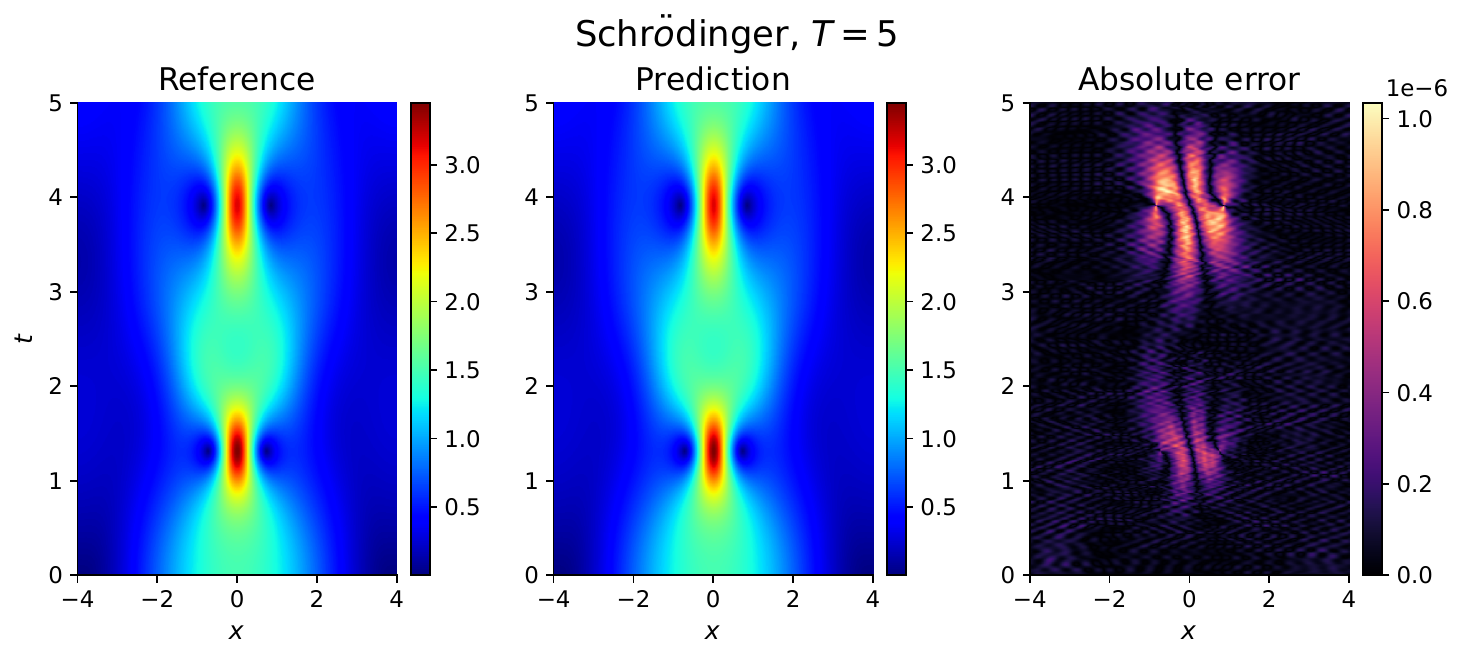}
            \par\smallskip
            \includegraphics[width=\linewidth]{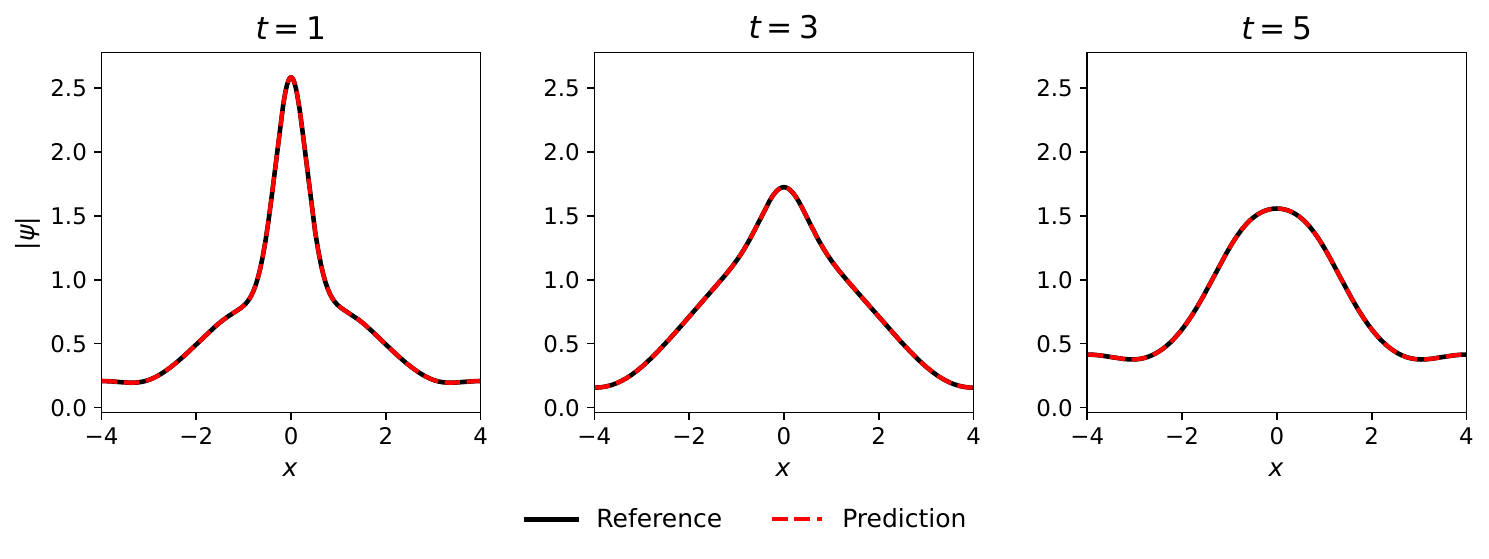}
            \caption{Schr\"odinger equation.}
            \label{fig:schrodinger_t5_prediction}
        \end{subfigure}
        \caption{Reference solutions, HiQ-CEEN predictions with Radau5, and pointwise absolute errors for the one-dimensional benchmarks up to $T=5$, with profiles at $t=1,3,5$. The Schr\"odinger plots show the amplitude $|\psi|$.}
    \label{fig:1d_t5_prediction}
    \end{figure}

\begin{figure}[H]
        \centering
        \begin{subfigure}[t]{0.49\linewidth}
            \vspace{0pt}
            \centering
            \includegraphics[width=\linewidth]{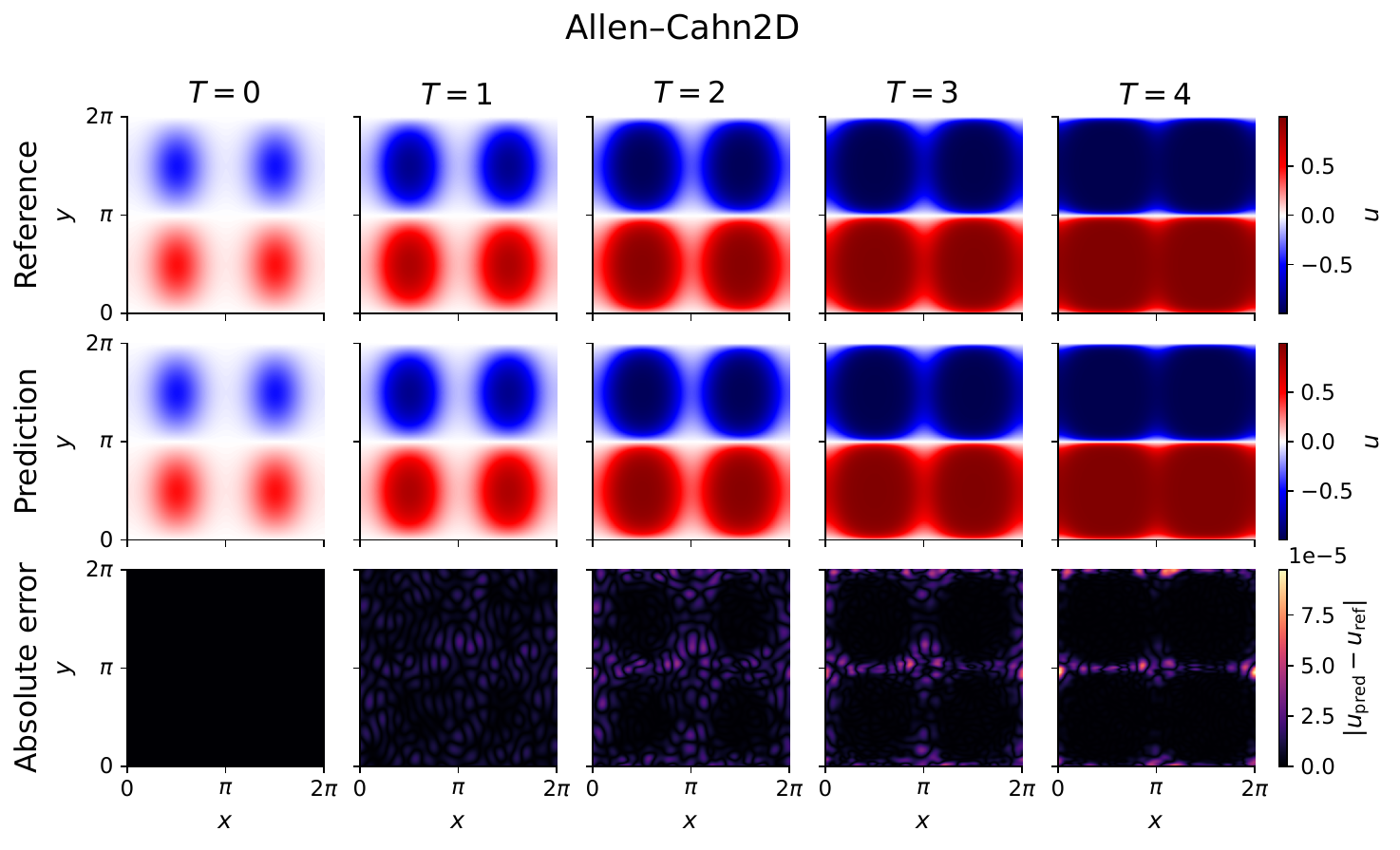}
            \caption{Prediction of the 2D Allen--Cahn equation.}
            \label{fig:allencahn2d_prediction}
        \end{subfigure}\hfill
        \begin{subfigure}[t]{0.49\linewidth}
            \vspace{0pt}
            \centering
            \includegraphics[width=\linewidth]{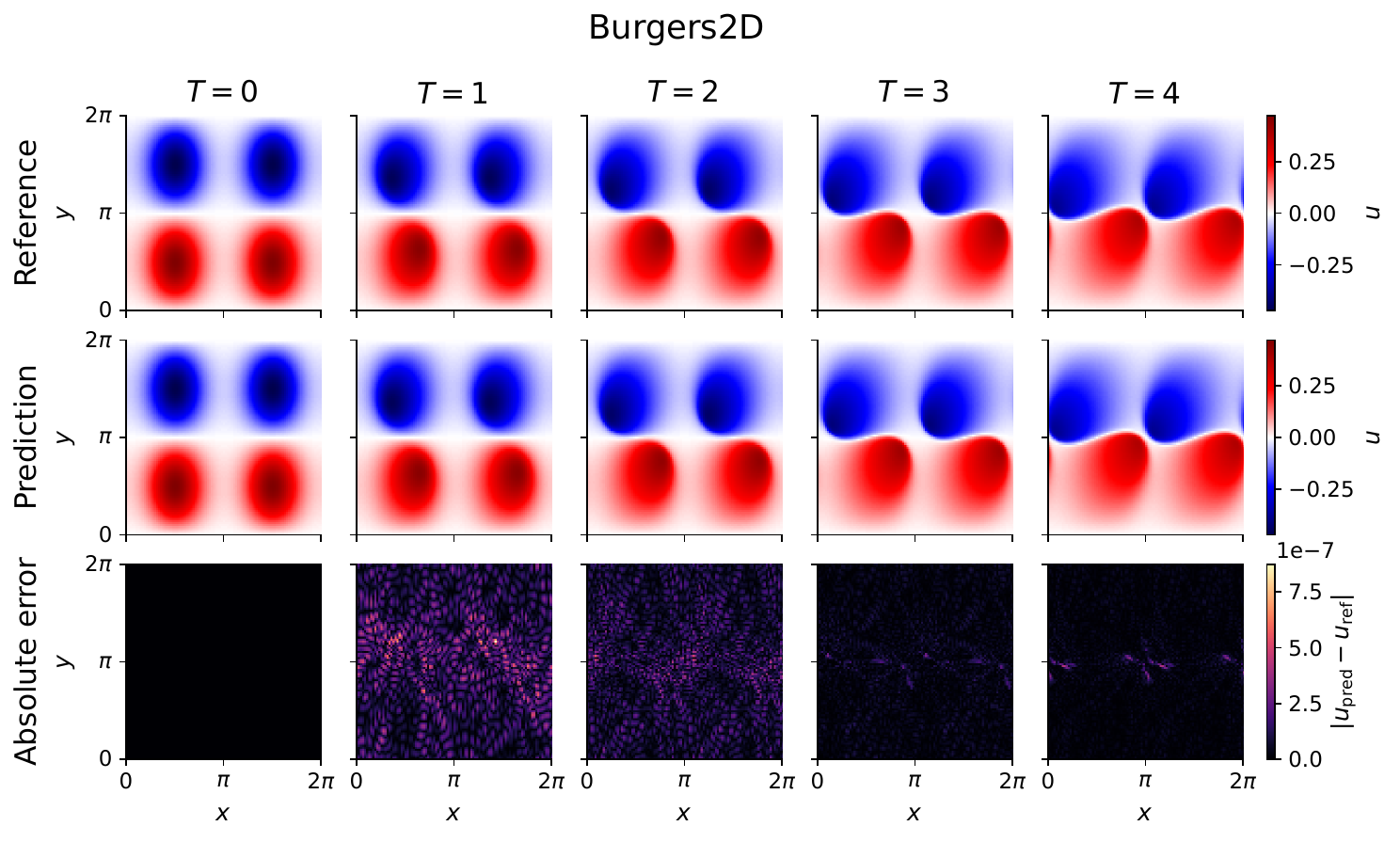}
            \caption{Prediction of the 2D Burgers' equation.}
            \label{fig:burgers2d_prediction}
        \end{subfigure}
        \caption{Reference solutions, HiQ-CEEN predictions with Radau5, and pointwise absolute errors for the two-dimensional benchmarks at $t=0,1,2,3,4$.}
    \label{fig:2d_t4_prediction}
    \end{figure}

\paragraph{Supplementary solution plots} The one-dimensional solution plots in Fig.~\ref{fig:1d_t5_prediction} uses Radau5 at $h=0.0125$ and $\epsilon=10^{-12}$. The Radau5 prediction for Allen--Cahn uses $h=0.1$ and $\epsilon=10^{-10}$ (Fig.~\ref{fig:2d_t4_prediction}-(a)). The prediction for Burgers uses $h=0.01$ and $\epsilon=10^{-12}$ (Fig.~\ref{fig:2d_t4_prediction}-(b)).

\section*{Appendix E. Long-time accuracy and training cost}\label{sec:appendix_longtime}
    Table~\ref{tab:appendix_f_long_time_combined} supplements the representative results in Table~\ref{tab:hceen_long_time_overview} by reporting the final-time and space-time relative $L_2$ errors and training times for all 35 Radau5 experiments at $T=100$. For example, for convection at $h=0.04$, tightening $\epsilon_{\mathrm{stage}}$ from $10^{-8}$ to $10^{-10}$ increases the training time from $403.5$ to $718.5$~s, while the final error remains nearly unchanged. These results highlight the importance of jointly selecting the time-step size and the local training tolerance to achieve a prescribed accuracy at a low computational cost.

    \begin{table}[!htbp]
        \centering
        \caption{Long-time accuracy and training time for all 35 HiQ-CEEN with Radau5 experiments at $T=100$. $E(100)$ and $E_{[0,100]}$ are the final-time and space-time relative $L_2$ errors, respectively.}
        \label{tab:appendix_f_long_time_combined}
        \footnotesize
        \setlength{\tabcolsep}{3pt}
        \renewcommand{\arraystretch}{1.18}
        \resizebox{\linewidth}{!}{%
            \begin{tabular}{@{}rr|rr|rr|rrr@{}}
                \hline
                \multicolumn{2}{@{}c|}{} & \multicolumn{2}{c|}{Convection} & \multicolumn{2}{c|}{KdV} & \multicolumn{3}{c@{}}{Schr\"odinger} \\
                $\epsilon_{\mathrm{stage}}$ & Metric & $h=0.025$ & $h=0.04$ & $h=0.025$ & $h=0.04$ & $h=0.02$ & $h=0.025$ & $h=0.04$ \\
                \hline
                \multirow{3}{*}{$10^{-6}$} & $E(100)$ & $2.9560\times10^{-3}$ & $1.9572\times10^{-2}$ & $3.3667\times10^{-2}$ & $7.4035\times10^{-2}$ & $1.2293\times10^{-2}$ & $1.8099\times10^{-2}$ & $2.2616\times10^{-2}$ \\
                & $E_{[0,100]}$ & $2.2197\times10^{-3}$ & $1.1662\times10^{-2}$ & $1.1719\times10^{-2}$ & $2.6789\times10^{-2}$ & $1.3242\times10^{-2}$ & $1.6844\times10^{-2}$ & $2.1210\times10^{-2}$ \\
                & Time (s) & $407.3$ & $218.8$ & $1\,368.6$ & $822.5$ & $1\,944.7$ & $1\,433.9$ & $774.4$ \\
                \hline
                \multirow{3}{*}{$10^{-7}$} & $E(100)$ & $1.9804\times10^{-3}$ & $1.6296\times10^{-2}$ & $2.4057\times10^{-3}$ & $1.8348\times10^{-2}$ & $2.9561\times10^{-3}$ & $1.9897\times10^{-3}$ & $4.7051\times10^{-3}$ \\
                & $E_{[0,100]}$ & $1.1241\times10^{-3}$ & $9.4654\times10^{-3}$ & $1.1735\times10^{-3}$ & $6.6168\times10^{-3}$ & $3.3302\times10^{-3}$ & $1.7270\times10^{-3}$ & $4.5804\times10^{-3}$ \\
                & Time (s) & $493.6$ & $307.0$ & $1\,819.6$ & $1\,141.6$ & $2\,470.1$ & $1\,878.1$ & $1\,004.5$ \\
                \hline
                \multirow{3}{*}{$10^{-8}$} & $E(100)$ & $1.6340\times10^{-3}$ & $1.5876\times10^{-2}$ & $3.5882\times10^{-3}$ & $3.4589\times10^{-3}$ & $1.4403\times10^{-3}$ & $8.2679\times10^{-4}$ & $3.0768\times10^{-3}$ \\
                & $E_{[0,100]}$ & $9.4737\times10^{-4}$ & $9.1900\times10^{-3}$ & $1.4022\times10^{-3}$ & $1.4478\times10^{-3}$ & $1.2713\times10^{-3}$ & $7.2515\times10^{-4}$ & $2.8073\times10^{-3}$ \\
                & Time (s) & $633.3$ & $403.5$ & $2\,599.9$ & $1\,589.4$ & $3\,396.6$ & $2\,470.4$ & $1\,406.8$ \\
                \hline
                \multirow{3}{*}{$10^{-9}$} & $E(100)$ & $1.5561\times10^{-3}$ & $1.5858\times10^{-2}$ & $4.5991\times10^{-4}$ & $2.4905\times10^{-3}$ & $4.1823\times10^{-4}$ & $3.3654\times10^{-4}$ & $2.4799\times10^{-3}$ \\
                & $E_{[0,100]}$ & $9.0169\times10^{-4}$ & $9.1774\times10^{-3}$ & $1.7608\times10^{-4}$ & $1.1462\times10^{-3}$ & $3.7657\times10^{-4}$ & $3.1385\times10^{-4}$ & $2.1631\times10^{-3}$ \\
                & Time (s) & $835.4$ & $503.1$ & $3\,811.1$ & $2\,337.9$ & $4\,591.0$ & $3\,578.7$ & $2\,073.5$ \\
                \hline
                \multirow{3}{*}{$10^{-10}$} & $E(100)$ & $1.5424\times10^{-3}$ & $1.5817\times10^{-2}$ & $3.0455\times10^{-4}$ & $2.4872\times10^{-3}$ & $1.5187\times10^{-4}$ & $2.3081\times10^{-4}$ & $2.2235\times10^{-3}$ \\
                & $E_{[0,100]}$ & $8.9155\times10^{-4}$ & $9.1523\times10^{-3}$ & $1.4594\times10^{-4}$ & $1.1484\times10^{-3}$ & $1.3449\times10^{-4}$ & $2.0149\times10^{-4}$ & $1.9654\times10^{-3}$ \\
                & Time (s) & $1\,204.0$ & $718.5$ & $5\,572.5$ & $3\,300.1$ & $6\,448.8$ & $4\,858.2$ & $2\,982.3$ \\
                \hline
            \end{tabular}%
        }
    \end{table}

\section*{Appendix F. Sensitivity of TENG to stage projection accuracy}\label{appendix:failure}
\begin{figure}[!htbp]
        \centering
        \begin{subfigure}[t]{0.49\linewidth}
            \centering
            \includegraphics[width=\linewidth]{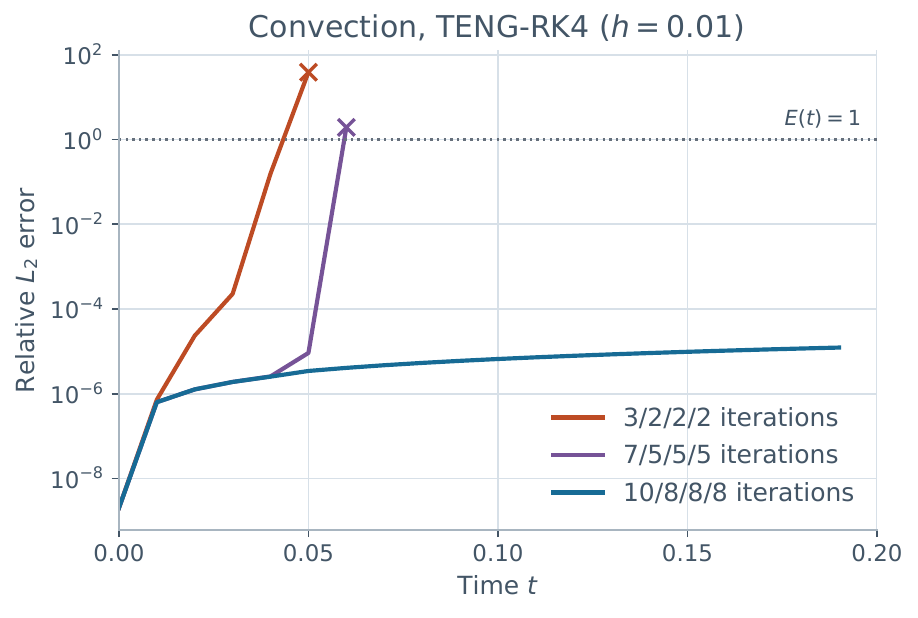}
            \caption{}
        \end{subfigure}
        \begin{subfigure}[t]{0.49\linewidth}
            \centering
            \includegraphics[width=\linewidth]{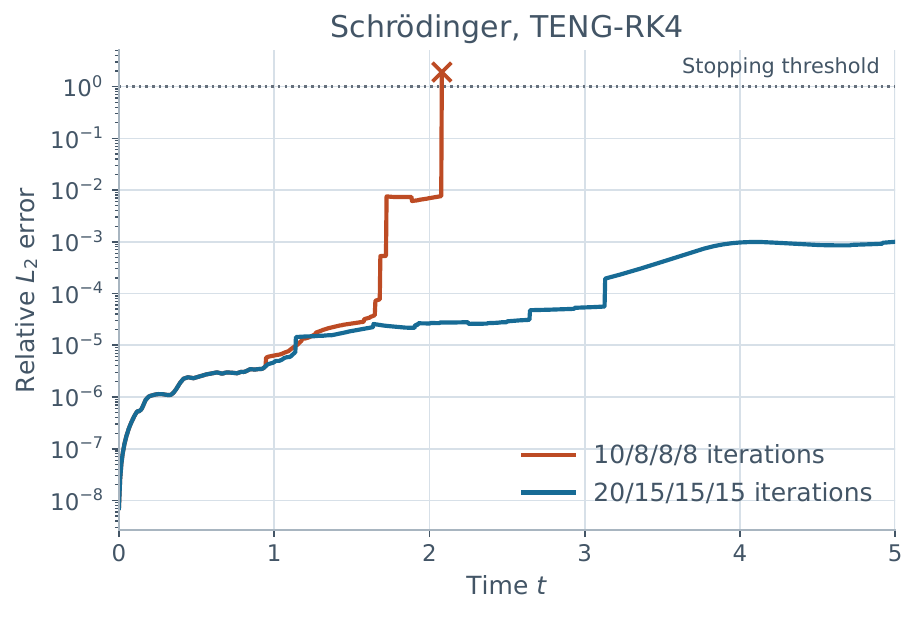}
            \caption{}
        \end{subfigure}
        \caption{Relative $L_2$ error over time for TENG-RK4 at fixed time-step sizes with different numbers of stage projection iterations. (a) Convection at $h=0.01$ over $0\leq t\leq0.2$. The crosses mark the first recorded points with $E(t)>1$, and the two curves are shown up to those points. (b) Relative error in the complex Schr\"odinger field at $h=0.004$ with a relative singular-value cutoff of $10^{-6}$. The cross marks the step that triggers early termination. In both panels, the dotted line marks $E(t)=1$. Within each panel, the runs share the same fitted initial parameters.}
        \label{fig:teng_rk4_optimizer}
    \end{figure}

    TENG uses natural-gradient iterations to project explicit time-stepping targets onto the neural representation~\cite{chen2024teng}. To examine the sensitivity of TENG to the projection settings, we vary the number of projection iterations and the relative singular-value cutoff at fixed time-step sizes. For convection at $h=0.01$, Fig.~\ref{fig:teng_rk4_optimizer}-(a) shows that the errors for the $3/2/2/2$ and $7/5/5/5$ schedules first exceed one at $t=0.05$ and $0.06$, respectively, whereas the $10/8/8/8$ schedule maintains a small error throughout the displayed interval. At $T=5$, increasing the iteration counts from $7/5/5/5$ to $10/8/8/8$ reduces the final relative error from $4.98\times10^5$ to $3.18\times10^{-4}$.

    For the Schr\"odinger equation in Fig.~\ref{fig:teng_rk4_optimizer}-(b), the complex-field relative $L_2$ error reaches $1.91$ at $t=2.080$ with $10/8/8/8$ iterations, triggering early termination. With $20/15/15/15$ iterations, the run reaches $T=5$ with a relative error of $1.00\times10^{-3}$. The relative singular-value cutoff determines which singular directions of the Jacobian contribute to each natural-gradient update. In separate experiments with this longer schedule, reducing the cutoff from $10^{-6}$ to $10^{-7}$ or $10^{-8}$ leads to early termination at $t=2.292$ or $1.632$, respectively.

\begin{figure}[!htbp]
        \centering
        \includegraphics[width=\linewidth]{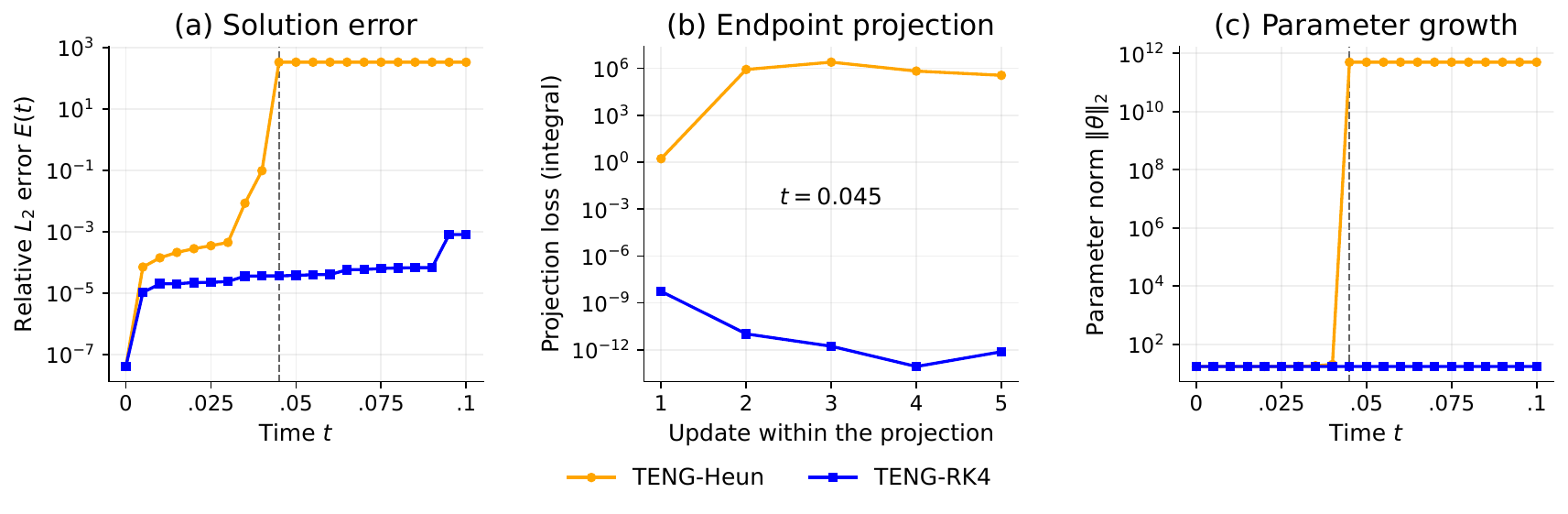}
        \caption{Projection diagnostics for TENG-Heun and TENG-RK4 on the convection equation at $h=0.005$ using $512$ training points. Both methods use the same network architecture and identical fitted initial parameters. Heun uses $7/5$ natural-gradient updates in its successive projections, and RK4 uses $7/5/5/5$. (a) Relative $L_2$ error over $0\leq t\leq0.1$. (b) Projection loss after each natural-gradient update in the final projection of the step ending at $t=0.045$. The loss measures the spatial integral of the squared mismatch to the projection target on the training grid. (c) Euclidean norm of the saved network parameters. Dashed lines mark the step at which the Heun error and parameter norm increase sharply.}
        \label{fig:convection_teng_projection_breakdown}
    \end{figure}

    To examine how the loss of accuracy develops during the projection process, we consider a separate TENG-Heun convection experiment at $h=0.005$, as shown in Fig.~\ref{fig:convection_teng_projection_breakdown}. At the step ending at $t=0.045$, the solution error and endpoint projection loss rise sharply in panels~(a) and~(b), and the parameter norm jumps from $20.2$ to $5.00\times10^{11}$ in panel~(c). The TENG-RK4 error and parameter norm remain near their previous values at this step.

    \paragraph{Propagation of projection defects}
    Projection errors can affect subsequent stage targets through the spatial operator. For the convection problem, let $\mathcal{L}=-15\partial_x$, and let $U_n$ and $Y_n$ denote the learned state and predictor, respectively. Define $d_{n,1}$ and $d_{n,2}$ as the differences between the learned predictor and endpoint and their respective Heun targets. The update can then be written as
    \begin{equation}\label{eq:teng_heun_projection_defects}
        \begin{aligned}
            Y_n&=(I+h\mathcal{L})U_n+d_{n,1},\\
            U_{n+1}&=U_n+\frac{h}{2}
                \bigl(\mathcal{L}U_n+\mathcal{L}Y_n\bigr)+d_{n,2}\\
                &=R_{\mathrm{H}}(h\mathcal{L})U_n
                  +\frac{h}{2}\mathcal{L}d_{n,1}+d_{n,2}.
        \end{aligned}
    \end{equation}
    Here $R_{\mathrm{H}}$ is defined in Eq.~\eqref{eq:convection_explicit_rk_stability}. The predictor defect enters through a spatial derivative, with Fourier multiplier $-15ikh/2$ at mode $k$, while the corrector defect is added directly. A small predictor projection loss on the training grid can thus coexist with a large high-frequency contribution to the endpoint update. Fig.~\ref{fig:convection_teng_projection_breakdown}-(b) records the endpoint projection loss, leaving the role of predictor defects in the observed Heun failure unresolved. Shi and Wang~\cite{shi2026tase} discuss a related mechanism in stiff reaction--diffusion problems, where high-frequency components in explicit Runge--Kutta stage targets can impair local neural projections and destabilize parameter updates.

\bibliographystyle{elsarticle-num}
\bibliography{refer}

\end{document}